\documentclass{article}
\usepackage{iclr2027_conference,times}
\iclrfinalcopy

\usepackage{amsmath,amssymb,amsthm}
\usepackage{graphicx}
\usepackage{capt-of}
\usepackage{placeins}
\usepackage{needspace}
\usepackage{booktabs}
\usepackage{multirow}
\usepackage[table]{xcolor}
\usepackage{algorithm}
\usepackage{algpseudocode}

\definecolor{algRead}{HTML}{255582}
\definecolor{algAdapt}{HTML}{1B7068}
\definecolor{algWrite}{HTML}{66508B}
\definecolor{algGrow}{HTML}{8B651C}
\newcommand{\phasechip}[2]{%
  {\setlength{\fboxsep}{2pt}\colorbox{#1!10}{\textcolor{#1}{\strut\textbf{#2}}}}}
\newcommand{\algphase}[3]{%
  \Statex \colorbox{#1!9}{%
    \parbox{\dimexpr\linewidth-\algorithmicindent-2\fboxsep\relax}{%
      \strut\textcolor{#1}{\textbf{#2}}\hfill
      {\footnotesize\color{black!65}#3}}}}

\usepackage{tikz}
\usetikzlibrary{arrows.meta,positioning,calc,shapes.misc}
\usepackage{enumitem}
\usepackage{xspace}
\usepackage{hyperref}       
\usepackage{url}            
\usepackage{cite}           
\usepackage[capitalize,noabbrev]{cleveref} 
\makeatletter
\def\theHALG@line{\thealgorithm.\arabic{ALG@line}}
\makeatother
\definecolor{revisionblue}{HTML}{1846A3}
\newif\ifshowchanges
\showchangesfalse
\newcommand{\rev}[1]{{\ifshowchanges\fi#1}}

\AtBeginDocument{\color{black}}
\usepackage[capitalize]{cleveref} 
\crefname{appendix}{Appendix}{Appendices}
\Crefname{appendix}{Appendix}{Appendices}
\crefname{assumption}{Assumption}{Assumptions}
\crefname{remark}{Remark}{Remarks}
\crefname{corollary}{Corollary}{Corollaries}

\theoremstyle{plain}
\newtheorem{theorem}{Theorem}
\newtheorem{proposition}{Proposition}

\theoremstyle{definition}

\theoremstyle{remark}

\newcommand{\method}{{\upshape\textsc{Engram}}\xspace}

\newcommand{\bb}[1]{\mathbf{#1}}
\newcommand{\R}{\mathbb{R}}

\newcommand{\ip}[2]{\langle #1,#2\rangle}
\newcommand{\aff}{\boldsymbol{\phi}}
\newcommand{\affsrc}{\aff_{\mathrm{src}}}

\newcommand{\key}{\bb{k}}
\newcommand{\ltm}{\bb{M}}
\newcommand{\basis}{\bb{U}}
\newcommand{\wm}{\boldsymbol{\delta}}
\newcommand{\coef}{\bb{c}}

\newcommand{\resid}{\boldsymbol{\rho}}
\newcommand{\Proj}{\bb{P}}

\title{\method: Associative Recall for\\
Prolonged Test-Time Adaptation}
\author{%
\begin{minipage}[t]{\dimexpr\textwidth-2\tabcolsep\relax}
\centering
\bfseries
Dwarikanath Mahapatra\textsuperscript{1}\quad
Abhijit Das\textsuperscript{2}\quad
Sudipta Roy\textsuperscript{3}\quad
Zongyuan Ge\textsuperscript{4}\\[0.25em]
Jiancheng Yang\textsuperscript{5,6}\quad
Xiaoxiao Li\textsuperscript{7,8}\quad
Imran Razzak\textsuperscript{2}\quad
Behzad Bozorgtabar\textsuperscript{9}\\[0.65em]
\normalfont\small
\textsuperscript{1}Khalifa University, UAE\qquad
\textsuperscript{2}Mohamed bin Zayed University of Artificial Intelligence, UAE\\
\textsuperscript{3}University of New South Wales, Bengaluru, India\qquad
\textsuperscript{4}Monash University, Australia \\
\textsuperscript{5}ELLIS Institute Finland\qquad
\textsuperscript{6}Aalto University, Finland\qquad
\textsuperscript{7}The University of British Columbia, Canada\\
\textsuperscript{8}Vector Institute, Canada\qquad
\textsuperscript{9}Aarhus University, Denmark\\[0.35em]
\end{minipage}%
}

\begin{document}
\raggedbottom
\maketitle
\pagestyle{plain}
\thispagestyle{plain}

\begin{abstract}
Test-time adaptation (TTA) must cope with conditions that disappear
and return. Updating a single model can overwrite useful adaptations,
whereas test-time mixtures of experts store separate parameter states
and require input-dependent routing. We propose \method{}, a plug-in
associative memory that recalls earlier adaptations without changing
the host objective. For each test batch, a visual style descriptor
retrieves a linear combination of shared parameter-adjustment
directions learned online. After adaptation, an error-correcting
write updates memory while a compensating residual retains
adjustments not yet reproduced by the read, preserving the adapted
parameters exactly. We bound parameter error when conditions return
and show how descriptor similarity and memory capacity affect recall.
Experiments span image corruptions (ImageNet-C, CIFAR-10/100-C),
style shifts (DomainNet-126, PACS), and semantic segmentation
(Cityscapes$\to$ACDC) under recurring and evolving shifts. In
recurring corruption tests, \method{} improves over matched
expert-based baselines in 26 of 30 comparisons and attains the lowest
final error in all six settings, including 27.2\% on CIFAR-100-C.
With LoRA adaptation, it improves ACDC segmentation by 2.7 mIoU
points over the matched expert baseline at comparable computation and
peak GPU memory, while sustaining recall over 100 recurrences and
transferring to unseen corruptions without further adaptation.
\end{abstract}

\section{Introduction}
\label{sec:intro}

Deployment conditions do not simply move away from the training distribution:
they also return. A vehicle encounters fog on successive journeys, and a
perception system alternates between daylight and night. Test-time adaptation
(TTA) updates a source-trained model from unlabelled test
batches~\citep{wang2021tent,niu2022efficient}. Over a prolonged stream,
it must both adapt to the current condition and retain adjustments that may
be useful again. Stability alone does not solve this retention problem. Regularisation,
restoration, and weight ensembling can limit error accumulation and
collapse~\citep{niu2022efficient,wang2022continual,marsden2024universal,press2023rdumb,hoang2024persistent},
but do not explicitly retrieve a previously adapted state. Test-time mixtures of experts maintain specialised parameter states and
use input-dependent routing to select or combine them~\citep{lee2024becotta,vray2025reservoirtta}.
Related conditions may require adjustments along common parameter
directions, yet storing separate expert states does not explicitly capture
this shared structure. Can one working model recall condition-dependent
adaptations as combinations of learned, shared adjustment directions?

\begin{figure}[t]
\centering
\includegraphics[width=\linewidth]{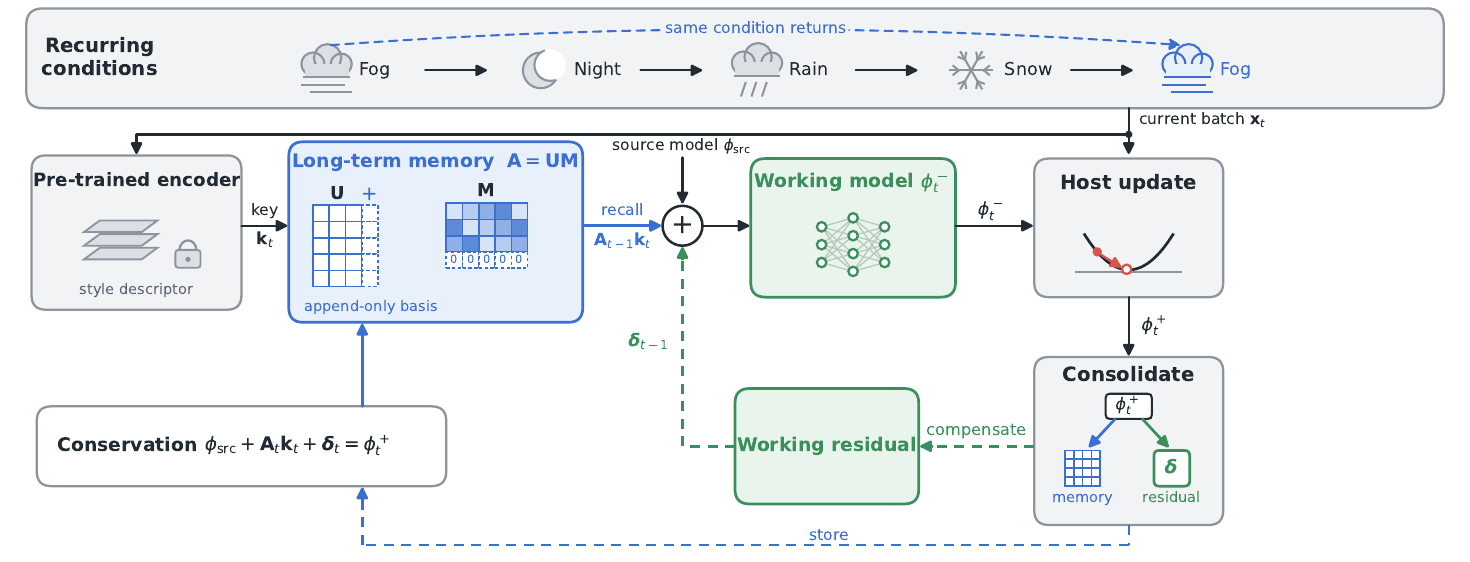}
\caption{\textbf{\method{}.}
A fixed pre-trained encoder supplies the memory key.
The memory read and working residual initialise the host model.
After adaptation, consolidation updates memory and recomputes
the residual while preserving the adapted parameters.}
\label{fig:concept}
\end{figure}

\method (\cref{fig:concept}) learns a memory of parameter adjustments alongside an existing TTA method, the \emph{host}. A test-batch
style descriptor queries a linear map to retrieve a weighted combination
of shared adaptation directions. Before the host updates, the \emph{working
model}, the single model that the host adapts, replaces the adjustment recalled for the previous descriptor with the one recalled for the current descriptor; the rest of its recent adaptation travels with it as a \emph{working residual}. After the
update, an error-correcting write stores part of the completed adjustment and the residual is recomputed to hold the remainder, so the adapted parameters are unchanged. An append-only
basis adds shared directions up to a fixed rank budget, without domain
labels or a separate parameter state for each condition.

\Needspace{8\baselineskip}
Prior work constrains adaptation gradients to a low-dimensional
subspace~\citep{duan2025lifelong} or stores spectral coefficients
for later retrieval~\citep{baek2026imse}. \method{} learns shared
directions from the host's completed parameter adjustments and uses
visual style descriptors to retrieve combinations of these directions.
The memory write follows the established delta
rule~\citep{widrow1960adaptive,schlag2021linear}. Our contribution
is its coupling to the host through residual compensation that
preserves the adapted parameters during memory writes, together
with basis growth that leaves existing memory reads unchanged.

\textbf{Contributions.}
\textbf{(1) Recall without domain experts.}
\method{} gives one working model an associative memory of its own
adaptations. A visual style descriptor of each test batch retrieves a
combination of shared adjustment directions, learned online from the
host's completed updates, so a returning condition is recalled without
domain labels, discrete expert routing, or per-condition parameter copies, and the host
objective is untouched.
\textbf{(2) Memory updates that preserve adaptation.}
A compensating residual preserves the adapted parameters during
every memory update. With a fixed descriptor and matched conditions,
\method{} follows the underlying TTA trajectory. We quantify how
descriptor overlap affects interference and bound the parameter
error when conditions return, accounting for retrieval error,
incomplete consolidation, and limited capacity.
\textbf{(3) Durable, transferable gains.}
\method{} improves on matched expert-based baselines in 26 of 30 recurring corruption comparisons, with gains also in style adaptation and segmentation. Long-horizon tests show sustained recall over 100 recurrences and transfer to unseen
corruptions.

\textbf{Related work.}
Appendix~\ref{sec:related} reviews continual TTA,
approaches for reusable adaptation, and associative
memory, with a detailed discussion of how \method differs.

\section{Method}
\label{sec:method}

\textbf{Host interface.}
A source-trained model receives unlabelled batches
$\bb{x}_1,\bb{x}_2,\ldots$ without domain identities or boundaries.
Its test-time adaptation method, the \emph{host}, updates a vector of
coordinates $\aff\in\R^d$ whose source value is $\affsrc$; these may be normalisation parameters, prompts, or adapter parameters.
Its complete batch transition is
\begin{equation}
(\aff_t^+,\mathcal{S}_t,\widehat{\bb{p}}_t)
=\mathcal{H}(\aff_t^-,\mathcal{S}_{t-1};\bb{x}_t),
\label{eq:host-step}
\end{equation}
where $\aff_t^-$ and $\aff_t^+$ denote the parameters before and after
the host update, and $\widehat{\bb{p}}_t$ denotes its predictions.
The auxiliary state $\mathcal{S}_t$ includes optimiser statistics,
teacher parameters~\citep{wang2022continual}, or buffered
samples~\citep{yuan2023robust}, depending on the host.
\method{} supplies the input parameters and records the completed
update. The host follows its original adaptation procedure, and predicts using its original model and timing. Auxiliary states evolve under the host's
rules; \method{} does not store or restore them separately for each domain.

\textbf{Shared memory.}
We compute a unit-norm batch key $\key_t\in\R^m$ from channel-wise
log-variances of features from the early layers of a fixed pre-trained
VGG-19 encoder~\citep{simonyan2014very}. Standardisation uses source images allowed by the reference protocol~\citep{vray2025reservoirtta}. \Cref{app:impl} specifies the layers and key construction. Memory factorises as $\bb{A}=\basis\ltm$, where
$\basis\in\R^{d\times r}$ contains orthonormal adjustment directions
and $\ltm\in\R^{r\times m}$ maps keys to their coefficients.
The read $\bb{A}\key=\basis(\ltm\key)$ combines these directions.
The working residual $\wm\in\R^d$ stores the difference between the
completed adjustment and the memory read.
Keys may vary within domains and overlap across them;
no domain labels or domain count are required.

\textbf{Read and adapt.}
Starting with empty memory and zero residual, the first batch uses the source
parameters. Subsequent initialisations combine the current read with the
previous residual:
\begin{equation}
\begin{aligned}
\aff_t^-&=\affsrc+\bb{A}_{t-1}\key_t+\wm_{t-1},\\
&=\aff_{t-1}^++\bb{A}_{t-1}(\key_t-\key_{t-1})\qquad(t\ge2).
\end{aligned}
\label{eq:read}
\end{equation}
Thus recall applies a \emph{difference of reads} to the last adapted model,
rather than replacing that model with memory alone. The correction vanishes
for a fixed key. The host then executes \cref{eq:host-step}.

\textbf{Write and compensate.}
Let $\bb{y}_t=\aff_t^+-\affsrc$ be the completed adjustment and
$\bb{e}_t=\basis^\top\bb{y}_t-\ltm\key_t$ its coefficient error.
A delta-rule write with rate $0<\beta\le1$ is followed by exact residual
recomputation:
\begin{equation}
\ltm\leftarrow\ltm+\beta\bb{e}_t\key_t^\top,
\qquad\wm_t=\bb{y}_t-\basis\ltm\key_t.
\label{eq:write}
\end{equation}
The target includes all operations completed by the host. The write changes only what memory will recall next; the model that just adapted is untouched, and the residual has no objective or learning rate of its own. Memory is never decayed globally.

\textbf{Append-only basis growth.}
After each write, we maintain a running average of the part of
the residual that the basis cannot represent
(\cref{alg:engram}). After the required
number of batches, we add a direction if capacity remains and
the average's bias-corrected norm exceeds a fixed fraction of
$\lVert\bb{y}_t\rVert$. We re-orthogonalise and normalise this
candidate to obtain the new direction $\bb{u}$:
\begin{equation}
\basis\leftarrow[\basis\ \bb{u}],\qquad
\ltm\leftarrow\begin{bmatrix}\ltm\\\bb{0}_{1\times m}\end{bmatrix}.
\label{eq:grow}
\end{equation}
The zero row leaves all existing reads unchanged; later writes
learn coefficients for the new direction. Directions are never
removed. When the basis is full, adjustments it cannot represent
remain in the residual and cannot be recalled from memory.
\Cref{app:algo,tab:memory-settings} give the full growth rule and
default settings. 


\begin{figure}[t]
\noindent
\begin{minipage}[t]{0.61\linewidth}
\vspace{0pt}\setlength{\intextsep}{0pt}
\begin{algorithm}[H]
\caption{\textcolor{algRead}{\method: online cycle}}
\label{alg:engram-main}
\small
\algrenewcommand\algorithmicindent{0.85em}
\begin{algorithmic}[1]
\Require Source $\affsrc$; host $\mathcal{H},\mathcal{S}_0$; unit-key map $g$; memory settings
\State Initialise empty $\basis,\ltm$, zero $\wm$, and growth statistics
\For{each unlabelled batch $\bb{x}_t$}
\State \phasechip{algRead}{Read}\enspace $\key_t\leftarrow g(\bb{x}_t)$
\State $\aff_t^-\leftarrow\affsrc+\basis\ltm\key_t+\wm$
\State \phasechip{algAdapt}{Adapt}\enspace run the complete host step:
\State $(\aff_t^+,\mathcal{S}_t,\widehat{\bb{p}}_t)\leftarrow
\mathcal{H}(\aff_t^-,\mathcal{S}_{t-1};\bb{x}_t)$
\State Emit $\widehat{\bb{p}}_t$; $\bb{y}_t\leftarrow\aff_t^+-\affsrc$
\State \phasechip{algWrite}{Write}\enspace $\bb{e}_t\leftarrow\basis^\top\bb{y}_t-\ltm\key_t$
\State $\ltm\leftarrow\ltm+\beta\bb{e}_t\key_t^\top$
\State \phasechip{algWrite}{Compensate}\enspace $\wm\leftarrow\bb{y}_t-\basis\ltm\key_t$
\State \phasechip{algGrow}{Grow}\enspace update statistics; append if triggered (\cref{app:algo})
\EndFor
\end{algorithmic}
\end{algorithm}
\end{minipage}\hfill
\begin{minipage}[t]{0.36\linewidth}
\vspace{0pt}\small\raggedright
\textcolor{algRead}{\textbf{What each phase changes}}\par\smallskip
\renewcommand{\arraystretch}{1.05}
\begin{tabular}{@{}p{0.24\linewidth}@{\hspace{4pt}}>{\raggedright\arraybackslash}p{0.73\linewidth}@{}}
\phasechip{algRead}{Read} &
continues the last adapted model, applying only the change in recalled
adjustment (\cref{prop:reduction}).\\
\phasechip{algAdapt}{Adapt} &
the host adapts as usual, with its own objective.\\
\phasechip{algWrite}{Write} &
memory absorbs the adjustment; the model is unchanged
(\cref{prop:reduction}).\\
\phasechip{algGrow}{Grow} &
adds a direction; existing reads are unchanged (\cref{eq:grow}).
\end{tabular}\par\smallskip
\textbf{Cost.} One encoder pass, $\mathcal{O}(r(d+m)+d)$ arithmetic per batch, $r(d+m)+2d+m$ stored scalars (\cref{app:impl}).
\end{minipage}
\end{figure}

\section{Guarantees and Limits of Recall}
\label{sec:theory}
The read--adapt--write cycle satisfies exact identities that hold for any
host and any write rate. We state these first, then the additional
assumptions needed to analyse repeated visits. After batch $t$, let $\bb{A}_t=\basis_t\ltm_t$
and $\Proj_t=\basis_t\basis_t^\top$ be the memory and its basis projector,
and let $\bb{v}_t=\bb{y}_t-\bb{A}_{t-1}\key_t$ be the pre-write error.
Proofs are in \cref{app:theory}.

\noindent\textbf{\Cref{prop:reduction} (conservation and host equivalence).}
\emph{For every batch, $\affsrc+\bb{A}_t\key_t+\wm_t=\aff_t^+$, and
$\lVert\aff_{t+1}^--\aff_t^+\rVert\le
\lVert\bb{A}_t\rVert_2\lVert\key_{t+1}-\key_t\rVert$.
While the key stays constant, \method{} and the host produce the same
parameter trajectory from the same starting state and inputs, including any
randomness the host uses, for any host, any $\beta\in(0,1]$, and across
growth events.}
\par\smallskip
A write preserves the adapted parameters through residual compensation,
so memory can be updated after every batch without undoing the host's
adaptation. Its auxiliary state $\mathcal{S}_t$ follows the host's update rules; it is not restored from an earlier visit to the condition.
The bound controls sensitivity to descriptor variation, which can
occur even within one condition: the next initialisation differs
from the last adapted parameters by at most the norm of the key
change multiplied by $\lVert\bb{A}_t\rVert_2$.

\noindent\textbf{\Cref{prop:filter} (consolidation is a filter).}
\emph{With a fixed key $\key$ and basis, the stored read
$\bb{q}_t=\bb{A}_t\key$ obeys}
\begin{equation}
\bb{q}_{t+1}=(1-\beta)\bb{q}_t+\beta\Proj\bb{y}_{t+1},
\label{eq:filter-main}
\end{equation}
\emph{and if $\bb{y}_t\to\bb{y}^*$ then $\bb{q}_t\to\Proj\bb{y}^*$ and
$\wm_t\to(\bb{I}-\Proj)\bb{y}^*$.}
\par\smallskip
Memory exponentially averages completed host adjustments within
the basis. For a fixed key and basis, the write rate controls
consolidation without changing the matched host trajectory.
If the host converges, the read approaches its projected adjustment
without additional shrinkage; components outside the basis remain
in the residual.


\noindent\textbf{\Cref{prop:retention} (interference is weighted by overlap).}
\emph{For a fixed query $\key_\star$ and batches $s<T$,}
\begin{equation}
(\bb{A}_T-\bb{A}_s)\key_\star
=\beta\sum_{t=s+1}^{T}\ip{\key_t}{\key_\star}\,\Proj_{t-1}\bb{v}_t.
\label{eq:interference-main}
\end{equation}
\emph{A query orthogonal to every intervening key is preserved exactly,
including across growth; under a global decay $\gamma$ it would instead
shrink to $\gamma^{T-s}\bb{A}_s\key_\star$.}
\par\smallskip
A write changes another read in proportion to how much the two keys
overlap and to the write error projected onto the basis, where the
projector is the one in place before growth because the write precedes
expansion. Overlapping reads can therefore
change while consolidation is incomplete, even for a stationary host
target. Omitting global decay removes an additional
source of forgetting, but does not eliminate this interference.


\noindent\textbf{\Cref{thm:reentry} (what determines re-entry).}
\emph{Let a batch with key $\key_i$ follow a batch with key $\key_j$ and
completed adjustment $\bb{y}_j$, let $\bb{A},\Proj$ be the current memory
and projector, $\Proj^\perp=\bb{I}-\Proj$, and let $\bb{y}_i^*$ be a
reference adjustment for the returning condition. Under full carry,}
\begin{equation}
\lVert\aff_i^--\affsrc-\bb{y}_i^*\rVert\le
\underbrace{\lVert\bb{A}\key_i-\Proj\bb{y}_i^*\rVert}_{\text{retrieval error}}
+\underbrace{\lVert\Proj\bb{y}_j-\bb{A}\key_j\rVert}_{\text{consolidation lag}}
+\underbrace{\lVert\Proj^\perp(\bb{y}_j-\bb{y}_i^*)\rVert}_{\text{unrepresented mismatch}}.
\label{eq:reentry-main}
\end{equation}
\par\smallskip
Small retrieval error, consolidation lag, and unrepresented
mismatch together ensure accurate parameter initialisation.
The retrieval and consolidation error vectors can cancel, so
neither must be small individually. The bound concerns parameters,
not prediction error. \Cref{app:theory} separates the last term
into reference mismatch and carried adaptation error and covers
gated carry.

\textbf{Beyond identities.}
\Cref{prop:recurrence} idealises the recurring stream. It assumes
stationary, linearly independent unit keys, a fixed basis, empty
initial memory, and that each visit contracts the error on its
own key towards a fixed target through a fixed linear map.
Without disturbances, independent uniform visits give mean-square
convergence, with a rate bound involving the smallest eigenvalue
of the key Gram matrix. Under a fixed cyclic order, the memory-map
error contracts over each complete cycle. Bounded disturbances
yield corresponding error bounds.
\Cref{prop:capacity} gives the smallest representation error
attainable with rank at most $r$. This error has two parts:
key--target relationships that no linear map can satisfy, and
insufficient rank. Independent keys remove the first limitation
but not the second, while poorly conditioned keys can require
a large-norm map. Neither result guarantees convergence of an
arbitrary host or better predictions;
\cref{sec:mechanisms} examines these mechanisms empirically.


\section{Experiments}
\label{sec:benchmarks}


\subsection{Recurring corruption benchmarks}
\label{sec:recurring}

\textbf{Protocol.}
Following \citet{vray2025reservoirtta}, we use CIFAR-10-C with
WideResNet-28, CIFAR-100-C with ResNeXt-29, and ImageNet-C with
ResNet-50-BN~\citep{hendrycks2019benchmarking,croce2021robustbench}.
Target labels are used only for scoring, and only explicitly marked
oracle controls receive domain information. Each stream repeats 15
severity-5 corruptions for 20 recurrences. Recurring CSC repeats a
fixed corruption order; recurring CDC varies domain order and visit
duration. We evaluate TENT~\citep{wang2021tent}, ETA and
EATA~\citep{niu2022efficient}, SAR~\citep{niu2023towards}, and
ROID$^*$~\citep{marsden2024universal}, together with their
ReservoirTTA and \method{} variants, in a unified codebase with five paired seeds, identical source
checkpoints, preprocessing, and streams, and matched host
configurations (\cref{app:algo,app:impl}). \Cref{tab:main} reports five-seed mean errors at recurrences 1 and
20 and their difference $\Delta$. Separate paired CIFAR-100-C studies report 95\% confidence
intervals for recall and residual-carry comparisons
(\cref{app:toy,app:carry-independent}).

\begin{table}[t]
\caption{\textbf{Recurring CSC and CDC.} Error (\%, $\downarrow$) at
recurrences 1 and 20 (severity 5, five-seed means; $\Delta=e_{20}-e_1$,
green/red: gain/loss; bold: best final, including ties).
$^\dagger$From \citet{vray2025reservoirtta}. $^*$CoTTA$^*$ adapts
normalisation parameters only; ROID$^*$ omits augmentation consistency.}
\label{tab:main}
\centering
\scriptsize
\setlength{\tabcolsep}{1.2pt}
\begin{tabular}{@{}l ccc ccc ccc ccc ccc ccc@{}}
\toprule
& \multicolumn{9}{c}{Recurring CSC}
& \multicolumn{9}{c}{Recurring CDC}\\
\cmidrule(lr){2-10}\cmidrule(lr){11-19}
& \multicolumn{3}{c}{CIFAR-10-C}
& \multicolumn{3}{c}{CIFAR-100-C}
& \multicolumn{3}{c}{ImageNet-C}
& \multicolumn{3}{c}{CIFAR-10-C}
& \multicolumn{3}{c}{CIFAR-100-C}
& \multicolumn{3}{c}{ImageNet-C}\\
Method
& 1 & 20 & $\Delta$
& 1 & 20 & $\Delta$
& 1 & 20 & $\Delta$
& 1 & 20 & $\Delta$
& 1 & 20 & $\Delta$
& 1 & 20 & $\Delta$\\
\midrule
Source
& 43.5 & 43.5 & 0.0
& 46.5 & 46.5 & 0.0
& 82.0 & 82.0 & 0.0
& 43.5 & 43.5 & 0.0
& 46.5 & 46.5 & 0.0
& 82.0 & 82.0 & 0.0\\
\midrule
TENT~\citep{wang2021tent}
& 19.5 & 86.4 & \cellcolor{red!12}+66.9
& 61.1 & 98.6 & \cellcolor{red!12}+37.5
& 62.3 & 99.3 & \cellcolor{red!12}+37.0
& 20.8 & 88.2 & \cellcolor{red!12}+67.4
& 59.9 & 98.5 & \cellcolor{red!12}+38.6
& 62.2 & 99.4 & \cellcolor{red!12}+37.2\\
\;+ReservoirTTA~\citep{vray2025reservoirtta}
& 18.5 & 17.9 & \cellcolor{green!14}$-$0.6
& 38.4 & 44.5 & \cellcolor{red!12}+6.1
& 62.8 & 58.6 & \cellcolor{green!14}$-$4.2
& 18.4 & 17.7 & \cellcolor{green!14}$-$0.7
& 34.3 & 40.3 & \cellcolor{red!12}+6.0
& 62.6 & 57.9 & \cellcolor{green!14}$-$4.7\\
\rowcolor{blue!7}\;+\method
& 19.1 & 16.8 & \cellcolor{green!14}$-$2.3
& 60.9 & 44.4 & \cellcolor{green!14}$-$16.5
& 62.1 & 56.3 & \cellcolor{green!14}$-$5.8
& 20.3 & 16.8 & \cellcolor{green!14}$-$3.5
& 59.6 & 40.2 & \cellcolor{green!14}$-$19.4
& 61.9 & 55.7 & \cellcolor{green!14}$-$6.2\\
\midrule
ETA~\citep{niu2022efficient}
& 18.0 & 31.6 & \cellcolor{red!12}+13.6
& 32.3 & 38.4 & \cellcolor{red!12}+6.1
& 60.6 & 60.2 & \cellcolor{green!14}$-$0.4
& 18.1 & 32.6 & \cellcolor{red!12}+14.5
& 32.6 & 38.2 & \cellcolor{red!12}+5.6
& 59.7 & 60.8 & \cellcolor{red!12}+1.1\\
\;+ReservoirTTA~\citep{vray2025reservoirtta}
& 17.7 & 16.7 & \cellcolor{green!14}$-$1.0
& 31.9 & 30.4 & \cellcolor{green!14}$-$1.5
& 60.0 & 53.4 & \cellcolor{green!14}$-$6.6
& 17.5 & 16.5 & \cellcolor{green!14}$-$1.0
& 31.3 & 29.9 & \cellcolor{green!14}$-$1.4
& 58.8 & 52.5 & \cellcolor{green!14}$-$6.3\\
\rowcolor{blue!7}\;+\method
& 17.9 & \textbf{16.1} & \cellcolor{green!14}$-$1.8
& 32.1 & 29.2 & \cellcolor{green!14}$-$2.9
& 60.3 & 52.0 & \cellcolor{green!14}$-$8.3
& 18.0 & \textbf{16.0} & \cellcolor{green!14}$-$2.0
& 32.3 & 28.8 & \cellcolor{green!14}$-$3.5
& 59.5 & 51.2 & \cellcolor{green!14}$-$8.3\\
\midrule
SAR~\citep{niu2023towards}
& 20.6 & 20.6 & 0.0
& 32.1 & 59.1 & \cellcolor{red!12}+27.0
& 61.7 & 66.2 & \cellcolor{red!12}+4.5
& 20.6 & 20.6 & 0.0
& 31.8 & 56.5 & \cellcolor{red!12}+24.7
& 61.3 & 65.4 & \cellcolor{red!12}+4.1\\
\;+ReservoirTTA~\citep{vray2025reservoirtta}
& 20.5 & 20.5 & 0.0
& 32.2 & 30.9 & \cellcolor{green!14}$-$1.3
& 62.4 & 53.6 & \cellcolor{green!14}$-$8.8
& 20.6 & 20.6 & 0.0
& 31.9 & 30.2 & \cellcolor{green!14}$-$1.7
& 62.8 & 53.9 & \cellcolor{green!14}$-$8.9\\
\rowcolor{blue!7}\;+\method
& 20.5 & 20.5 & 0.0
& 32.0 & 29.1 & \cellcolor{green!14}$-$2.9
& 61.6 & 51.7 & \cellcolor{green!14}$-$9.9
& 20.6 & 20.6 & 0.0
& 31.7 & 28.6 & \cellcolor{green!14}$-$3.1
& 61.4 & 52.2 & \cellcolor{green!14}$-$9.2\\
\midrule
CoTTA$^{*\dagger}$~\citep{wang2022continual}
& 18.8 & 22.4 & \cellcolor{red!12}+3.6
& 35.1 & 65.5 & \cellcolor{red!12}+30.4
& 67.6 & 61.7 & \cellcolor{green!14}$-$5.9
& 18.8 & 22.3 & \cellcolor{red!12}+3.5
& 35.1 & 65.1 & \cellcolor{red!12}+30.0
& 67.7 & 61.5 & \cellcolor{green!14}$-$6.2\\
RoTTA$^{\dagger}$~\citep{yuan2023robust}
& 19.4 & 18.4 & \cellcolor{green!14}$-$1.0
& 34.8 & 59.1 & \cellcolor{red!12}+24.3
& 67.3 & 99.4 & \cellcolor{red!12}+32.1
& 21.9 & 20.4 & \cellcolor{green!14}$-$1.5
& 36.8 & 73.8 & \cellcolor{red!12}+37.0
& 71.6 & 99.5 & \cellcolor{red!12}+27.9\\
RDumb$^{\dagger}$~\citep{press2023rdumb}
& 17.8 & 18.4 & \cellcolor{red!12}+0.6
& 32.0 & 32.9 & \cellcolor{red!12}+0.9
& 59.8 & 56.8 & \cellcolor{green!14}$-$3.0
& 17.9 & 18.1 & \cellcolor{red!12}+0.2
& 32.4 & 32.6 & \cellcolor{red!12}+0.2
& 59.6 & 59.5 & \cellcolor{green!14}$-$0.1\\
PeTTA$^{\dagger}$~\citep{hoang2024persistent}
& 23.0 & 17.2 & \cellcolor{green!14}$-$5.8
& 39.4 & 32.9 & \cellcolor{green!14}$-$6.5
& 67.5 & 60.1 & \cellcolor{green!14}$-$7.4
& 27.2 & 20.8 & \cellcolor{green!14}$-$6.4
& 42.1 & 35.3 & \cellcolor{green!14}$-$6.8
& 71.6 & 69.5 & \cellcolor{green!14}$-$2.1\\
LCoTTA~\citep{duan2025lifelong}
& 17.8 & 16.8 & \cellcolor{green!14}$-$1.0
& 32.2 & 31.8 & \cellcolor{green!14}$-$0.4
& 59.3 & 57.2 & \cellcolor{green!14}$-$2.1
& 17.9 & 17.0 & \cellcolor{green!14}$-$0.9
& 32.4 & 32.1 & \cellcolor{green!14}$-$0.3
& 59.3 & 57.6 & \cellcolor{green!14}$-$1.7\\
\midrule
EATA~\citep{niu2022efficient}
& 17.7 & 18.1 & \cellcolor{red!12}+0.4
& 30.6 & 30.6 & 0.0
& 57.8 & 56.4 & \cellcolor{green!14}$-$1.4
& 17.9 & 18.3 & \cellcolor{red!12}+0.4
& 31.3 & 31.5 & \cellcolor{red!12}+0.2
& 58.8 & 57.5 & \cellcolor{green!14}$-$1.3\\
\;+ReservoirTTA~\citep{vray2025reservoirtta}
& 17.6 & 16.6 & \cellcolor{green!14}$-$1.0
& 30.4 & 28.1 & \cellcolor{green!14}$-$2.3
& 58.1 & 51.2 & \cellcolor{green!14}$-$6.9
& 17.6 & 16.6 & \cellcolor{green!14}$-$1.0
& 30.7 & 28.6 & \cellcolor{green!14}$-$2.1
& 58.7 & 52.1 & \cellcolor{green!14}$-$6.6\\
\rowcolor{blue!7}\;+\method
& 17.6 & \textbf{16.1} & \cellcolor{green!14}$-$1.5
& 30.5 & 27.3 & \cellcolor{green!14}$-$3.2
& 57.9 & \textbf{50.1} & \cellcolor{green!14}$-$7.8
& 17.8 & 16.2 & \cellcolor{green!14}$-$1.6
& 31.2 & 27.7 & \cellcolor{green!14}$-$3.5
& 58.7 & \textbf{51.0} & \cellcolor{green!14}$-$7.7\\
\midrule
ROID$^{*}$~\citep{marsden2024universal}
& 17.7 & 17.5 & \cellcolor{green!14}$-$0.2
& 29.2 & 28.9 & \cellcolor{green!14}$-$0.3
& 55.8 & 55.1 & \cellcolor{green!14}$-$0.7
& 17.7 & 17.8 & \cellcolor{red!12}+0.1
& 29.9 & 29.7 & \cellcolor{green!14}$-$0.2
& 58.3 & 57.8 & \cellcolor{green!14}$-$0.5\\
\;+ReservoirTTA~\citep{vray2025reservoirtta}
& 17.6 & 16.7 & \cellcolor{green!14}$-$0.9
& 29.4 & 27.7 & \cellcolor{green!14}$-$1.7
& 56.1 & 51.9 & \cellcolor{green!14}$-$4.2
& 17.9 & 16.9 & \cellcolor{green!14}$-$1.0
& 29.7 & 28.0 & \cellcolor{green!14}$-$1.7
& 57.2 & 53.3 & \cellcolor{green!14}$-$3.9\\
\rowcolor{blue!7}\;+\method
& 17.7 & 16.4 & \cellcolor{green!14}$-$1.3
& 29.4 & \textbf{27.2} & \cellcolor{green!14}$-$2.2
& 56.0 & 51.1 & \cellcolor{green!14}$-$4.9
& 18.1 & 16.6 & \cellcolor{green!14}$-$1.5
& 30.0 & \textbf{27.3} & \cellcolor{green!14}$-$2.7
& 58.4 & 52.4 & \cellcolor{green!14}$-$6.0\\
\bottomrule
\end{tabular}
\end{table}

\Needspace{5\baselineskip}
\textbf{Results and interpretation.}
\method{} achieves the lowest final error in all six recurring
corruption settings. Against same-host ReservoirTTA~\citep{vray2025reservoirtta},
it improves in 26 of 30 paired comparisons (95\% confidence
intervals exclude zero; \cref{tab:paired_main}), while the
other four show no statistically significant difference. Under CSC, TENT
collapses to $86.4\%$ on CIFAR-10-C and $99.3\%$ on ImageNet-C,
whereas TENT + \method{} ends at $16.8\%$ and $56.3\%$,
respectively. On CIFAR-100-C, TENT + \method{} improves from
$60.9\%$ to $44.4\%$, comparable to the expert pool's $44.5\%$.
Persistent hosts avoid collapse but gain little from recurrence:
EATA remains at $30.6\%$ on CIFAR-100-C CSC at both recurrences
1 and 20, whereas EATA + \method{} and ROID$^*$ + \method{}
reach $27.3\%$ and $27.2\%$. On ImageNet-C, EATA + \method{}
outperforms its expert pool by $1.13$ and $1.06$ points under CSC
and CDC, respectively. These results support parameter recall as
a complement to the host adaptation objective.


\begin{figure}[t]
\centering
\includegraphics[width=\linewidth]{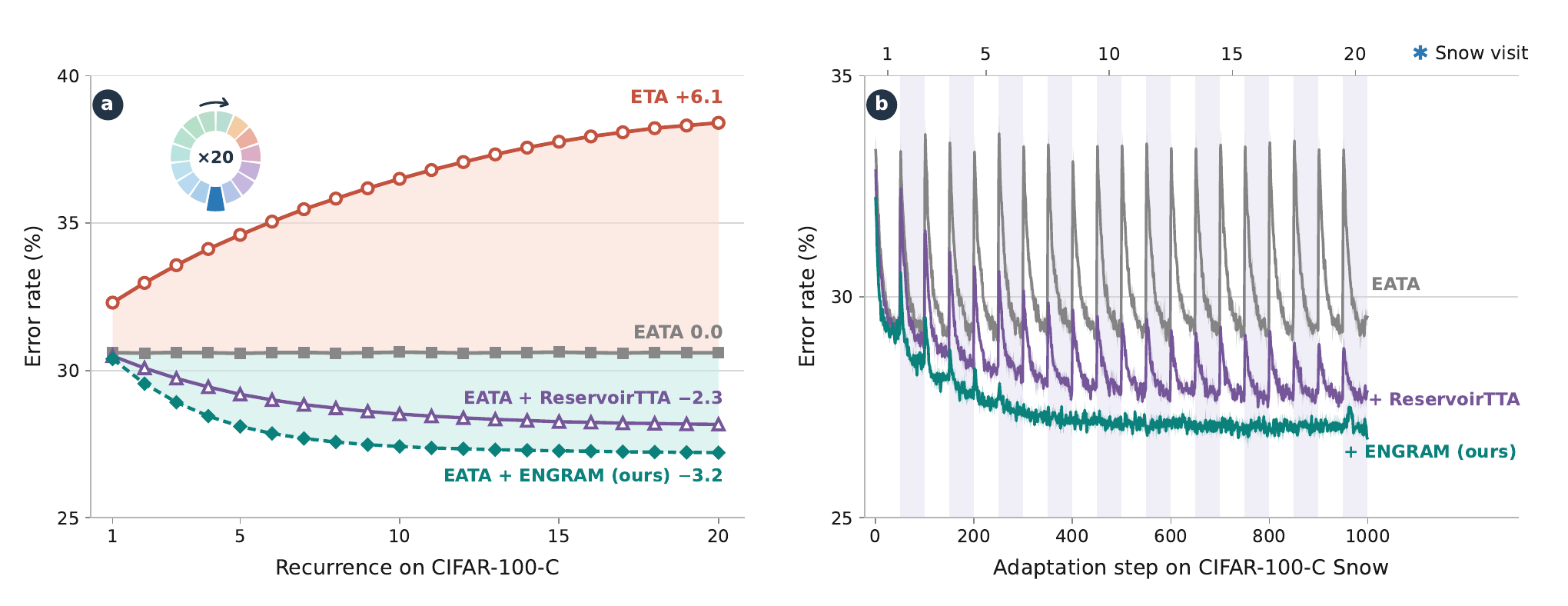}
\caption{\textbf{Recurring CIFAR-100-C.} (a) Mean error per recurrence over
the 15 corruptions. (b) Batch errors within successive Snow visits, with
other corruptions omitted from the display.}
\label{fig:recurrence}
\end{figure}

\begin{figure}[t]
\begin{minipage}[t]{0.65\linewidth}
\vspace{0pt}\centering
\includegraphics[width=\linewidth]{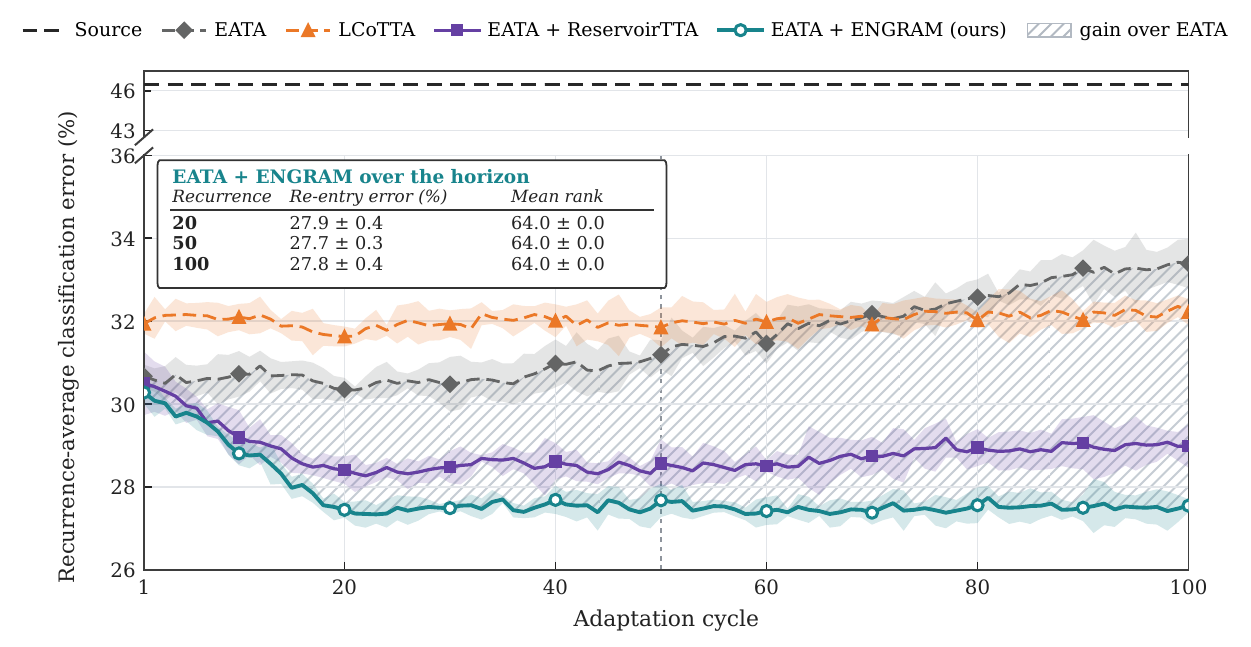}
\captionof{figure}{\textbf{Long-horizon recall.} CIFAR-100-C, batch size 64, five paired
seeds, $\pm1$ SD bands. The inset gives re-entry error and rank; the basis
is capped from recurrence 20.}
\label{fig:long_horizon}
\end{minipage}\hfill
\begin{minipage}[t]{0.32\linewidth}
\vspace{0pt}\centering
\captionof{table}{\textbf{Memory components.} CIFAR-100-C, recurrence 20.
RE: re-entry; Avg: visit mean error (\%). Five seeds.}
\label{tab:mechanisms-main}
\small\setlength{\tabcolsep}{5pt}\renewcommand{\arraystretch}{1.15}
\begin{tabular}{@{}lrr@{}}
\toprule
Variant & RE & Avg\\
\midrule
\rowcolor{blue!7}\method & \textbf{27.9} & \textbf{27.5}\\
No compensation & 34.6 & 32.8\\
Additive write & 88.4 & 85.2\\
Global decay & 33.2 & 30.5\\
Stop writes after 1 & 31.8 & 29.4\\
$\beta=1$ & 28.2 & 27.7\\
No carry & 32.4 & 30.1\\
\bottomrule
\end{tabular}
\end{minipage}
\end{figure}

\textbf{Re-entry and long horizons.}
\Cref{fig:recurrence} separates improvement across recurrences from adaptation within a visit.
Memory lowers re-adaptation error, with \method{} finishing below the matched expert pool. Its lower first-batch
errors on returning Snow visits show that the benefit is present from the first scored batch. Extending CIFAR-100-C CSC to 100 recurrences without resetting model, host, or memory state preserves the advantage over
EATA, its expert pool, and LCoTTA (\cref{fig:long_horizon}). The basis reaches its 64-direction cap by recurrence 20, while
re-entry error remains similar at recurrences 20 and 100 ($27.9\%$ and $27.8\%$). These results show sustained recall after basis growth stops.
\Cref{fig:toy_recurrence,tab:toy_envs} report first-batch and
visit-average errors; the figure also shows individual seeds.
\Cref{sec:mechanisms} examines how the memory components
contribute to recall.

\subsection{Memory mechanisms}
\label{sec:mechanisms}
The controlled experiments below use CIFAR-100-C with the EATA host. Full settings, including seed counts, are given in
\cref{app:diagnostic-protocol,app:carry-independent}.
Re-entry error is measured on the first returning batch,
and visit-average error over the full visit.

\textbf{Does compensation preserve adaptation?}
Removing compensation raises re-entry error by $6.7$ points
(\cref{tab:mechanisms-main}). Compensation preserves the adapted
parameters (\cref{prop:reduction}); numerical checks confirm reconstruction
and fixed-key host equivalence (\cref{app:mechanism_checks}). Full-target additive writes perform much worse because they repeatedly
add completed adjustments rather than correct retrieval error.
Stopping writes after the first recurrence weakens recall, whereas
immediate writes ($\beta=1$) remain close to the default.
This matches \cref{eq:filter-main}: $\beta$ controls consolidation speed,
while even immediate writes leave components outside the basis in the
residual. Sensitivity and source-anchored host controls appear in
\cref{fig:toy_sensitivity,fig:anchored}.

\begin{figure}[t]
\begin{minipage}[t]{0.53\linewidth}
\vspace{-10pt}\centering
\includegraphics[width=\linewidth]{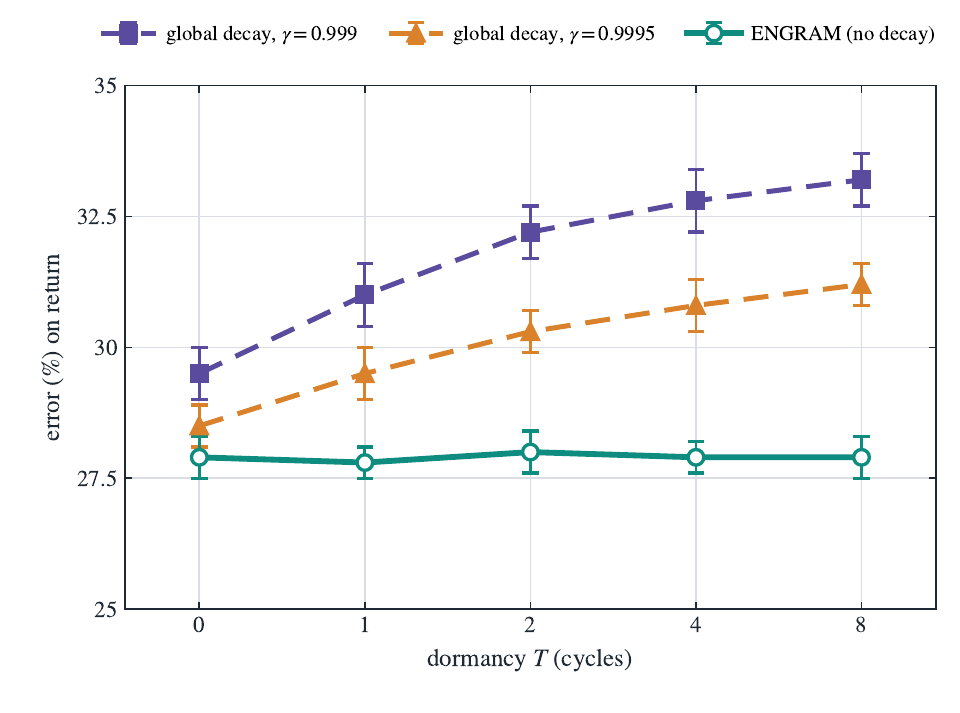}\par
\vspace{-6pt}
{\setlength{\abovecaptionskip}{2pt}%
\captionof{figure}{\textbf{Retention during absence.} CIFAR-100-C re-entry
error after $T$ cycles without a learned corruption; the default uses no
global decay.}
\label{fig:retention}}
\end{minipage}\hfill
\begin{minipage}[t]{0.44\linewidth}
\vspace{-10pt}\centering
{\setlength{\belowcaptionskip}{2pt}%
\captionof{table}{\textbf{Address quality.} CIFAR-100-C re-entry error (\%),
recurrence 20, five-seed mean $\pm$ SD; $\dagger$ uses domain identities.}
\label{tab:keys-main}}
{\scriptsize\setlength{\tabcolsep}{3pt}
\begin{tabular}{@{}lr@{}}
\toprule
Address / reference & Error\\
\midrule
Oracle pool$^\dagger$ & $\mathbf{26.54}\pm0.41$\\
Orthogonal keys$^\dagger$ & $27.02\pm0.35$\\
\rowcolor{blue!7}VGG keys (default) & $27.88\pm0.38$\\
Correlated keys & $36.81\pm0.65$\\
\bottomrule
\end{tabular}}

\par\vspace{3pt}
{\setlength{\belowcaptionskip}{2pt}%
\captionof{table}{\textbf{Preserving directions.} CIFAR-100-C visit-average
error (\%), recurrence 20; full ablation in \cref{tab:ablation}.}
\label{tab:growth-main}}
{\scriptsize\setlength{\tabcolsep}{3pt}
\begin{tabular}{@{}lccc@{}}
\toprule
Rank cap $r_{\max}$ & 16 & 32 & 64\\
\midrule
\rowcolor{blue!7}Append-only & \textbf{29.8} & \textbf{28.2} & \textbf{27.5}\\
Replace least-energy & 32.1 & 29.4 & 27.7\\
\bottomrule
\end{tabular}}
\end{minipage}
\end{figure}

\begin{table}[t]
\noindent
\begin{minipage}[t]{0.50\linewidth}
\vspace{0pt}
\caption{\textbf{Cross-task summary.} Error (\%, $\downarrow$),
except ACDC mIoU ($\uparrow$). Both rows use ETA for ViT-B/16
(recurrence 20), EATA for CCC (ResNet-50, stream mean) and styles
(mean over 20 cycles and source splits), and LoRA for ACDC
(recurrence 10). Protocols: \cref{app:extra}.}
\label{tab:extended-main}
\end{minipage}\hfill
\begin{minipage}[t]{0.47\linewidth}
\vspace{0pt}
\caption{\textbf{Unseen corruptions.} Mean error (\%, $\downarrow$) on ten
held-out ImageNet-C corruptions; ViT-B/16, severity 5. Baselines from
\citet{zhang2026moasepp}; per-corruption results in
\cref{tab:domain_generalization}.}
\label{tab:unseen-main}
\end{minipage}
\par\nointerlineskip
\noindent
\begin{minipage}[t]{0.50\linewidth}
\vspace{0pt}\centering
\small\setlength{\tabcolsep}{3.5pt}
\begin{tabular}{@{}lrrr@{}}
\toprule
& \multicolumn{2}{c}{ImageNet-C / ViT-B/16} & ImageNet-C\\
\cmidrule(lr){2-3}
Method & CSC & CDC & CCC\\
\midrule
ReservoirTTA & 31.8 & 32.9 & 58.4\\
\rowcolor{blue!7}\method & \textbf{30.4} & \textbf{31.5} & \textbf{56.6}\\
\midrule
& DomainNet-126 & PACS & ACDC$\uparrow$\\
\midrule
ReservoirTTA & 35.13 & 28.68 & 60.0\\
\rowcolor{blue!7}\method & \textbf{33.65} & \textbf{27.20} & \textbf{62.7}\\
\bottomrule
\end{tabular}
\end{minipage}\hfill
\begin{minipage}[t]{0.47\linewidth}
\vspace{0pt}\centering
\small\setlength{\tabcolsep}{6pt}
\begin{tabular}{@{}lr@{}}
\toprule
Method & Mean error\\
\midrule
Source & 53.3\\
TENT & 51.6\\
CoTTA & 52.6\\
ViDA & 43.7\\
MoASE & 41.0\\
MoASE++ & 39.8\\
\rowcolor{blue!7}EATA + \method & \textbf{38.5}\\
\bottomrule
\end{tabular}
\end{minipage}
\end{table}

\textbf{How does key overlap affect recall?}
Writes affect other reads in proportion to key overlap and projected
write error (\cref{eq:interference-main}). With the same rank cap,
re-entry error increases from $27.02\%$ with orthogonal keys to
$27.88\%$ with VGG keys and $36.81\%$ with deliberately correlated
keys (\cref{tab:keys-main}). 
Increasing rank from 8 to 64 reduces re-entry error
from 34.2\% to 27.9\% with VGG keys, but only from
38.5\% to 36.8\% with correlated keys (\cref{tab:capacity_keys}). These comparisons cover complete adaptation runs: changing keys
also affects subsequent updates and basis growth. Within-domain key variation separately perturbs model initialisation
(\cref{eq:read}); \cref{fig:toy_keys} measures both variation and overlap.
Global decay weakens stored reads even without key overlap
(\cref{prop:retention}). In \cref{fig:retention}, return error
increases with the length of absence under decay but remains
stable without it. Omitting decay avoids this loss, although
overlapping writes can still interfere.

\textbf{How do residual carry and capacity affect recall?}
The residual preserves adjustments not recovered by memory, but can
carry mismatched adjustments between conditions (\cref{eq:reentry-main}).
In the paired study under the main benchmark protocol (batch size 200), full carry lowers visit-average
error by $0.82$ points versus the expert pool and $0.75$ versus similarity
gating (\cref{tab:carry-independent,fig:carry-independent}).
These compare complete policies: gating also changes subsequent updates
and basis growth. With a shared offline basis, full carry and oracle
reset perform similarly (\cref{fig:toy_carry}), suggesting that basis
learning contributes to their difference under independent growth.

At rank 16, append-only growth achieves $29.8\%$ visit-average error,
compared with $32.1\%$ for least-energy replacement; the gap narrows
at rank 64 (\cref{tab:growth-main}). Replacement accommodates new
directions by discarding existing ones. Later-arriving corruptions
expose the same capacity limit (\cref{fig:toy_basis}): once the basis
is full, adjustments outside it remain available through the residual
but cannot be stored for recall. This corresponds to the unrepresented
mismatch in \cref{eq:reentry-main}, which bounds parameter error
without decomposing prediction error.

\subsection{Across architectures and tasks}
\label{sec:extended}


\textbf{Architectures and evolving streams.}
Gains over same-host ReservoirTTA extend to ViT-B/16, continuously
changing corruptions (CCC), and other tasks
(\cref{tab:extended-main}). Benefits also hold for visual prompt tuning (VPT)~\citep{jia2022visual} (\cref{tab:vit}) and under gradual-severity and
class-correlated shifts (\cref{tab:stress}).
However, outperforming the corresponding domain expert-based baseline
does not always mean improving on the host alone
(\cref{tab:fullprecision2}).


\textbf{Transfer to unseen conditions.}
Following \citet{zhang2026moasepp}, we adapt a ViT-B/16 with
EATA + \method{} on five ImageNet-C corruptions, then evaluate
on ten held-out corruptions. Adaptation, memory writes, and basis
growth are disabled, and the residual is set to zero. Each batch
uses the source parameters plus the adjustment retrieved from
memory. \method{} achieves $38.5\%$ mean error versus $39.8\%$
for MoASE++, with the lowest error on every held-out corruption
among the compared methods
(\cref{tab:unseen-main,tab:domain_generalization}).

\begin{figure}[t]
\centering
\includegraphics[width=\linewidth]{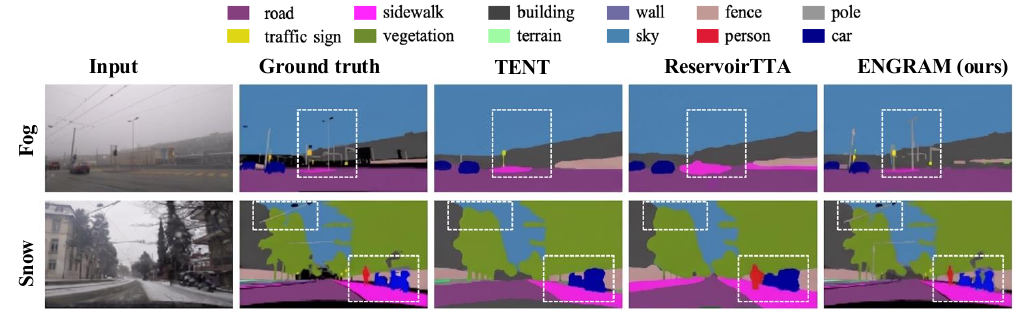}
\caption{\textbf{Qualitative Cityscapes$\to$ACDC results.}
ReservoirTTA and \method{} both use BECoTTA as the host.
Highlighted regions show boundaries and small structures.
Colours denote semantic classes.}
\label{fig:seg_qualitative}
\end{figure}

\begin{figure}[t]
\begin{minipage}[t]{0.54\linewidth}
\vspace{0pt}\centering
\includegraphics[width=\linewidth]{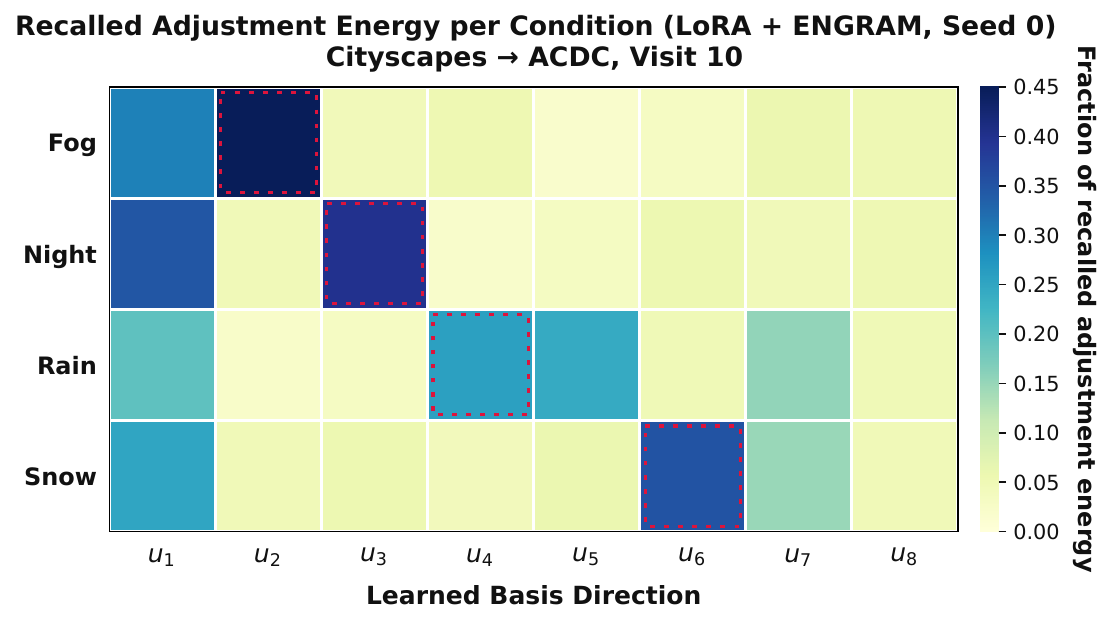}
\captionof{figure}{\textbf{Shared directions.} LoRA + \method{}, ACDC,
seed 0, recurrence 10. Cells are per-condition squared coefficients,
normalised over the displayed directions; outlined cells mark row maxima.}
\label{fig:basis-energy}
\end{minipage}\hfill
\begin{minipage}[t]{0.43\linewidth}
\vspace{0pt}\centering
\captionof{table}{\textbf{ACDC by condition.} SegFormer-B5 \citep{xie2021segformer},
recurrence-10 mIoU (\%, $\uparrow$). Baselines from
\citet{vray2025reservoirtta}; full results in \cref{tab:seg}.}
\label{tab:seg-main}
\scriptsize\setlength{\tabcolsep}{2.6pt}
\begin{tabular}{@{}lrrrr@{}}
\toprule
Method & Fog & Night & Rain & Snow\\
\midrule
Source & 69.1 & 40.3 & 59.7 & 57.8\\
TENT & 65.3 & 34.1 & 56.7 & 52.0\\
\;+ReservoirTTA & 67.6 & 38.5 & 58.0 & 54.7\\
\rowcolor{blue!7}\;+\method & 68.8 & 39.8 & 59.5 & 56.4\\
\midrule
CoTTA$^*$ & 71.2 & 39.9 & 63.3 & 59.8\\
\;+ReservoirTTA & 72.7 & 40.2 & 64.7 & 60.0\\
\rowcolor{blue!7}\;+\method & \textbf{74.9} & 42.0 & 66.6 & 61.8\\
BECoTTA & 72.5 & 40.8 & 64.8 & 60.3\\
\midrule
LoRA + ReservoirTTA & 72.4 & 41.4 & 64.9 & 61.2\\
\rowcolor{blue!7}LoRA + \method & \textbf{74.9} & \textbf{43.7} & \textbf{67.9} & \textbf{64.2}\\
\bottomrule
\end{tabular}
\end{minipage}
\end{figure}

\textbf{Object-level styles and segmentation.}
The DomainNet-126~\citep{peng2019moment} and PACS~\citep{li2017deeper} gains hold over 20 cycles and every source
split (\cref{tab:objects_full}). On
Cityscapes$\to$ACDC~\citep{sakaridis2021acdc}, LoRA + \method{} reaches
$62.7\%$ mIoU against $60.0\%$ for its matched pool; CoTTA$^*$ gains as
well, while TENT remains below Source in every condition at recurrence 10 (\cref{tab:seg-main}). \Cref{fig:seg_qualitative} provides qualitative examples of these boundary and small-structure differences.

\begin{figure}[t]
\centering
\includegraphics[width=\linewidth]{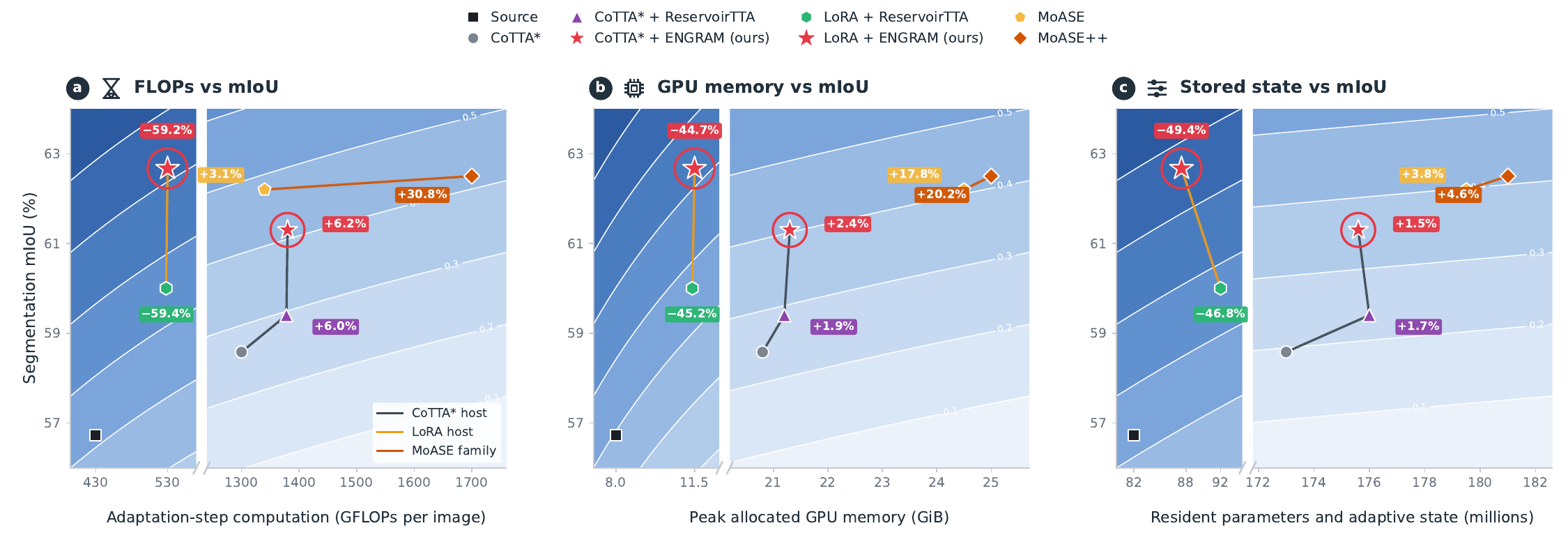}
\caption{\textbf{Segmentation accuracy and resource cost.} SegFormer-B5 \citep{xie2021segformer}, batch one: (a) adaptation-step computation, (b) peak GPU allocation,
(c) resident model and adaptive-state scalars. Deltas use CoTTA$^*$ as
the cost reference; shading only marks the direction of better trade-offs
(higher mIoU at lower cost). Interpret memory comparisons within the same host.}
\label{fig:cost}
\end{figure}

\Needspace{8\baselineskip}
\textbf{Shared directions and dense prediction.}
The learned basis is shared across conditions, not partitioned by them.
In \cref{fig:basis-energy}, $u_1$ carries energy under all four
conditions and Rain and Snow additionally share $u_7$; the display shows
the eight highest-energy directions, not the full basis. The segmentation
ablations show that rank alone does not explain recall
(\cref{tab:seg-ablation-main}). Removing compensation grows a larger basis
yet lowers mIoU, and global decay leaves the rank almost unchanged yet
weakens early-return performance.

\textbf{Computational and memory cost.}
\label{sec:allocation}
Relative to LoRA + ReservoirTTA, LoRA + \method{} uses $0.4\%$ more
computation, $0.9\%$ more peak GPU memory, and $4.9\%$ fewer stored
scalars (\cref{fig:cost}). ViT runtimes round to $3.0\times$ source
inference, with lower persistent state for \method{}
(\cref{tab:vit,tab:vit_resources}). Because LoRA and CoTTA$^*$
differ in adaptation cost, compare resources within each host,
including memory factors and working state
(\cref{app:impl,app:vit_resources}).

\begin{table}[H]
\noindent
\begin{minipage}[t]{0.54\linewidth}
\vspace{0pt}
\caption{\textbf{Segmentation ablations.} LoRA on ACDC, five seeds;
mIoU (\%, $\uparrow$). Final: recurrence 10. Early-return:
mIoU per ten-image window, averaged over conditions and
recurrences 2--10. $r$: mean final rank.
Details: \cref{tab:segmentation_ablation}.}
\label{tab:seg-ablation-main}
\end{minipage}\hfill
\begin{minipage}[t]{0.43\linewidth}
\vspace{0pt}
\caption{\textbf{Residual carry.} CIFAR-100-C with EATA, batch 200.
Visit-average error (\%, $\downarrow$) at recurrence 20; five paired seeds,
mean $\pm$ SD. Details: \cref{app:carry-independent}.}
\label{tab:carry-independent}
\end{minipage}
\par\nointerlineskip
\noindent
\begin{minipage}[t]{0.54\linewidth}
\vspace{0pt}\centering
\small\setlength{\tabcolsep}{3pt}
\begin{tabular}{@{}lrrr@{}}
\toprule
Variant & Final & Early & $r$\\
\midrule
LoRA host & 58.6 & 56.5 & --\\
LoRA + ReservoirTTA & 60.0 & 59.4 & --\\
No compensation & 57.2 & 56.2 & 58.4\\
No residual carry & 60.8 & 59.6 & 28.6\\
Global decay ($\gamma=.999$) & 61.1 & 59.2 & 45.8\\
Fixed after recurrence 1 & 60.4 & 60.1 & 16.0\\
\rowcolor{blue!7}LoRA + \method & \textbf{62.7} & \textbf{61.8} & 45.2\\
\bottomrule
\end{tabular}
\end{minipage}\hfill
\begin{minipage}[t]{0.43\linewidth}
\vspace{0pt}\centering
\small\setlength{\tabcolsep}{3pt}
\begin{tabular}{@{}lr@{}}
\toprule
Method & Error\\
\midrule
Source & $46.59\pm0.14$\\
EATA & $30.63\pm0.25$\\
\;+ReservoirTTA & $28.14\pm0.28$\\
\rowcolor{blue!7}\;+\method, gate & $28.07\pm0.26$\\
\rowcolor{blue!7}\;+\method, full & $\mathbf{27.32}\pm0.16$\\
\bottomrule
\end{tabular}
\end{minipage}
\end{table}

\FloatBarrier
\section{Conclusion}
\label{sec:conclusion}

\method{} enables a test-time adapter to reuse condition-dependent
adaptations through shared parameter directions. Experiments demonstrate
gains across corruption, style, and segmentation streams under recurring
and evolving shifts. Long-horizon and held-out evaluations show sustained
recall and transfer to unseen corruptions.

\textbf{Limitations.} Conditions with similar visual descriptors can
interfere in memory. Limited capacity prevents some new adjustments
from being stored for later recall. Memory can retain host errors and
adds resource costs. Our theory describes parameter updates;
it does not guarantee accuracy gains or convergence for every host.
\label{sec:mainend}
\subsubsection*{Reproducibility statement}
\Cref{sec:method,app:algo,app:impl} describe the algorithm, memory
settings, integration with existing TTA methods, and storage costs.
Proofs are given in \cref{app:proofs}. Protocols, ablations, seed counts,
and paired statistics are provided in \cref{app:toy,app:extra,app:additional}.

\subsubsection*{Ethics statement}
This work uses existing perception benchmarks under their original
licences. An inaccurate memory read or host update can degrade
predictions under shift, and although the method stores no samples, its
stored adjustments reflect the data seen during adaptation.

\subsubsection*{Statement on the use of large language models}
We used AI tools exclusively to polish the text, fix typos, improve wording, and check grammar. We did not use generative AI tools for methodology development, dataset creation, or reference compilation. The authors are fully responsible for verifying the manuscript, and experimental records.

\bibliography{references}
\bibliographystyle{iclr2027_conference}

\newpage
\appendix
\crefalias{section}{appendix}
\crefalias{subsection}{appendix}
\raggedbottom

\section{Algorithm and Implementation of Memory Updates}
\label{app:algo}
\Cref{alg:engram} specifies the default implementation used for
the reported experiments and state accounting, with explicit
residual storage and full carry-over. The host's auxiliary state
$\mathcal{S}_t$ contains quantities maintained in addition to the
adapted coordinates $\aff$, such as optimiser statistics, teacher
parameters, and sample buffers when present. Predictions
$\widehat{\bb{p}}_t$ follow the host's original prediction model
and timing. The completed parameters $\aff_t^+$ are recorded
after all host operations, including any restoration or
source-weight averaging.

\begin{algorithm}[h]
\caption{\textcolor{algRead}{\method: full carry-over and append-only growth}}
\label{alg:engram}
\begin{algorithmic}[1]
\Require Source parameters $\affsrc$; configured host
$\mathcal{H}$ and initial state $\mathcal{S}_0$; fixed key map $g$ with $\lVert g(\bb{x})\rVert_2=1$; settings from \cref{tab:memory-settings}
\State Initialise $\basis\in\R^{d\times0}$,
$\ltm\in\R^{0\times m}$, $\wm=\bar{\resid}=\bb{0}$,
$n=0$, $r=0$
\For{each unlabelled batch $\bb{x}_t$}
  \algphase{algRead}{Read}{Retrieve the current adjustment}
  \State $\key_t\leftarrow g(\bb{x}_t)$
  \State $\bb{a}_t\leftarrow\basis(\ltm\key_t)$;
  $\aff_t^-\leftarrow\affsrc+\bb{a}_t+\wm$
  \State Install $\aff_t^-$ in the existing parameter tensors
  \algphase{algAdapt}{Adapt}{Keep the host's update and prediction rules}
  \State $(\aff_t^+,\mathcal{S}_t,\widehat{\bb{p}}_t)
  \leftarrow\mathcal{H}(\aff_t^-,\mathcal{S}_{t-1};\bb{x}_t)$;
  emit $\widehat{\bb{p}}_t$
  \algphase{algWrite}{Write and compensate}{Store without changing the completed model}
  \State $\bb{y}_t\leftarrow\aff_t^+-\affsrc$;
  $\bb{e}_t\leftarrow\basis^\top\bb{y}_t-\ltm\key_t$
  \State $\ltm\leftarrow\ltm+\beta\bb{e}_t\key_t^\top$
  \State $\wm\leftarrow\bb{y}_t-\basis(\ltm\key_t)$
  \algphase{algGrow}{Grow}{Append directions without changing existing reads}
  \State $\bb{b}_t\leftarrow\wm-\basis(\basis^\top\wm)$
  \State $\bar{\resid}\leftarrow
  \lambda\bar{\resid}+(1-\lambda)\bb{b}_t$;
  $n\leftarrow n+1$
  \State $\bb{z}\leftarrow
  [\bar{\resid}-\basis(\basis^\top\bar{\resid})]/(1-\lambda^n)$
  \If{$n\ge n_{\min}$ and $r<\min(r_{\max},d)$ and
  $\lVert\bb{z}\rVert>\epsilon\lVert\bb{y}_t\rVert$}
    \State Re-orthogonalise $\bb{z}$ against $\basis$
    \If{$\lVert\bb{z}\rVert$ is numerically nonzero}
    \State $\bb{u}\leftarrow\bb{z}/\lVert\bb{z}\rVert$
    \State $\basis\leftarrow[\basis\ \bb{u}]$;
    $\ltm\leftarrow
    \begin{bmatrix}\ltm\\\bb{0}_{1\times m}\end{bmatrix}$
    \State $r\leftarrow r+1$;
    $\bar{\resid}\leftarrow\bb{0}$;
    $n\leftarrow0$
    \EndIf
  \EndIf
  \State Retain $\key_t$ for diagnostics and the optional carry ablation
\EndFor
\end{algorithmic}
\end{algorithm}

\textbf{Growth statistics.}
Between growth events the basis is fixed. We maintain a smoothed
adjustment outside this basis and normalise its averaging weights:
\begin{equation}
\begin{aligned}
\bar{\resid}&\leftarrow
\lambda\bar{\resid}+(1-\lambda)\Proj^\perp\wm_t,
\qquad n\leftarrow n+1,\\
\bb{z}&=\frac{\Proj^\perp\bar{\resid}}{1-\lambda^n},
\qquad \Proj^\perp=\bb{I}-\basis\basis^\top.
\end{aligned}
\label{eq:grow-candidate}
\end{equation}
Here $n$ counts batches since initialisation or the last appended
direction. The default minimum spacing is $n_{\min}=10$ batches.
The other growth settings are $\lambda=0.9$, $\epsilon=0.25$, and
$r_{\max}=64$; the write rate is $\beta=0.1$.
\Cref{tab:memory-settings} collects these values and their roles. A direction is appended only when three conditions hold at once: at
least $n_{\min}$ batches have passed since the initialisation or the last append, the rank is below its cap, and the bias-corrected candidate has norm above $\epsilon\lVert\bb{y}_t\rVert$. After an append, the running average
$\bar{\resid}$ and the counter $n$ are reset; otherwise their updated values are retained for the next batch. A candidate whose norm is numerically zero is discarded rather than normalised. Every projection outside the basis is
computed as $\bb{v}-\basis(\basis^\top\bb{v})$, so no dense $d\times d$
projector is required.

\textbf{Equivalent difference of reads.}
The residual is recomputed directly rather than optimised separately:
$\wm_t=\aff_t^+-\affsrc-\bb{A}_t\key_t$.
Substituting this identity into the next read gives the second line of
\cref{eq:read}. An equivalent full-carry implementation can therefore
update the previous working parameters using
$\bb{A}_{t-1}(\key_t-\key_{t-1})$ and compute growth from
$\Proj^\perp\bb{y}_t$, because
$\Proj^\perp\wm_t=\Proj^\perp\bb{y}_t$.
For a uniform expression starting at $t=1$, set
$\aff_0^+=\affsrc$, $\bb{A}_0=\bb{0}$, and
$\key_0=\bb{0}$; the last is an initialisation sentinel, not a batch
key. This equivalence holds in exact arithmetic; changing the order
of floating-point operations can introduce rounding differences.
The reported storage budgets count the explicit-residual
implementation, including its saved key, as specified in
\cref{app:impl}.

\textbf{Optional similarity gating.}
The carry ablation replaces $\wm_{t-1}$ in the read by
$h_t\wm_{t-1}$, where $h_1=1$ and
$h_t=\max(0,\ip{\key_{t-1}}{\key_t})^2$ for $t\ge2$.
Equivalently,
\begin{equation}
\aff_t^-
=\aff_{t-1}^+
+\bb{A}_{t-1}(\key_t-\key_{t-1})
-(1-h_t)\wm_{t-1}\qquad(t\ge2).
\label{eq:gated-read}
\end{equation}
The write, compensation, and growth rules remain unchanged.
The gate reduces residual carry when consecutive descriptors are
less similar, including differences caused by within-domain noise.
\Cref{fig:toy_carry,app:carry-independent} report the diagnostic
and main-protocol carry comparisons, respectively.

\textbf{Host state.}
Retrieved parameters are written into the host's existing tensors, so
they keep their optimiser associations. The host then updates its own
auxiliary state, such as optimiser moments and teacher parameters, by
its own rules; \method{} never restores a domain-specific copy of that
state. The write target uses the completed parameters $\aff_t^+$,
recorded after all host operations, including any restoration
or averaging towards the source weights. The memory algorithm uses no target labels, domain identifiers, or stream boundaries.

\section{Additional Theory and Proofs}
\label{app:theory}
\label{app:proofs}
We first establish properties of the implemented read--adapt--write
cycle, then analyse recurrence under additional assumptions and
derive the memory's representational limits. All identities are
stated in exact arithmetic. The source reference and adapted
coordinate system remain fixed throughout each run.
Unless stated otherwise, the write rate is constant with
$0<\beta\le1$.

Vector norms are Euclidean, matrix norms with subscript $2$ are
spectral, and $\lVert\cdot\rVert_F$ denotes the Frobenius norm.
Keys have unit norm, the columns of $\basis_t$ are orthonormal, and
$\bb{A}_t=\basis_t\ltm_t$ and $\Proj_t=\basis_t\basis_t^\top$ denote
the memory map and projector after batch $t$.

The write precedes basis growth. Since growth appends a zero row
to the coefficient map, it leaves $\bb{A}$ unchanged. Consequently,
including at growth events, the memory increment is
\begin{equation}
\bb{A}_t-\bb{A}_{t-1}
=\beta\Proj_{t-1}\bb{v}_t\key_t^\top,
\qquad
\bb{v}_t=\bb{y}_t-\bb{A}_{t-1}\key_t.
\label{eq:map-increment}
\end{equation}
This identity follows by multiplying the coefficient update by
$\basis_{t-1}$.

\subsection{Conservation and continuity}

\begin{proposition}[Conservation and continuity]
\label{prop:reduction}
For every batch,
\begin{equation}
\affsrc+\bb{A}_t\key_t+\wm_t=\aff_t^+.
\label{eq:conservation-app}
\end{equation}
For a carry factor $h_{t+1}\in[0,1]$, let
$\eta_t=\lVert\key_{t+1}-\key_t\rVert$. Then
\begin{align}
\aff_{t+1}^- -\aff_t^+
&=\bb{A}_t(\key_{t+1}-\key_t)+(h_{t+1}-1)\wm_t,
\label{eq:continuity-identity}\\
\lVert\aff_{t+1}^- -\aff_t^+\rVert
&\le\lVert\bb{A}_t\rVert_2\eta_t
+(1-h_{t+1})\lVert\wm_t\rVert.
\label{eq:continuity-bound}
\end{align}
For the similarity gate in \cref{eq:gated-read},
$h_{t+1}=\max(0,\ip{\key_t}{\key_{t+1}})^2$,
and $1-h_{t+1}\le\eta_t^2$.
For full carry and the specified similarity gate, a constant-key
interval reproduces the host's trajectory when entry parameters,
auxiliary state, batches, and random draws are matched.
This holds for any host, any $\beta\in[0,1]$, and across
basis-growth events.
\end{proposition}

\begin{proof}
The residual is defined by
$\wm_t=\bb{y}_t-\bb{A}_t\key_t$, where
$\bb{y}_t=\aff_t^+-\affsrc$, proving
\cref{eq:conservation-app}. Subtracting this identity from the next
read proves \cref{eq:continuity-identity}; the triangle inequality
gives \cref{eq:continuity-bound}.

For the gate, set $c=\ip{\key_t}{\key_{t+1}}$.
Unit norms imply $\eta_t^2=2(1-c)$. If $c\ge0$,
$1-h_{t+1}=1-c^2\le2(1-c)$; if $c<0$,
$1-h_{t+1}=1<2(1-c)$. On a constant key, both policies give
$h_{t+1}=1$ and hence $\aff_{t+1}^-=\aff_t^+$.
Applying the unchanged host transition with matched auxiliary
state and random draws then proves trajectory equivalence by
induction. Growth changes neither the map nor the residual, so
it does not affect this argument.
\end{proof}

This is equivalence to a host started from the same state at entry
to the interval. It does not assert equivalence to a host that
experienced a different history before entry, or restoration of
a returning domain's earlier optimiser or teacher state.

\subsection{Consolidation as a filtered host trajectory}

\begin{proposition}[The memory is a filtered host trajectory]
\label{prop:filter}
Consider a constant-key interval with a fixed basis and constant
write rate $0<\beta\le1$. Let $\Proj=\basis\basis^\top$,
$\rho=1-\beta$, and $\bb{q}_t=\bb{A}_t\key$. Index batches
locally from $t=1$, with $\bb{q}_0$ the read at interval entry.
Then
\begin{align}
\bb{q}_{t+1}
&=\rho\bb{q}_t+\beta\Proj\bb{y}_{t+1},\\
\bb{q}_t
&=\rho^t\bb{q}_0+
\beta\sum_{u=1}^{t}\rho^{t-u}\Proj\bb{y}_u.
\label{eq:filter-unrolled}
\end{align}
If $\bb{y}_t\to\bb{y}^*$, then
$\bb{q}_t\to\Proj\bb{y}^*$ and
$\wm_t\to(\bb{I}-\Proj)\bb{y}^*$.

If the host additionally satisfies
$\lVert\bb{y}_u-\bb{y}^*\rVert
\le a^u\lVert\bb{y}_0-\bb{y}^*\rVert$ for $0<a<1$,
where $\bb{y}_0$ is its displacement at interval entry, then
after $S$ batches
\begin{equation}
\begin{aligned}
\lVert\bb{q}_S-\Proj\bb{y}^*\rVert
\le{}&\rho^S\lVert\bb{q}_0-\Proj\bb{y}^*\rVert\\
&+\beta\left(\sum_{u=1}^{S}\rho^{S-u}a^u\right)
\lVert\bb{y}_0-\bb{y}^*\rVert.
\end{aligned}
\label{eq:memcontract}
\end{equation}
The geometric factor equals
$a(\rho^S-a^S)/(\rho-a)$ when $a\ne\rho$, and $Sa^S$ when
$a=\rho$.
\end{proposition}

\begin{proof}
Multiplying \cref{eq:map-increment} by the constant unit key gives
\[
\bb{q}_{t+1}
=\bb{q}_t+\beta\Proj(\bb{y}_{t+1}-\bb{q}_t)
=\rho\bb{q}_t+\beta\Proj\bb{y}_{t+1},
\]
because $\Proj\bb{q}_t=\bb{q}_t$. Iteration gives
\cref{eq:filter-unrolled}.
After subtracting $\Proj\bb{y}^*$,
\begin{equation}
\bb{q}_S-\Proj\bb{y}^*
=\rho^S(\bb{q}_0-\Proj\bb{y}^*)
+\beta\sum_{u=1}^{S}\rho^{S-u}\Proj(\bb{y}_u-\bb{y}^*).
\label{eq:filter-error}
\end{equation}
If the host converges, split the sum at an index beyond which its
error is arbitrarily small. The finite prefix tends to zero and
the remaining weights sum to at most one. This proves convergence
of the read; convergence of the residual follows from
$\wm_t=\bb{y}_t-\bb{q}_t$. For $\beta=1$, the same conclusions
follow directly from $\bb{q}_t=\Proj\bb{y}_t$.
Finally, apply the triangle inequality, $\lVert\Proj\rVert_2\le1$,
and the assumed host bound to \cref{eq:filter-error}. Evaluating
the finite geometric sum gives the two stated cases.
\end{proof}

The bound retains separate entry errors for the host and the
memory. Conservation does not make them equal. For example,
if the host reaches a fixed representable target immediately
but the entry read is zero, the unconsolidated fraction after
$S$ writes is $(1-\beta)^S$.
The proposition does not assume or establish convergence of an
arbitrary host; it describes what memory stores along its
completed trajectory.

\subsection{Retention and interference}

\begin{proposition}[Overlap-dependent retention]
\label{prop:retention}
For a fixed unit query $\key_\star$ and batch indices $s<T$,
\begin{align}
(\bb{A}_T-\bb{A}_s)\key_\star
&=\beta\sum_{t=s+1}^{T}
\ip{\key_t}{\key_\star}\Proj_{t-1}\bb{v}_t,
\label{eq:retention-identity}\\
\lVert(\bb{A}_T-\bb{A}_s)\key_\star\rVert
&\le\beta\sum_{t=s+1}^{T}
|\ip{\key_t}{\key_\star}|\,
\lVert\Proj_{t-1}\bb{v}_t\rVert.
\label{eq:retention-bound}
\end{align}
In particular:

\textnormal{(a) Orthogonal queries.}
If $\key_\star$ is orthogonal to every intervening write key,
its read is preserved exactly, including across growth events.

\textnormal{(b) Fixed-key visits.}
Suppose $(s,T]$ is partitioned into visits
$(s_\ell,e_\ell]$, $\ell=1,\ldots,L$, each using one fixed
key $\key^{(\ell)}$. Then
\begin{equation}
(\bb{A}_T-\bb{A}_s)\key_\star
=\sum_{\ell=1}^{L}
\ip{\key^{(\ell)}}{\key_\star}
(\bb{A}_{e_\ell}-\bb{A}_{s_\ell})\key^{(\ell)}.
\label{eq:visit-retention}
\end{equation}
Visits may use the same key repeatedly.

\textnormal{(c) Global decay.}
For an alternative rule
$\bb{A}_t=\gamma\bb{A}_{t-1}+\bb{b}_t\key_t^\top$,
where $0\le\gamma<1$ and $\bb{b}_t\in\R^d$, a query
orthogonal to every intervening key satisfies
\begin{equation}
\bb{A}_T\key_\star=\gamma^{T-s}\bb{A}_s\key_\star,
\qquad
\lVert(\bb{A}_T-\bb{A}_s)\key_\star\rVert
=(1-\gamma^{T-s})\lVert\bb{A}_s\key_\star\rVert.
\label{eq:global-decay}
\end{equation}
\end{proposition}

\begin{proof}
Sum \cref{eq:map-increment} and multiply by $\key_\star$ to
obtain \cref{eq:retention-identity}. The triangle inequality gives
\cref{eq:retention-bound}, and orthogonality gives part (a).

Within a fixed-key visit, every increment has the form
$\bb{b}_t\key^\top$. Thus
\[
(\bb{A}_{e}-\bb{A}_{s})\key_\star
=\ip{\key}{\key_\star}\sum_{t=s+1}^{e}\bb{b}_t,
\qquad
(\bb{A}_{e}-\bb{A}_{s})\key
=\sum_{t=s+1}^{e}\bb{b}_t.
\]
Summing over visits proves part (b).
For part (c), multiplying the decayed update by an orthogonal
query removes its write term at every step. Iteration then gives
\cref{eq:global-decay}.
\end{proof}

Part (b) concerns changes in the stored read. A stationary host
target can still produce interference while memory is catching
up. Part (c) quantifies loss relative to the read before dormancy;
it is not an error bound against an unknown domain optimum.
It applies specifically to global scaling combined with writes
along the active key.

\subsection{Proof and interpretation of the re-entry bound}

\begin{theorem}[Re-entry decomposition]
\label{thm:reentry}
Suppose the preceding batch has key $\key_j$ and completed
displacement $\bb{y}_j$. Let $\bb{A}$ and $\Proj$ denote the memory
map and basis projector after that batch. The next batch has key
$\key_i$ and carry factor $h\in[0,1]$. For reference displacements
$\bb{y}_j^*$ and $\bb{y}_i^*$, with $\Proj^\perp=\bb{I}-\Proj$,
\begin{equation}
\begin{aligned}
\lVert\aff_i^- -\affsrc-\bb{y}_i^*\rVert
\le{}&
\underbrace{\lVert\bb{A}\key_i-\Proj\bb{y}_i^*\rVert}
_{\text{retrieval error}}
+\underbrace{\lVert\Proj^\perp(h\bb{y}_j^*-\bb{y}_i^*)\rVert}
_{\text{out-of-basis mismatch}}
\\
&+\underbrace{h\lVert\Proj^\perp(\bb{y}_j-\bb{y}_j^*)\rVert}
_{\text{carried adaptation error}}
+\underbrace{h\lVert\Proj\bb{y}_j-\bb{A}\key_j\rVert}
_{\text{consolidation lag}}.
\end{aligned}
\label{eq:reentry-general}
\end{equation}
\end{theorem}

\begin{proof}[Proof of \cref{thm:reentry}]
Conservation on the preceding batch gives
$\wm_j=\bb{y}_j-\bb{A}\key_j$. The next initialisation is
therefore
$\aff_i^- -\affsrc=\bb{A}\key_i+h\wm_j$.
Since $\bb{A}\key_j$ lies in the basis, the residual decomposes as
\[
\wm_j=\Proj^\perp\bb{y}_j
+(\Proj\bb{y}_j-\bb{A}\key_j).
\]
Subtract $\bb{y}_i^*$ and add and subtract
$h\Proj^\perp\bb{y}_j^*$ to obtain the exact identity
\begin{equation}
\begin{aligned}
\aff_i^- -\affsrc-\bb{y}_i^*
={}&(\bb{A}\key_i-\Proj\bb{y}_i^*)
+\Proj^\perp(h\bb{y}_j^*-\bb{y}_i^*)\\
&+h\Proj^\perp(\bb{y}_j-\bb{y}_j^*)
+h(\Proj\bb{y}_j-\bb{A}\key_j).
\end{aligned}
\label{eq:reentry-identity}
\end{equation}
The triangle inequality proves the theorem.
\end{proof}

For the default full-carry policy, the same calculation can be
written without a reference for the preceding condition:
\begin{equation}
\begin{aligned}
\aff_i^- -\affsrc-\bb{y}_i^*
={}&(\bb{A}\key_i-\Proj\bb{y}_i^*)
+(\Proj\bb{y}_j-\bb{A}\key_j)\\
&+\Proj^\perp(\bb{y}_j-\bb{y}_i^*).
\end{aligned}
\label{eq:reentry-short-identity}
\end{equation}
The triangle inequality gives \cref{eq:reentry-main}. The first
two vectors lie in the basis and the third is orthogonal to it.
The four-term theorem expands the third vector around the
preceding condition's reference displacement and additionally
allows gated carry-over.

The consolidation-lag term in \cref{eq:reentry-general} is the mismatch between the preceding host's
completed displacement within the basis and its stored read.
It vanishes when that displacement is fully consolidated,
irrespective of whether the host has reached its reference state.
The preceding condition $j$ is the one immediately before the
return; it need not be an earlier visit to condition $i$.
The vector decomposition is exact. Error vectors in the same
subspace can cancel, so summing their norms gives an upper bound
on parameter error. 

For fixed displacements, references, and carry factor, appending
directions cannot increase either of the two orthogonally projected terms in \cref{eq:reentry-general}.
However, a new direction initially has zero coefficients, so
growth may increase retrieval error and within-basis
consolidation lag even though it leaves the model and all
memory reads unchanged.
The theorem therefore does not assert monotonic improvement
of the total bound under growth.

\subsection{Recall across repeated visits}

The next result studies an idealised process with stationary
keys, a fixed basis, and contracting visit dynamics. It is
separate from the identities above, which do not require the
host or the induced visit map to be linear.

\begin{proposition}[Idealised recurrence]
\label{prop:recurrence}
Let $\key_1,\ldots,\key_K\in\R^m$ be linearly independent
unit keys, let $\bb{K}=[\key_1,\ldots,\key_K]$ and
$\bb{G}=\bb{K}^\top\bb{K}$, and fix the basis. Index
completed visits by $n$, with $\ltm_0=\bb{0}$.
Each visit $n$ uses one key $\key_{j_n}$ and changes the map
only along that key:
$\ltm_{n+1}-\ltm_n=\bb{g}_n\key_{j_n}^\top$.
Assume stationary coefficient targets $\hat{\coef}_j^*\in\R^r$
and visit dynamics
\begin{equation}
\ltm_{n+1}\key_{j_n}-\hat{\coef}_{j_n}^*
=\bb{T}_{j_n}(\ltm_n\key_{j_n}-\hat{\coef}_{j_n}^*)
+\bb{\xi}_n,
\label{eq:visit-assumption}
\end{equation}
where $\bb{T}_j\in\R^{r\times r}$ are fixed,
$\lVert\bb{T}_j\rVert_2\le a<1$, $a\ge0$, and
$\lVert\bb{\xi}_n\rVert\le\bar n$.
The disturbances may depend on the history and need not have
zero mean. Their uniform bound is an assumption.

Let $\ltm^*$ be the minimum-Frobenius-norm map satisfying
$\ltm^*\key_j=\hat{\coef}_j^*$ for every $j$, and let
$\bb{E}_n=\ltm_n-\ltm^*$.

\textnormal{(a) Independent uniform visits.}
If each $j_n$ is sampled uniformly and independently of the
process history before visit $n$, then
\begin{equation}
\begin{aligned}
\mathbb{E}\lVert\bb{E}_n\rVert_F^2
\le{}&
\left(1-\frac{(1-a^2)\lambda_{\min}(\bb{G})}{2K}\right)^n
\lVert\bb{E}_0\rVert_F^2\\
&+\frac{2K(1+a^2)}{(1-a^2)^2\lambda_{\min}(\bb{G})}
\bar n^2.
\end{aligned}
\label{eq:recurrence-random}
\end{equation}

\textnormal{(b) Fixed cyclic visits.}
For a fixed order visiting every key once per cycle, there is
a $\theta<1$ such that, at cycle boundaries,
\begin{equation}
\lVert\bb{E}_{\ell K}\rVert_F
\le\theta^\ell\lVert\bb{E}_0\rVert_F
+\frac{K\bar n(1-\theta^\ell)}{1-\theta}.
\label{eq:recurrence-cyclic}
\end{equation}
Without disturbance, the memory converges to $\ltm^*$ in mean square
under (a) and in norm at cycle boundaries under (b). With disturbance,
part (b) gives limiting upper bound $K\bar n/(1-\theta)$ at cycle boundaries.
\end{proposition}

\begin{proof}
Write $\bb{E}=\ltm_n-\ltm^*$ and $\key=\key_{j_n}$.
The active-key update and unit norm give
\[
\bb{g}_n=(\bb{T}_{j_n}-\bb{I})\bb{E}\key+\bb{\xi}_n,
\qquad
\bb{E}_{n+1}
=\bb{E}(\bb{I}-\key\key^\top)
+(\bb{T}_{j_n}\bb{E}\key+\bb{\xi}_n)\key^\top.
\]
The two terms are orthogonal in the Frobenius inner product.
Consequently,
\begin{equation}
\lVert\bb{E}_{n+1}\rVert_F^2
=\lVert\bb{E}\rVert_F^2-\lVert\bb{E}\key\rVert^2
+\lVert\bb{T}_{j_n}\bb{E}\key+\bb{\xi}_n\rVert^2.
\label{eq:visit-energy}
\end{equation}
For $a>0$, Young's inequality with
$\eta=(1-a^2)/(2a^2)$ gives
\[
\lVert\bb{T}_{j_n}\bb{E}\key+\bb{\xi}_n\rVert^2
\le\frac{1+a^2}{2}\lVert\bb{E}\key\rVert^2
+\frac{1+a^2}{1-a^2}\bar n^2.
\]
Substitution yields
\begin{equation}
\lVert\bb{E}_{n+1}\rVert_F^2
\le\lVert\bb{E}\rVert_F^2
-\frac{1-a^2}{2}\lVert\bb{E}\key\rVert^2
+\frac{1+a^2}{1-a^2}\bar n^2.
\label{eq:visit-bound}
\end{equation}
For $a=0$, \cref{eq:visit-energy} directly gives a stronger
bound and hence also \cref{eq:visit-bound}.

Let $\mathcal{S}=\operatorname{span}\{\key_1,\ldots,\key_K\}$.
The rows of the minimum-norm map $\ltm^*$ lie in $\mathcal{S}$.
Because $\ltm_0=\bb{0}$ and each update is along a key,
the rows of every $\bb{E}_n$ also lie in $\mathcal{S}$.
For an independent uniform choice of $j_n$, conditionally on
the past,
\[
\mathbb{E}\big[\lVert\bb{E}_n\key_{j_n}\rVert^2
\mid\bb{E}_n\big]
=\frac{1}{K}\lVert\bb{E}_n\bb{K}\rVert_F^2
\ge\frac{\lambda_{\min}(\bb{G})}{K}
\lVert\bb{E}_n\rVert_F^2.
\]
The inequality uses the positive spectrum of
$\bb{K}\bb{K}^\top$ on $\mathcal{S}$, which equals that
of $\bb{G}$. Taking expectations in \cref{eq:visit-bound}
therefore gives a scalar recursion with contraction factor
$c=1-(1-a^2)\lambda_{\min}(\bb{G})/(2K)$ and additive
term $B=(1+a^2)\bar n^2/(1-a^2)$.
Iteration gives
$\mathbb{E}\lVert\bb{E}_n\rVert_F^2
\le c^n\lVert\bb{E}_0\rVert_F^2+B(1-c^n)/(1-c)$,
which implies \cref{eq:recurrence-random}. This is the same
key-span argument used in randomized projection analyses
\citep{strohmer2009randomized}.

For cyclic visits, define the noise-free operator
\[
\mathcal{L}_j(\bb{E})
=\bb{E}(\bb{I}-\key_j\key_j^\top)
+\bb{T}_j\bb{E}\key_j\key_j^\top.
\]
The exact energy identity implies
\[
\lVert\mathcal{L}_j(\bb{E})\rVert_F^2
\le\lVert\bb{E}\rVert_F^2
-(1-a^2)\lVert\bb{E}\key_j\rVert^2.
\]
Every visit is non-expansive. Equality of input and output
norms requires $\bb{E}\key_j=\bb{0}$, in which case the
visit leaves $\bb{E}$ unchanged. Equality over an entire
cycle would require orthogonality to every key. For matrices
whose rows lie in $\mathcal{S}$, this is possible only for
$\bb{E}=\bb{0}$. Compactness of the unit sphere in this
finite-dimensional subspace gives a one-cycle operator norm
$\theta<1$. The zero-dimensional case is immediate.
The $K$ disturbances propagated through non-expansive visits
have total norm at most $K\bar n$. Thus
\[
\lVert\bb{E}_{(\ell+1)K}\rVert_F
\le\theta\lVert\bb{E}_{\ell K}\rVert_F+K\bar n.
\]
Iteration proves \cref{eq:recurrence-cyclic}.
\end{proof}

\textbf{Connection to re-entry.}
If the targets are
$\hat{\coef}_j^*=\basis^\top\bb{y}_j^*$, then
\[
\lVert\basis\ltm_n\key_j-\Proj\bb{y}_j^*\rVert
=\lVert\bb{E}_n\key_j\rVert
\le\lVert\bb{E}_n\rVert_F.
\]
Under these assumptions, part (a) controls the retrieval term
of \cref{thm:reentry} in mean square; part (b) controls it
at cycle boundaries.

\textbf{Scope of the result.}
The assumed visit map is a condition on the induced memory
dynamics. \Cref{prop:filter} bounds memory error using separate
host and memory entry errors; it does not establish linearity
or contraction of the visit map. The zero initialisation keeps the rows of $\ltm_n$ in the stationary-key span. An arbitrary initial component orthogonal
to that span persists without affecting those reads, so
convergence of the entire map to $\ltm^*$ need not hold. Stationary keys and targets, a fixed basis, fixed visit operators, and bounded disturbances
need not hold in deployment. In particular, variable visit
lengths can change the visit operator, and a cyclic schedule
does not satisfy the sampling assumption in part (a).
The result explains how key conditioning and visit quality
can affect recall under explicit idealisations. It does not
guarantee lower classification error or a universal minimum
visit length. Controlled diagnostics in \cref{sec:controlled}
examine departures from these assumptions.

\subsection{Representational capacity}
\label{app:capacity}

Let $\bb{K}=[\key_1,\ldots,\key_N]\in\R^{m\times N}$
contain the keys and
$\bb{V}=[\bb{v}_1^*,\ldots,\bb{v}_N^*]\in\R^{d\times N}$
the desired displacements. Write
$\Proj_{\bb{K}}=\bb{K}^{\dagger}\bb{K}$ for the orthogonal
projector onto the row space of $\bb{K}$, where
$\bb{K}^{\dagger}$ is the Moore--Penrose pseudoinverse.

\begin{proposition}[Exact limit of a rank-$r$ map]
\label{prop:capacity}
For $0\le r\le\min(d,m)$,
\begin{equation}
\min_{\operatorname{rank}(\bb{A})\le r}
\lVert\bb{A}\bb{K}-\bb{V}\rVert_F^2
=\lVert\bb{V}(\bb{I}-\Proj_{\bb{K}})\rVert_F^2
+\sum_{j>r}\sigma_j(\bb{V}\Proj_{\bb{K}})^2,
\label{eq:capacity-rank}
\end{equation}
where the singular values $\sigma_j$ are ordered from largest
to smallest. For a fixed orthonormal basis $\basis$,
\begin{equation}
\min_{\ltm}\lVert\basis\ltm\bb{K}-\bb{V}\rVert_F^2
=\lVert(\bb{I}-\basis\basis^\top)\bb{V}\rVert_F^2
+\lVert\basis\basis^\top\bb{V}
(\bb{I}-\Proj_{\bb{K}})\rVert_F^2.
\label{eq:capacity-fixed-basis}
\end{equation}
\end{proposition}

\begin{proof}
Every attainable output $\bb{Y}=\bb{A}\bb{K}$ satisfies
$\bb{Y}\Proj_{\bb{K}}=\bb{Y}$. Orthogonal decomposition
on the right therefore gives
\[
\lVert\bb{A}\bb{K}-\bb{V}\rVert_F^2
=\lVert\bb{V}(\bb{I}-\Proj_{\bb{K}})\rVert_F^2
+\lVert\bb{A}\bb{K}-\bb{V}\Proj_{\bb{K}}\rVert_F^2.
\]
Because $\operatorname{rank}(\bb{A}\bb{K})\le r$, the
second term is bounded below by the squared singular-value
tail in \cref{eq:capacity-rank}. Let $\bb{Y}_r$ be the
rank-at-most-$r$ truncated singular value decomposition of
$\bb{V}\Proj_{\bb{K}}$. Its row space lies in that of
$\bb{K}$, so $\bb{Y}_r\Proj_{\bb{K}}=\bb{Y}_r$.
The map $\bb{A}=\bb{Y}_r\bb{K}^{\dagger}$ satisfies
$\bb{A}\bb{K}=\bb{Y}_r$ and
$\operatorname{rank}(\bb{A})\le\operatorname{rank}(\bb{Y}_r)
\le r$, attaining the bound.

For a fixed basis, orthogonal decomposition on the left gives
\[
\lVert\basis\ltm\bb{K}-\bb{V}\rVert_F^2
=\lVert(\bb{I}-\basis\basis^\top)\bb{V}\rVert_F^2
+\lVert\ltm\bb{K}-\basis^\top\bb{V}\rVert_F^2.
\]
The least-squares minimum of the second term is
$\lVert\basis^\top\bb{V}(\bb{I}-\Proj_{\bb{K}})\rVert_F^2$,
attained by
$\ltm=\basis^\top\bb{V}\bb{K}^{\dagger}$.
Orthonormality of $\basis$ gives
$\lVert\basis^\top\bb{V}(\bb{I}-\Proj_{\bb{K}})\rVert_F^2
=\lVert\basis\basis^\top\bb{V}
(\bb{I}-\Proj_{\bb{K}})\rVert_F^2$,
proving \cref{eq:capacity-fixed-basis}.
\end{proof}

The first result separates incompatible linear relationships
between keys and target displacements from insufficient map
rank. Identical keys requiring different displacements are one
example of the first limitation. With linearly independent keys,
$\Proj_{\bb{K}}=\bb{I}$, so this term vanishes even when
the keys are poorly conditioned. The fixed-basis result
additionally exposes directions missing from the chosen basis.

These are best-achievable representation errors with no bound
on the map norm. They do not imply that online writes or
append-only growth attain the optimum. Poorly conditioned independent keys can weaken the convergence
bound in \cref{prop:recurrence} and require sensitive maps.
For independent keys, exact interpolation additionally requires
$\operatorname{rank}(\bb{V})\le r$; with a fixed basis, the
targets must lie in its span.

\section{Implementation Details}
\label{app:impl}

\textbf{Resource measurements.}
We profile segmentation resource costs using a SegFormer-B5 backbone on an NVIDIA RTX PRO 6000 GPU, and Cityscapes$\to$ACDC
inputs at $960\times540$ resolution with batch size one.

\subsection{Memory settings}

\Cref{tab:memory-settings} lists all five numerical settings of the
default memory procedure. The write rate controls consolidation and the
rank cap limits the number of shared directions; the other three decide
when a smoothed adjustment is added to the basis and are choices of the
growth heuristic. These defaults are shared across hosts, backbones, datasets, and
tasks; budget and sensitivity experiments vary the indicated settings. The
sensitivity sweeps there vary the write rate, growth threshold, averaging factor, and rank cap with the minimum spacing held at ten batches; they measure how much the CIFAR-100-C results depend on these settings, not whether the settings are optimal on other backbones or datasets.

\begin{table}[h]
\centering
\caption{\textbf{Default memory settings.} Budget and sensitivity
experiments override the indicated setting; the host retains its
own published configuration.}
\label{tab:memory-settings}
\small
\begin{tabular}{lcl}
\toprule
Setting & Value & Role\\
\midrule
Write rate $\beta$ & $0.1$ & Fraction of coefficient error written per batch\\
Rank cap $r_{\max}$ & $64$ & Maximum number of shared directions\\
Growth threshold $\epsilon$ & $0.25$ & Required magnitude relative to $\lVert\bb{y}_t\rVert$\\
Averaging factor $\lambda$ & $0.9$ & Smoothing of out-of-basis adjustments\\
Minimum spacing $n_{\min}$ & $10$ & Batches before the next possible growth event\\
\bottomrule
\end{tabular}
\end{table}

\subsection{Style descriptors}
We use the ImageNet-pretrained VGG-19 encoder without batch normalisation, kept fixed throughout adaptation. Features at
zero-based indices $[2,5,7]$ have $64$, $128$, and $128$ channels,
respectively, giving $m=320$. Each descriptor coordinate is the
logarithm of a channel variance pooled over the batch and spatial
positions. Coordinate means and standard deviations are estimated
once from $1{,}000$ descriptors using the reference protocol's
$2{,}000$ source-image allowance. The descriptor is standardised coordinate-wise and normalised to unit length.

Numerical safeguards include positive floors for variances and
source standard deviations, and a fixed unit-vector fallback for
a numerically zero standardised descriptor. In the unified-codebase
comparisons of \cref{tab:main}, ReservoirTTA and \method{} use
identical VGG-19 weights, feature hooks, image preprocessing,
source calibration, numerical floors, and fallback rules.
Appearance statistics can also reflect image content and class
composition, so domain separation is measured rather than assumed.

\paragraph{Choice of extractor and layers.}
We adopt the shallow VGG-19 features used by
\citet{vray2025reservoirtta} to isolate the memory mechanism
from changes in style extraction. Their published ablation
compares eight VGG layer configurations on CIFAR-100-C.
Layers $[2,5,7]$ achieve final errors of $28.38\%$ (CSC)
and $28.40\%$ (CDC), within $0.02$ points of the best
CSC result and lowest under CDC. Their separate extractor
comparison reports $28.57\%$ stream-average error with VGG
versus $30.69\%$ with source-backbone features. The effect of
alternative layer groups or newer visual encoders on associative recall remains untested; improved condition separation must also preserve within-condition key stability.

The segmentation configuration uses the current
image descriptor at batch size one. Dense, rectified,
and sparse key encodings are controlled addressing ablations
defined in \cref{app:toy}.

\subsection{Host integration and optimisation}

Our experiments use CNN and transformer backbones, adapting
normalisation scales and biases, prompt tokens, or low-rank
adapter parameters according to the host. The recalled
initialisation is copied into the host's existing parameter
tensors to preserve their optimiser associations. The host
then completes its adaptation step, including any regularisation,
sharpness-aware passes, restoration, or source-weight averaging,
before memory records the updated parameters. Optimiser moments,
teacher parameters, sample buffers, and filters follow the host's
update rules and are not stored or restored separately for each
domain. Each method retains the host's prediction model and timing,
including teacher-based prediction where applicable, while using
its own memory retrieval and parameter-combination procedure.

For recurring classification, host settings follow
\citet[Table~10]{vray2025reservoirtta}. CIFAR-10-C and CIFAR-100-C
use batch size $200$ and learning rate $10^{-3}$ with Adam,
except for SAR's SGD optimiser. ImageNet-C with ResNet-50 uses
SGD, learning rate $2.5\times10^{-4}$, and batch size $64$.
Source models follow the reference protocol and
RobustBench~\citep{croce2021robustbench}.

For the additional protocols in \cref{app:extra}, ViT-B/16 uses
SGD with learning rate $2.5\times10^{-4}$ ($10^{-4}$ for CCC
and SAR) and batch size $64$; DomainNet-126 uses SGD with
learning rate $2.5\times10^{-4}$ and batch size $128$; and
PACS uses Adam with learning rate $10^{-3}$ and batch size $64$.
The CCC stream follows \citet{press2023rdumb}.

\textbf{LoRA adaptation.}
On Cityscapes$\to$ACDC, SegFormer-B5 uses Adam and batch size
$1$. The LoRA rows use the BECoTTA configuration adopted by
\citet{vray2025reservoirtta}, with learning rate $6\times10^{-7}$
and stochastic restoration disabled; the other segmentation
configurations use $7.5\times10^{-6}$. ReservoirTTA and \method
use the same BECoTTA adaptation loss and adapter configuration,
including adapter rank, target modules, scaling, initialisation,
and dropout. The adapter rank $r_{\mathrm{LoRA}}$ is distinct
from the memory rank cap $r_{\max}$, which limits the number
of shared parameter-adjustment directions stored by \method.

\textbf{Prompt adaptation.}
The VPT rows use ReservoirTTA's visual-prompt adaptation
configuration for ViT-B/16, following the prompt parameterisation
used by DPCore~\citep{vray2025reservoirtta}. Both memory methods
retain this configuration's prompt count, placement,
initialisation, trainable parameters, and adaptation objective
without modification. The corresponding host prediction model
and timing are also retained.

\subsection{State and computation}

The explicit-residual implementation stores $\basis$ ($dr$ values),
$\ltm$ ($rm$), the residual and growth average ($2d$), and a saved
key ($m$). Three logical int64 counters contribute $24$ bytes.
With $b$ bytes per floating-point value, the counted state occupies
\[
b\,[r(d+m)+2d+m]+24
\]
bytes. Here $b=4$ for float32 and $b=8$ for float64;
mixed-precision allocations are counted separately.
At the same precision, this is smaller than $K$ stored
$d$-dimensional parameter vectors exactly when
\[
b\,[r(d+m)+2d+m]+24<bKd.
\]
For $m=d$, the condition reduces to
$r<(K-3)/2-12/(bd)$.
Storage therefore depends on the coefficient map and working
state as well as the basis. The rank and pool-size settings in
\cref{tab:matched_budget} specify capacity limits.

These counts include array payload and logical counters.
They exclude the source and working backbones, host state
(including sample buffers), the fixed style encoder and source
calibration, routing metadata, temporary workspace, and object
overhead. \method{} adds no exemplar buffer.

Excluding the host and style encoder, memory operations require
$\mathcal{O}(r(d+m)+d)$ arithmetic per batch, including residual
updates and growth statistics. Appending a direction requires
$\mathcal{O}(dr)$ orthogonalisation. The style encoder adds one
forward pass per batch.

\section{Benchmark Diagnostics and Additional Results}
\label{app:toy}

\subsection{Retention and recall on recurring corruptions}
\label{sec:controlled}

We use CIFAR-100-C to examine how the memory operations affect recall,
interference, and adaptation. The primary diagnostic combines the
ResNeXt-29 backbone with EATA and repeats the 15 severity-5 corruptions
for 20 recurrences. Methods receive identical batches within each run.
These experiments complement the benchmark comparison in
\cref{tab:main}; the diagnostic stream and seed assignments are specified below.

\begin{figure}[H]
\centering
\includegraphics[width=\linewidth]{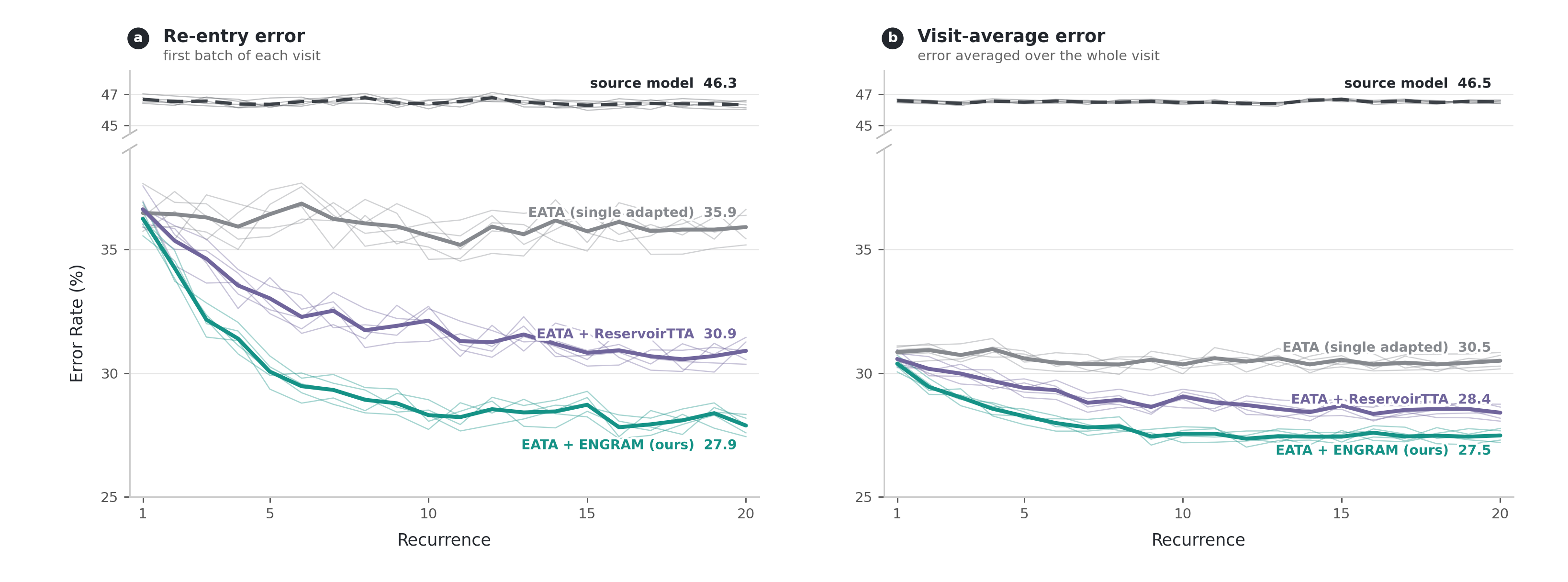}
\caption{\textbf{Recall on CIFAR-100-C.}
EATA with ResNeXt-29 under recurring severity-5 corruptions:
(a) first-batch re-entry error and (b) visit-average error.
Thin lines show five paired seeds; bold lines show their means.}
\label{fig:toy_recurrence}
\end{figure}

\textbf{Recall improves across visits.}
\Cref{fig:toy_recurrence} separates first-batch re-entry error from
visit-average error and shows the five seed trajectories.
At recurrence 20, EATA has a re-entry error of $35.9\%$, compared with
$30.9\%$ for ReservoirTTA and $27.9\%$ for \method. Their corresponding
visit-average errors are $30.5\%$, $28.4\%$, and $27.5\%$.
Thus, the benefit extends to the first prediction after a domain returns.
The paired error differences are reported in \cref{tab:toy_stats};
\cref{tab:toy_envs} provides analogous comparisons on CIFAR-10-C and ImageNet-C.

\textbf{Recall depends on keys and capacity.}
\Cref{tab:capacity_keys} varies the rank cap and address geometry.
Increasing capacity improves recall with orthogonal or natural VGG
keys, but highly correlated keys remain a limitation even at the
larger cap. \Cref{fig:toy_basis} examines how finite capacity affects
later-arriving domains. The budget comparison in
\cref{tab:matched_budget} and the separate key intervention in
\cref{app:key-geometry} distinguish these two limitations.

\subsection{Component ablations and sensitivity}
\label{sec:ablations}

\Cref{tab:ablation} evaluates the memory components on CIFAR-100-C.
Removing residual compensation raises re-entry error from $27.9\%$
to $34.6\%$. An additive full-target write raises it to $88.4\%$:
repeatedly adding completed displacements accumulates stored values
instead of correcting the current retrieval error.
Freezing writes after the first recurrence gives $31.8\%$, showing
the value of continued consolidation. Eliminating residual carry-over
gives $32.4\%$, whereas immediate transfer ($\beta=1$) gives $28.2\%$.
The comparison of append-only growth and least-energy replacement
also favours preserving existing directions at the tested budgets.

\begin{figure}[!t]
\centering
\includegraphics[width=\linewidth]{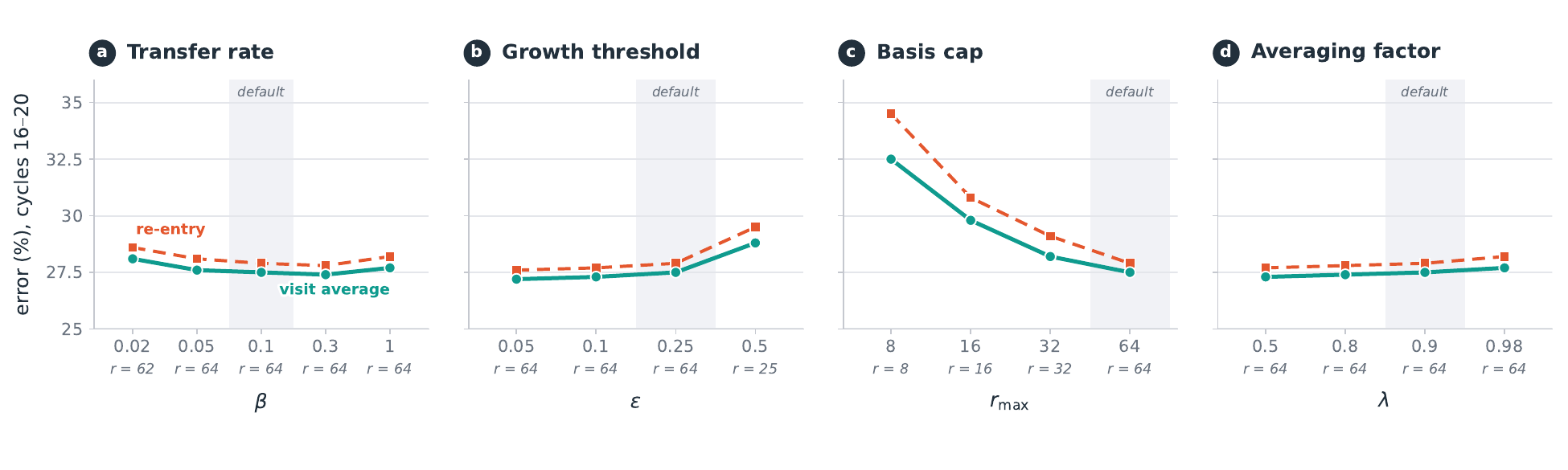}

\caption{\textbf{Memory-setting sensitivity.} CIFAR-100-C, two paired seeds;
errors average recurrences 16--20. Four settings vary; growth spacing remains
ten batches. Grey annotations give mean learned rank.}
\label{fig:toy_sensitivity}
\end{figure}

Global memory decay increases re-entry error after a domain is
withheld (\cref{fig:retention}). The key-noise experiment in
\cref{fig:toy_carry} favours full carry-over over similarity gating
in the tested streams. \Cref{fig:toy_sensitivity} varies the four
memory settings: changing $\beta$ from $0.02$ to $1$ changes late-stream
error by less than one percentage point, while the growth threshold
and rank cap affect both error and the number of stored directions.
These results describe sensitivity on this benchmark; they do not
establish that the same settings are optimal for every dataset.

\subsection{Diagnostic protocol}
\label{app:diagnostic-protocol}
\textbf{Data, host, and stream.}
The source model is a ResNeXt-29 trained on clean CIFAR-100.
The adapted vector contains the affine scale and shift parameters
of its normalisation layers. Keys use the fixed pre-trained VGG-19
encoder and source calibration described in \cref{app:impl}.
The EATA host uses unlabelled test batches, reliable-sample filtering,
and its source-anchored regularisation; labels are used only to score predictions. Standard CSC cycles through 15 severity-5 corruptions in a fixed order for 20 cycles of 50 batches per corruption. The short-visit setting halves the visit length to 25 batches and
doubles the number of cycles to 40, preserving total exposure
(15,000 batches, 1,000 per corruption) at batch size 64.
Corruption order, host and memory settings remain unchanged,
with no resets between visits. Unless otherwise specified, results
are evaluated at recurrence 20, corresponding to cycle 40 in the
short-visit setting under matched exposure. Sensitivity and
key-noise curves average recurrences 16--20, while
\cref{tab:capacity_keys} averages re-entry errors over
recurrences 18--20.

\textbf{Paired runs.}
The main diagnostic comparisons, component ablations, additional
benchmarks, and weight-ensembled-host experiment use five paired
seeds $\{0,\ldots,4\}$. Carry-policy curves and sensitivity sweeps
use two paired seeds $\{0,1\}$. Seeds control within-domain sampling
and, for CDC, domain order and duration. Within each experiment,
methods receive identical streams for a given seed. The 100-recurrence
long-horizon experiment (\cref{fig:long_horizon}) and the 20-recurrence
diagnostic experiment (\cref{fig:toy_recurrence}) use separate runs.
Standard deviations use denominator $n-1$, and confidence intervals
are computed from per-seed paired differences. Batch-level observations
are not treated as independent replicates. These repeats measure
sensitivity to stream sampling. Comparisons across architectures
and datasets appear in \cref{tab:toy_envs}.

\textbf{Storage comparisons.}
The pool in \cref{tab:matched_budget} is limited to $K$ adapted
parameter states, whereas \method is limited to $r_{\max}$ shared
directions. The pool's parameter stores require $Kd$ scalars;
the memory factors require $r_{\max}(d+m)$, in addition to the
working state detailed in \cref{app:impl}. Setting $K=r_{\max}$
therefore compares similar nominal capacities when $d\gg m$,
but does not by itself impose identical byte budgets.
The table should be interpreted as a capacity comparison.
The oracle pool in \cref{tab:capacity_keys} receives domain identities
and serves as a reference with privileged routing information.

\begin{table}[H]
\caption{\textbf{Capacity and addressing.} CIFAR-100-C re-entry error (\%),
recurrences 18--20. The oracle pool uses domain identities. The 15 terminal
reference displacements have numerical rank 15, not the trajectory's rank.
``Captured'' averages their individually normalised energy in the learned
basis. Norm, coverage, and final rank refer to $r_{\max}=8$.}
\label{tab:capacity_keys}
\centering\scriptsize
\setlength{\tabcolsep}{2.5pt}
\begin{tabular}{l cc c cc ccc}
\toprule
& & & pool & \multicolumn{2}{c}{\method re-entry (\%)} & \multicolumn{3}{c}{\method, $r_{\max}{=}\rev{8}$}\\
\cmidrule(lr){5-6}\cmidrule(lr){7-9}
Keys & Condition & Reference rank & re-entry & $r_{\max}{=}\rev{8}$ & $r_{\max}{=}64$ & $\lVert\bb{A}\rVert_2$ & captured (\%) & Final Rank\\
\midrule
Oracle (One-Hot) & Orthogonal & 15 & 26.5 & \rev{\textbf{33.8}} & \rev{\textbf{27.0}} & \rev{15.2} & \rev{53.3} & \rev{8} \\
\rowcolor{blue!7}VGG Descriptors & Natural Overlap & 15 & 26.5 & \rev{34.2} & \rev{27.9} & \rev{12.4} & \rev{51.0} & \rev{8} \\
Collinear (Blended) & Highly Correlated & 15 & 26.5 & \rev{38.5} & \rev{36.8} & \rev{7.6} & \rev{32.1} & \rev{8} \\
\bottomrule
\end{tabular}
\end{table}

\subsection{Retention, address geometry, and capacity}

\begin{figure}[H]
\centering
\includegraphics[width=\linewidth]{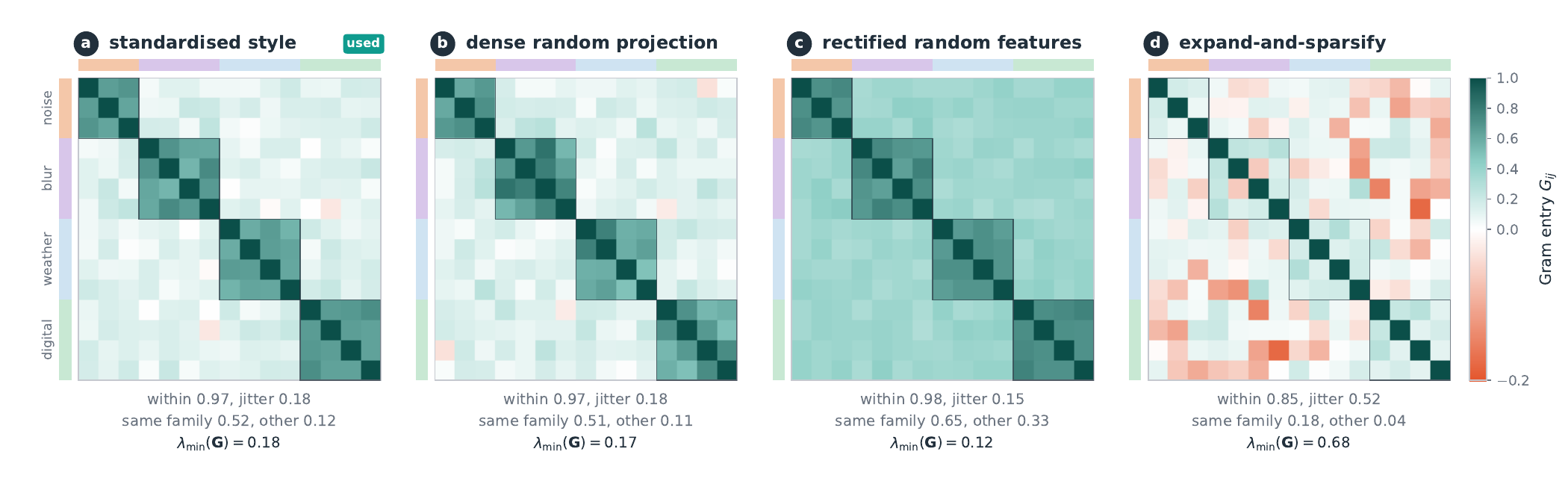}
\caption{\textbf{Geometry of CIFAR-100-C keys.}
Gram matrices of the 15 corruption keys under four encodings,
grouped by corruption family. Summaries report within-domain cosine
similarity, consecutive-batch jitter, within- and across-family overlap,
and the minimum Gram eigenvalue. The encodings trade address separation
against consistency across batches; VGG descriptors are used in the main evaluation.}
\label{fig:toy_keys}
\end{figure}

\Cref{fig:retention} measures return error after withholding a corruption.
The default avoids decay applied to the entire memory; interference
from writes with overlapping keys remains possible
(\cref{prop:retention}). \Cref{tab:ablation} reports the component
comparisons, and \cref{fig:toy_keys} measures the overlap and
batch-to-batch variation of alternative key encodings.

\begin{table}[H]
\caption{\textbf{Memory components and basis growth.} CIFAR-100-C, ResNeXt-29,
five seeds; error (\%) and learned rank $r$ at recurrence 20. Blue identifies
the complete method or append-only growth. Bold compares errors within each
rank-budget block. $\dagger$ uses domain boundaries.}
\label{tab:ablation}
\centering
\scriptsize
\setlength{\tabcolsep}{5pt}
\begin{tabular}{l ccc}
\toprule
Variant & re-entry (\%) & visit-average (\%) & $r$\\
\midrule
\rowcolor{blue!7}\method (default) & \textbf{27.9} & \textbf{27.5} & 64 \\
no residual compensation & 34.6 & 32.8 & 42 \\
full-target additive write & 88.4 & 85.2 & 8 \\
global decay $\gamma{=}0.999$ & 33.2 & 30.5 & 64 \\
writes frozen after cycle 1 & 31.8 & 29.4 & 48 \\
dense random keys & 28.4 & 27.9 & 64 \\
rectified random keys & 28.5 & 28.0 & 56 \\
$\beta{=}1.0$ (immediate transfer) & 28.2 & 27.7 & 64 \\
similarity gate $h=\max(0,\langle\mathbf{k}_{t-1},\mathbf{k}_t\rangle)^2$ & 28.6 & 28.1 & 45 \\
no carry-over ($h=0$) & 32.4 & 30.1 & 18 \\
oracle residual reset at switches$^\dagger$ & 28.3 & 27.7 & 47 \\
\midrule
\rowcolor{blue!7}budget $r_{\max}{=}16$, append-only & \textbf{30.8} & \textbf{29.8} & 16 \\
budget $r_{\max}{=}16$, least-energy replacement & 33.4 & 32.1 & 16 \\
\midrule
\rowcolor{blue!7}budget $r_{\max}{=}32$, append-only & \textbf{29.1} & \textbf{28.2} & 32 \\
budget $r_{\max}{=}32$, least-energy replacement & 30.5 & 29.4 & 32 \\
\midrule
\rowcolor{blue!7}budget $r_{\max}{=}64$, append-only (default) & \textbf{27.9} & \textbf{27.5} & 64 \\
budget $r_{\max}{=}64$, least-energy replacement & 28.1 & 27.7 & 64 \\
\bottomrule
\end{tabular}
\end{table}

\Cref{fig:toy_sensitivity} reports sensitivity to the transfer rate,
growth threshold, averaging factor, and rank cap.
\Cref{tab:matched_budget} compares the pool and shared basis under
increasing nominal capacities.

\begin{table}[H]
\caption{\textbf{Nominal-capacity comparison.}
CIFAR-100-C, ResNeXt-29, 15 corruptions and 20 recurrences;
visit-average error (\%) at recurrence 20 ($r_{\max}=8$ from \cref{fig:toy_sensitivity}).
The pool stores at most $K$ adapted states, while \method{}
learns at most $r_{\max}$ shared directions.
Equal nominal capacities do not imply equal storage
in bytes (\cref{app:impl}).}
\label{tab:matched_budget}
\centering\small\setlength{\tabcolsep}{8pt}
\begin{tabular}{@{}lrrrr@{}}
\toprule
Pool capacity $K$ & 4 & 8 & 12 & 16\\
\midrule
ReservoirTTA ($K$ states) & 29.8 & 29.1 & 28.6 & \textbf{28.4}\\
\midrule
Basis rank cap $r_{\max}$ & 8 & 16 & 32 & 64\\
\midrule
\rowcolor{blue!7}\method ($r_{\max}$ directions) & 32.5 & 29.8 & \textbf{28.2} & \textbf{27.5}\\
\bottomrule
\end{tabular}
\end{table}

\subsection{Paired statistics and additional benchmarks}

\Cref{tab:toy_stats} reports paired differences across five runs,
with negative values favouring \method. The confidence intervals
use the Student-$t$ distribution with four degrees of freedom.
\Cref{tab:toy_envs} extends the re-entry and visit-average comparison
to CIFAR-10-C and ImageNet-C.

\Cref{tab:paired_main} reports paired final-error gains for all
30 main benchmark comparisons. Of these, 26 have 95\%
confidence intervals excluding zero; the remaining four
show no statistically significant difference.

\begin{table}[H]
\caption{\textbf{Paired differences at recurrence 20.}
Five seeds; mean $\pm$ sample standard deviation of the error
difference (percentage points), pointwise $95\%$ Student-$t$
confidence interval, and $t$ statistic. Negative favours \method.}
\label{tab:toy_stats}

\centering\scriptsize
\begin{tabular}{l l c c c}
\toprule
Setting & Comparison & $\Delta$ (points) & $95\%$ CI & $t$\\
\midrule
CIFAR-100-C, re-entry & \method $-$ ETA (single model) & $-9.49 \pm 1.12$ & $[-10.88, -8.10]$ & -19.0 \\
CIFAR-100-C, re-entry & \method $-$ ReservoirTTA & $-3.02 \pm 0.57$ & $[-3.73, -2.32]$ & -11.9 \\
CIFAR-100-C, visit average & \method $-$ ETA (single model) & $-9.67 \pm 0.28$ & $[-10.02, -9.33]$ & -77.8 \\
CIFAR-100-C, visit average & \method $-$ ReservoirTTA & $-0.92 \pm 0.33$ & $[-1.34, -0.51]$ & -6.2 \\
{weight-ensembled host, re-entry} & {\method $-$ EATA (single model)} & {$-8.05 \pm 1.65$} & {$[-10.10, -6.00]$} & {-10.9} \\

{weight-ensembled host, visit average} & {\method $-$ EATA (single model)} & {$-2.99 \pm 0.30$} & {$[-3.37, -2.62]$} & {-22.0} \\

\bottomrule
\end{tabular}
\end{table}

\begin{table}[t]
\caption{\textbf{Recall on two further benchmarks.}
Five paired seeds under the CSC protocol of Table~\ref{tab:main};
classification error (\%) at recurrence 20.
The single model uses EATA. Re-entry is the first-batch error;
average is the visit-average error.}
\label{tab:toy_envs}
\centering\small\setlength{\tabcolsep}{8pt}
\begin{tabular}{@{}lrrrr@{}}
\toprule
& \multicolumn{2}{c}{CIFAR-10-C / WRN-28} & \multicolumn{2}{c}{ImageNet-C / ResNet-50}\\
\cmidrule(lr){2-3}\cmidrule(lr){4-5}
Method & Re-entry & Average & Re-entry & Average\\
\midrule
EATA & 20.6 & 18.1 & 61.8 & 56.4\\
+ReservoirTTA & 17.7 & 16.6 & 54.5 & 51.2\\
\rowcolor{blue!7}+\method & \textbf{16.5} & \textbf{16.1} & \textbf{50.8} & \textbf{50.1}\\
\bottomrule
\end{tabular}
\end{table}

\begin{table}[H]
\caption{\textbf{Paired gains on recurring corruption benchmarks.}
Final-error reduction (ReservoirTTA minus \method) in percentage
points at recurrence 20. Five paired seeds; pointwise 95\%
Student-$t$ confidence intervals ($df=4$).
Positive values favour \method.}
\label{tab:paired_main}
\centering
\scriptsize
\setlength{\tabcolsep}{6pt}
\begin{tabular}{@{}lcc@{}}
\toprule
Host & CSC gain [95\% CI] & CDC gain [95\% CI]\\
\midrule
\multicolumn{3}{l}{\textit{CIFAR-10-C / WRN-28}}\\
TENT  & $+1.05\ [0.79,1.31]$ & $+0.94\ [0.63,1.25]$\\
ETA   & $+0.62\ [0.43,0.81]$ & $+0.56\ [0.33,0.79]$\\
SAR   & $+0.03\ [-0.10,0.16]$ & $-0.02\ [-0.17,0.13]$\\
EATA  & $+0.43\ [0.26,0.60]$ & $+0.47\ [0.28,0.66]$\\
ROID$^*$ & $+0.28\ [0.14,0.42]$ & $+0.36\ [0.18,0.54]$\\
\midrule
\multicolumn{3}{l}{\textit{CIFAR-100-C / ResNeXt-29}}\\
TENT  & $+0.14\ [-0.41,0.69]$ & $+0.09\ [-0.50,0.68]$\\
ETA   & $+1.20\ [0.93,1.47]$ & $+1.09\ [0.78,1.40]$\\
SAR   & $+1.72\ [1.38,2.06]$ & $+1.62\ [1.25,1.99]$\\
EATA  & $+0.82\ [0.60,1.04]$ & $+0.91\ [0.63,1.19]$\\
ROID$^*$ & $+0.52\ [0.31,0.73]$ & $+0.64\ [0.40,0.88]$\\
\midrule
\multicolumn{3}{l}{\textit{ImageNet-C / ResNet-50-BN}}\\
TENT  & $+2.35\ [1.93,2.77]$ & $+2.24\ [1.79,2.69]$\\
ETA   & $+1.42\ [1.16,1.68]$ & $+1.34\ [1.05,1.63]$\\
SAR   & $+1.84\ [1.54,2.14]$ & $+1.73\ [1.39,2.07]$\\
EATA  & $+1.13\ [0.91,1.35]$ & $+1.06\ [0.81,1.31]$\\
ROID$^*$ & $+0.78\ [0.59,0.97]$ & $+0.88\ [0.65,1.11]$\\
\bottomrule
\end{tabular}
\end{table}

\subsection{Residual carry and learned directions}

\begin{figure}[H]
\centering
\includegraphics[width=\linewidth]{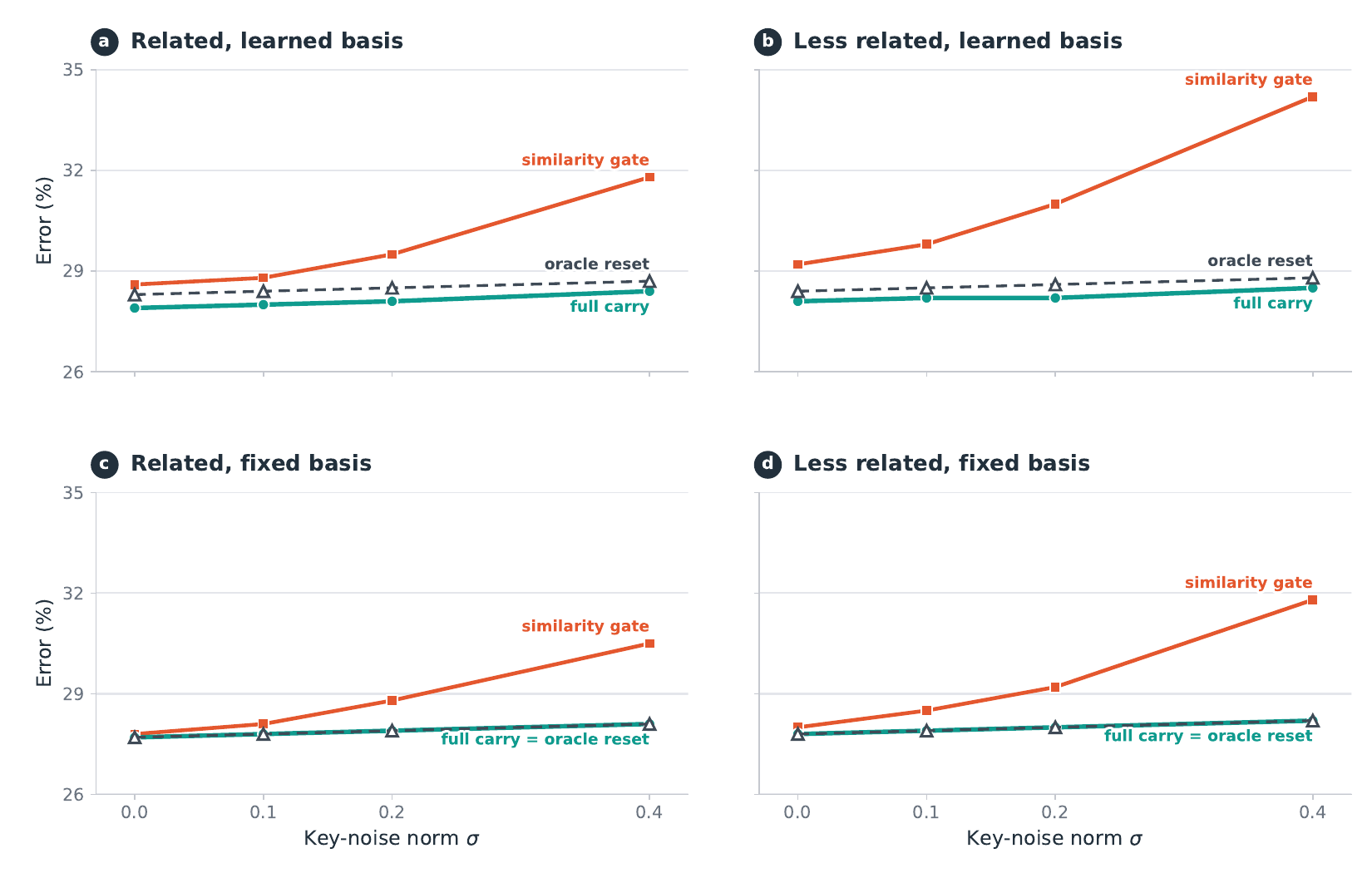}
\caption{\textbf{Carry policies under key noise.}
CIFAR-100-C, two paired streams and identical rank caps;
$\sigma$ is the norm of additive noise injected before key normalisation.
(a,b) Each policy learns its own basis.
(c,d) Policies use the terminal full-carry basis from seed 0,
held fixed as an offline representation control.
Curves show mean error over recurrences 16--20.}
\label{fig:toy_carry}
\end{figure}

\Cref{fig:toy_carry} compares full carry-over, similarity gating,
and an oracle residual reset at domain switches.
Policies are first allowed to learn their own bases; a second
comparison fixes a common basis obtained from the terminal
full-carry run. The latter is an offline diagnostic, since that
basis uses information from the complete stream.
Under this common representation, full carry and oracle reset
have similar errors. Their difference with independently grown
bases indicates that carry policy also affects which directions
are learned. Similarity gating attenuates the residual even within
a domain when successive keys differ, explaining its sensitivity
to descriptor noise in this experiment.

\paragraph{Order and descriptor stress tests.}
We further test random per-recurrence permutations, reversed
corruption order, shorter visits with matched total exposure,
and perturbed descriptors using five paired seeds
(\cref{tab:order_stress}). Full carry retains lower errors than
ReservoirTTA, similarity gating, and no carry in every tested
setting. Fresh order permutations increase its re-entry and
visit-average errors by only 0.18 and 0.13 points, respectively;
at key perturbation norm 0.40, the increases are 0.54 and
0.43 points.

\begin{table}[t]
\caption{\textbf{Order and descriptor stress tests.}
CIFAR-100-C/ResNeXt-29/EATA, batch size 64 (Appendix~D.3).
All settings use 15,000 batches across 15 corruptions,
with 20 cycles of 50 batches per corruption or 40 cycles
of 25 batches for short visits.
Re-entry (top) and visit-average (bottom) errors (\%, $\downarrow$)
are computed per seed across all corruptions in the final cycle
using the first batch and all batches of each visit, respectively.
Results are mean $\pm$ sample SD over five paired seeds.
Rank reports full carry (top) and similarity gate (bottom).}
\label{tab:order_stress}
\centering
\footnotesize
\setlength{\tabcolsep}{2pt}
\renewcommand{\arraystretch}{1.15}
\begin{tabular}{@{}lccccc@{}}
\toprule
Stress condition
& ReservoirTTA
& \shortstack{ENGRAM\\Full carry}
& \shortstack{ENGRAM\\Gate}
& \shortstack{ENGRAM\\No carry}
& \shortstack{Final rank\\Full / gate}\\
\midrule
Fixed CSC order
& \shortstack{$30.90\pm0.46$\\$28.40\pm0.29$}
& \shortstack{\textbf{27.88}$\pm$0.38\\\textbf{27.48}$\pm$0.24}
& \shortstack{$28.62\pm0.41$\\$28.09\pm0.28$}
& \shortstack{$32.41\pm0.49$\\$30.12\pm0.35$}
& \shortstack{$64.0\pm0.0$\\$45.0\pm2.1$}\\
Random order
& \shortstack{$31.04\pm0.49$\\$28.48\pm0.31$}
& \shortstack{\textbf{28.06}$\pm$0.42\\\textbf{27.61}$\pm$0.26}
& \shortstack{$28.94\pm0.45$\\$28.31\pm0.30$}
& \shortstack{$32.54\pm0.52$\\$30.20\pm0.37$}
& \shortstack{$64.0\pm0.0$\\$43.8\pm2.4$}\\
Reversed order
& \shortstack{$30.94\pm0.45$\\$28.43\pm0.28$}
& \shortstack{\textbf{27.93}$\pm$0.39\\\textbf{27.51}$\pm$0.25}
& \shortstack{$28.68\pm0.42$\\$28.13\pm0.29$}
& \shortstack{$32.45\pm0.50$\\$30.15\pm0.36$}
& \shortstack{$64.0\pm0.0$\\$44.6\pm2.3$}\\
Short visits
& \shortstack{$31.42\pm0.52$\\$28.76\pm0.33$}
& \shortstack{\textbf{28.24}$\pm$0.43\\\textbf{27.72}$\pm$0.27}
& \shortstack{$28.85\pm0.46$\\$28.28\pm0.31$}
& \shortstack{$33.18\pm0.56$\\$30.68\pm0.40$}
& \shortstack{$64.0\pm0.0$\\$42.4\pm2.6$}\\
Key perturbation 0.10
& \shortstack{$31.18\pm0.48$\\$28.59\pm0.31$}
& \shortstack{\textbf{28.01}$\pm$0.39\\\textbf{27.58}$\pm$0.25}
& \shortstack{$28.84\pm0.44$\\$28.26\pm0.30$}
& \shortstack{$32.58\pm0.51$\\$30.24\pm0.36$}
& \shortstack{$64.0\pm0.0$\\$43.2\pm2.5$}\\
Key perturbation 0.20
& \shortstack{$31.65\pm0.53$\\$28.92\pm0.35$}
& \shortstack{\textbf{28.14}$\pm$0.42\\\textbf{27.69}$\pm$0.27}
& \shortstack{$29.48\pm0.49$\\$28.74\pm0.34$}
& \shortstack{$32.89\pm0.54$\\$30.46\pm0.39$}
& \shortstack{$64.0\pm0.0$\\$39.8\pm2.8$}\\
Key perturbation 0.40
& \shortstack{$32.74\pm0.64$\\$29.68\pm0.42$}
& \shortstack{\textbf{28.42}$\pm$0.46\\\textbf{27.91}$\pm$0.30}
& \shortstack{$31.82\pm0.61$\\$30.45\pm0.44$}
& \shortstack{$33.62\pm0.62$\\$31.04\pm0.45$}
& \shortstack{$64.0\pm0.0$\\$31.4\pm3.2$}\\
\bottomrule
\end{tabular}
\end{table}

\begin{figure}[H]
\centering
\includegraphics[width=\linewidth]{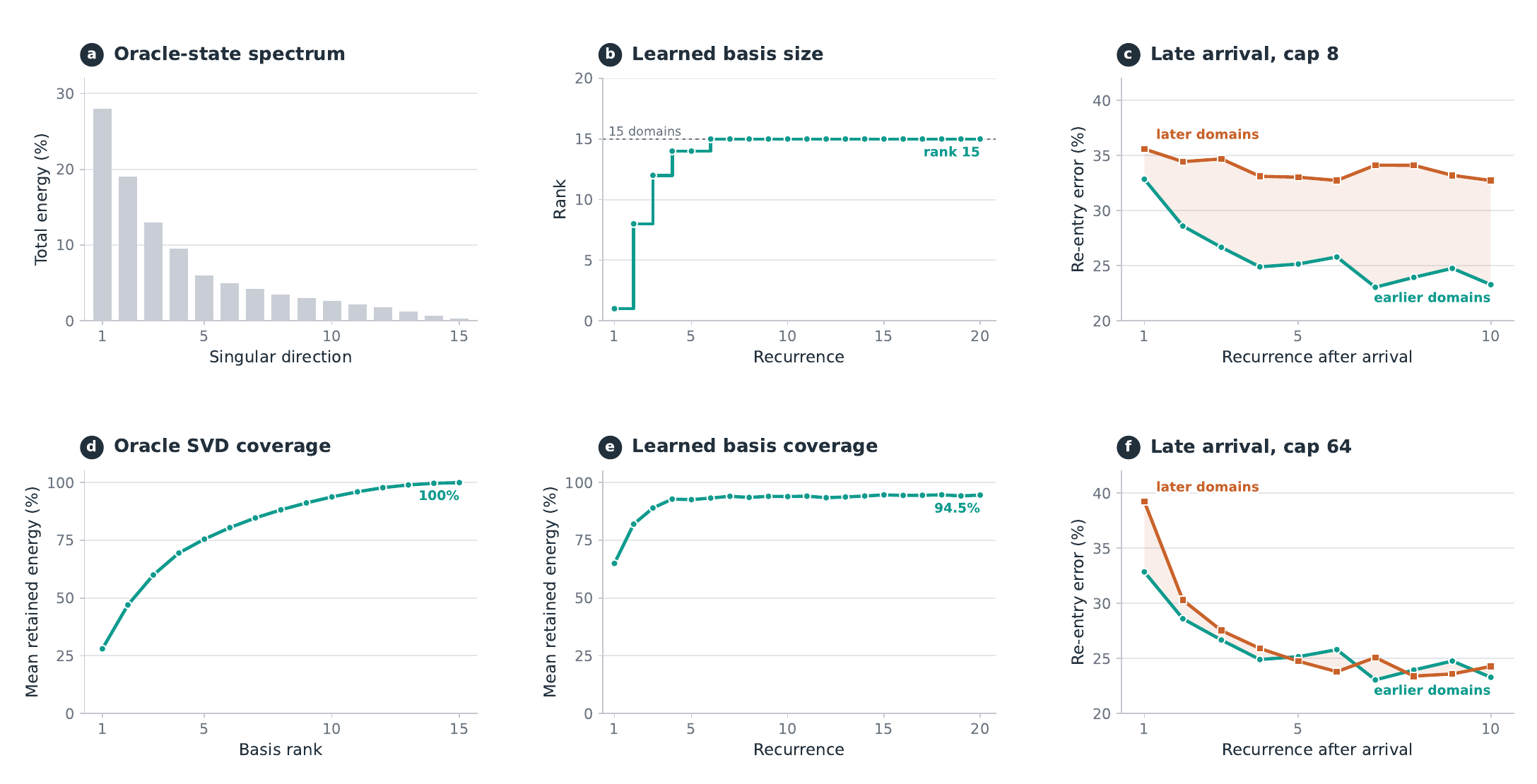}
\caption{\textbf{Basis capacity and later-arriving domains.}
CIFAR-100-C, 15 corruptions.
(a) Singular-energy spectrum of terminal oracle-pool displacements.
(b,e) Learned rank and mean reference energy captured.
(d) Reference energy captured by leading singular vectors.
(c,f) Re-entry error when seven corruptions join eight initial
corruptions after five recurrences, with $r_{\max}=8$ or $64$.
The larger cap allows additional directions to be retained.}
\label{fig:toy_basis}
\end{figure}

\Cref{fig:toy_basis} compares the learned basis with the terminal states
of an oracle pool. The singular spectrum of those states describes only
where adaptation ends, whereas the growing basis can also contain
directions that were used transiently along the way. In the late-arrival
experiment, seven corruptions join the stream after five recurrences of
the first eight. Once the rank cap is reached, a new displacement is
recalled only to the extent that existing directions span it; its
out-of-basis part stays in the working residual, available for the
current visit but not retrievable from memory.

\begin{figure}[H]
\centering
\includegraphics[width=\linewidth]{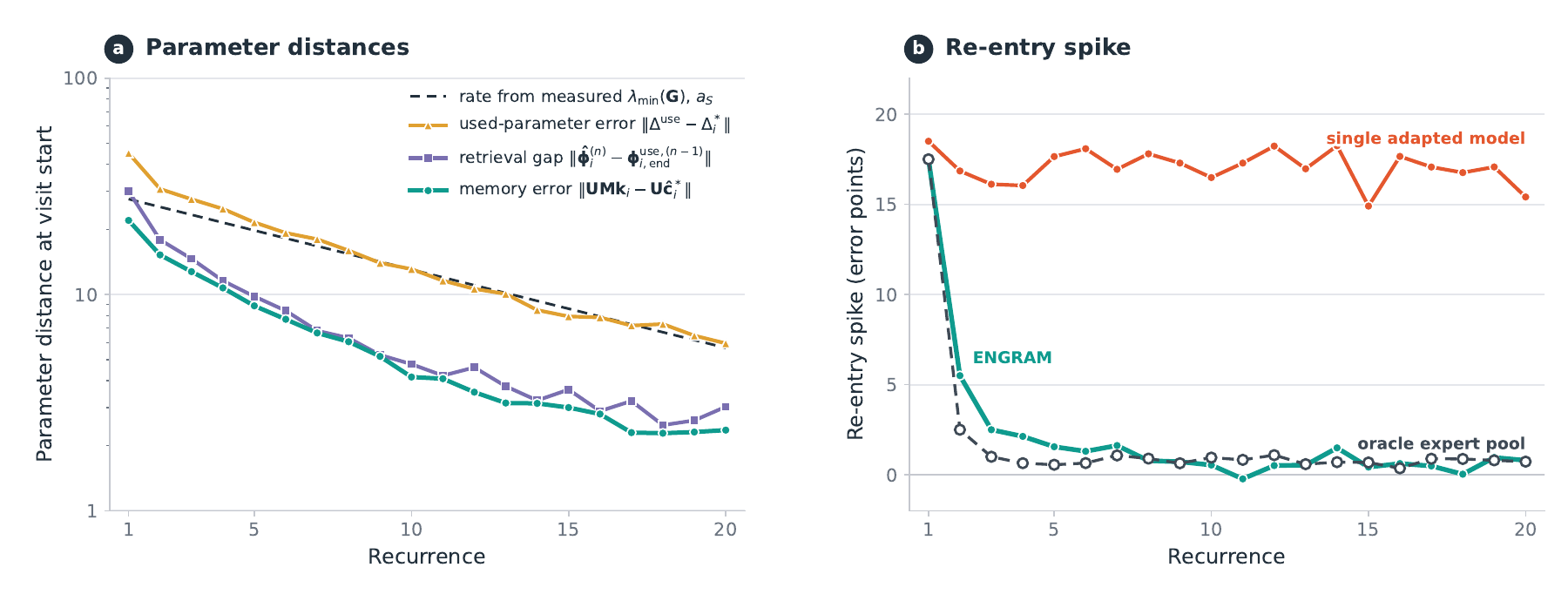}
\caption{\textbf{Memory distances across recurrences on CIFAR-100-C.}
Reference displacements $\bb{y}_i^*$ are obtained from a long-running
weight-ensembled host.
(a) Stored-read distance to $\Proj\bb{y}_i^*$, retrieval gap relative
to the preceding visit, and active-model distance to $\bb{y}_i^*$. (b) Re-entry error minus visit-average error.}
\label{fig:memory_contraction}
\end{figure}

\textbf{Contraction relative to empirical references.}
\Cref{fig:memory_contraction} compares recalled
adjustments with projected reference displacements, obtained by running the weight-ensembled host for 3,000
steps on each corruption. It also reports the retrieval gap, the distance between what
memory recalls for a domain and what the host had reached at the end of
its previous visit. The dashed curve illustrates the
independent-uniform rate in \cref{prop:recurrence}. It is not a bound for these runs: keys vary, the basis grows, and
visits follow a cyclic order.

\subsection{Weight-ensembled host}
\label{app:anchored}

\begin{figure}[H]
\centering
\includegraphics[width=\linewidth]{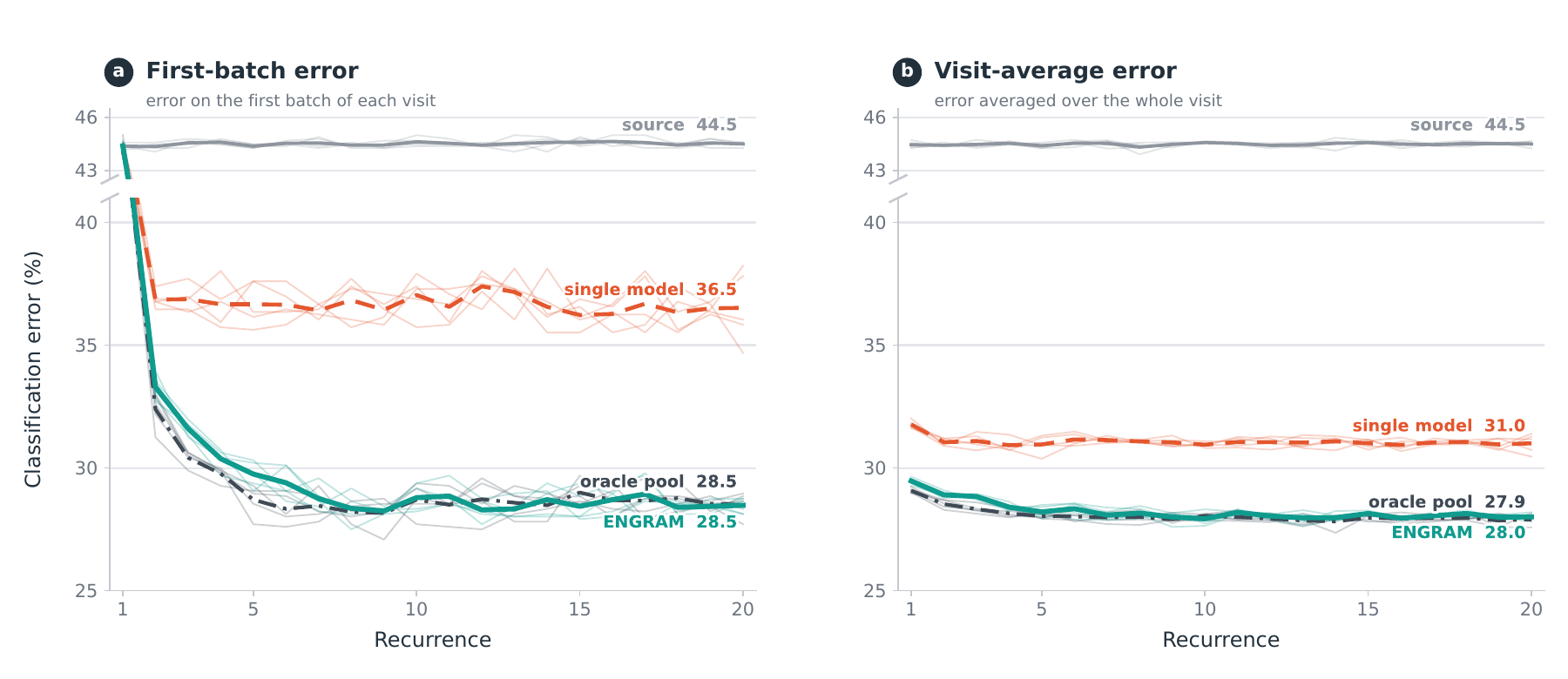}
\caption{\textbf{Recall with a weight-ensembled host.}
CIFAR-100-C, with a $0.01$ interpolation towards source parameters
after each gradient step. Consolidation retains the completed
anchored update, as characterised for a fixed key by \cref{prop:filter}.}
\label{fig:anchored}
\end{figure}

To test consolidation with source anchoring, we apply
$\aff\leftarrow0.99\aff+0.01\affsrc$ after each host gradient step.
\Cref{fig:anchored} reports the CIFAR-100-C trajectories.
At recurrence 20, the single model has visit-average error
$31.0\%$, the oracle pool $27.9\%$, and \method $28.0\%$.
The pool and \method both have re-entry error $28.5\%$.
These results show that useful recall remains possible with this
anchoring update. The memory consolidates the host's anchored
state; it does not remove the anchor or recover an unregularised optimum.

\subsection{Additional mechanism diagnostics}
\label{app:mechanism_checks}
\label{app:mechanism-details}

\textbf{Conservation.}
We verified \cref{prop:reduction} on ResNeXt-29. After every
write, the reconstruction $\affsrc+\bb{A}_t\key_t+\wm_t$ matches the
completed host parameters to numerical precision, and with a constant
key and matched host state the next initialisation reproduces the
host's own trajectory. With batch-dependent VGG keys the next
initialisation can differ, because the key has moved, even though the
reconstruction remains exact. \Cref{fig:toy_keys} measures how much the
keys move and \cref{fig:memory_contraction} how far the recalled
parameters are from their references; neither by itself establishes
long-horizon prediction stability.

\textbf{Absence and return.}
The withheld-domain experiment in \cref{fig:retention} extends
to eight cycles. The default returns at $27.9\%$ error at both
zero and eight cycles of absence. With global decay, return error
at eight cycles rises to $31.2\%$ for $\gamma=0.9995$ and $33.2\%$
for $\gamma=0.999$. Avoiding global decay removes this source of
forgetting; it does not make reads invariant to writes with correlated keys.

\textbf{Address quality and representation.}
\Cref{tab:capacity_keys,fig:toy_basis} examine two limits: overlapping keys can interfere, and a finite basis can omit directions
needed by a returning condition. A larger basis can represent more directions but does not guarantee accurate
recall from overlapping keys. \Cref{app:key-geometry} varies key geometry, and \cref{app:carry-independent} tests carry under the main
CIFAR-100-C configuration.

\section{Additional Benchmark Results}
\label{app:extra}

\Cref{tab:vit,tab:ccc} extend the evaluation to a vision transformer
and continuously changing corruptions. \Cref{tab:objects,tab:objects_full}
report object-level style shifts, and \cref{tab:seg} gives the
segmentation results. Allocation formulas in \cref{app:impl} distinguish
memory factors, working state, and the full system footprint.

\begin{table}[H]
\caption{\textbf{ImageNet-C with ViT-B/16.} Error (\%) at recurrences
1 and 20 for CSC/CDC and at steps 6.7k, 40.2k, and 80k for CCC.
Recurring ETA and VPT configurations reflect updated five-seed
measurements. Time is relative to source
inference. Adaptive-state accounting is given in
\cref{app:impl}.}
\label{tab:vit}
\centering
\scriptsize
\setlength{\tabcolsep}{3pt}
\begin{tabular}{l ccc ccc ccc c}
\toprule
& \multicolumn{3}{c}{Recurring CSC}
& \multicolumn{3}{c}{Recurring CDC}
& \multicolumn{3}{c}{CCC} & Time\\
Method & 1 & 20 & $\Delta$ & 1 & 20 & $\Delta$
& 6.7k & 40.2k & 80k & \\
\midrule
Source & 48.8 & 48.8 & 0.0
& 48.8 & 48.8 & 0.0
& 51.9 & 49.3 & 50.7 & 1.0\\
\midrule
ETA & 38.9 & 48.4 & +9.5
& 42.9 & 35.9 & $-$7.0
& 42.7 & 40.6 & 40.8 & 2.0\\

\;+CoLA~\citep{chen2024cross}& 41.0 & 33.8 & $-$7.2
& 40.9 & 34.9 & $-$6.0
& 44.8 & 40.5 & 40.2 & 2.0\\

\;+ReservoirTTA & 39.4 & 31.8 & $-$7.6
& 41.6 & 32.9 & $-$8.7
& 44.1 & 40.2 & 38.5 & 3.0\\

\rowcolor{blue!7}\;+\method
& 39.1 & \textbf{30.4} & $-$8.7
& 41.4 & \textbf{31.5} & $-$9.9
& 43.1 & \textbf{39.0} & \textbf{37.0} & 3.0\\
\midrule
DPCore & 40.2 & 46.0 & +5.8
& 42.8 & 47.6 & +4.8
& 42.2 & 42.3 & 43.1 & 3.8\\

VPT+ReservoirTTA
& 38.0 & 33.7 & $-$4.3
& 38.0 & 34.3 & $-$3.7
& 42.9 & 40.2 & 39.2 & 3.0\\

\rowcolor{blue!7}VPT+\method
& \textbf{37.9} & 32.3 & $-$5.6
& \textbf{37.9} & 32.9 & $-$5.0
& \textbf{42.0} & 39.1 & 37.7 & 3.0\\
\bottomrule
\end{tabular}
\end{table}

\begin{table}[H]
\begin{minipage}[t]{0.56\textwidth}
\vspace{0pt}
\caption{\textbf{Continuously changing ImageNet-C with ResNet-50.}
Error (\%) at the indicated steps and averaged over the stream.}
\label{tab:ccc}
\centering
\scriptsize
\setlength{\tabcolsep}{3.2pt}
\begin{tabular}{l cccc}
\toprule
Method & 6.7k & 40.2k & 80k & Avg\\
\midrule
Source & 83.1 & 83.6 & 83.3 & 83.2\\
ETA & 64.7 & 73.0 & 78.7 & 72.7\\
\;+ReservoirTTA & 63.1 & 60.5 & 61.9 & 61.6\\
\rowcolor{blue!7}\;+\method & 61.4 & 59.0 & 60.3 & 60.0\\
RDumb & 62.3 & 58.4 & 59.8 & 59.8\\
PeTTA & 68.9 & 62.6 & 63.8 & 63.6\\
EATA & 60.9 & 58.1 & 60.2 & 59.5\\
\;+ReservoirTTA & 61.7 & 57.0 & 57.9 & 58.4\\
\rowcolor{blue!7}\;+\method & 60.0 & 55.4 & \textbf{56.4} & \textbf{56.6}\\
ROID$^{*}$ & 61.9 & 57.0 & 58.8 & 58.8\\
\;+ReservoirTTA & 61.2 & 56.7 & 58.5 & 58.5\\
\rowcolor{blue!7}\;+\method & \textbf{59.7} & \textbf{55.2} & 56.9 & 56.9\\
\bottomrule
\end{tabular}
\end{minipage}\hfill
\begin{minipage}[t]{0.41\textwidth}
\vspace{0pt}
\caption{\textbf{Object-level style shifts.} Mean error (\%) over 20
recurring cycles and all source-domain splits; per-source results in
\cref{tab:objects_full}, gradual and class-correlated streams in
\cref{tab:stress}.}
\label{tab:objects}
\centering
\scriptsize
\setlength{\tabcolsep}{4pt}
\begin{tabular}{l cc}
\toprule
Method & DomainNet-126 & PACS\\
\midrule
Source & 45.40 & 46.24\\
EATA & 35.92 & 29.38\\
\;+ReservoirTTA & 35.13 & 28.68\\
\rowcolor{blue!7}\;+\method & \textbf{33.65} & \textbf{27.20}\\
\bottomrule
\end{tabular}
\end{minipage}
\end{table}

\begin{table}[H]
\caption{\textbf{Complete Cityscapes$\to$ACDC results.} SegFormer-B5 mIoU
(\%, $\uparrow$) at recurrences 1 and 10 of Fog$\to$Night$\to$Rain$\to$Snow,
with batch one. Bold marks column maxima.}
\label{tab:seg}
\centering
\scriptsize
\setlength{\tabcolsep}{3.4pt}
\begin{tabular}{l cc cc cc cc}
\toprule
& \multicolumn{2}{c}{Fog} & \multicolumn{2}{c}{Night} & \multicolumn{2}{c}{Rain} & \multicolumn{2}{c}{Snow}\\
Method & 1 & 10 & 1 & 10 & 1 & 10 & 1 & 10\\
\midrule
Source & 69.1 & 69.1 & 40.3 & 40.3 & 59.7 & 59.7 & 57.8 & 57.8\\
TENT & 69.0 & 65.3 & 40.2 & 34.1 & 60.0 & 56.7 & 57.5 & 52.0\\
\;+ReservoirTTA & 69.1 & 67.6 & 40.2 & 38.5 & 59.9 & 58.0 & 57.6 & 54.7\\
\rowcolor{blue!7}\;+\method & 69.4 & 68.8 & 40.5 & 39.8 & 60.3 & 59.5 & 58.0 & 56.4\\
CoTTA$^{*}$ & 71.5 & 71.2 & 41.4 & 39.9 & 62.7 & 63.3 & 59.9 & 59.8\\
\;+ReservoirTTA & 72.9 & 72.7 & 41.1 & 40.2 & 64.4 & 64.7 & 60.2 & 60.0\\
\rowcolor{blue!7}\;+\method & \textbf{73.1} & \textbf{74.9} & 41.5 & 42.0 & \textbf{65.0} & 66.6 & 60.8 & 61.8\\
BECoTTA & 72.0 & 72.5 & 41.2 & 40.8 & 63.4 & 64.8 & 60.3 & 60.3\\
LoRA+ReservoirTTA & 72.7 & 72.4 & 41.5 & 41.4 & 64.3 & 64.9 & 61.0 & 61.2\\
\rowcolor{blue!7}LoRA+\method & 73.0 & \textbf{74.9} & \textbf{41.8} & \textbf{43.7} & 64.9 & \textbf{67.9} & \textbf{61.3} & \textbf{64.2}\\
\bottomrule
\end{tabular}
\end{table}

\textbf{Segmentation component ablations.}
We evaluate the memory mechanisms using the LoRA adaptation
configuration of \cref{tab:seg}, with ten recurrences of
Fog$\to$Night$\to$Rain$\to$Snow.
Visit-10 mIoU averages the four condition-level mIoUs at the
final recurrence; stream-average mIoU averages all 40
condition-visits.
For early-return mIoU, we accumulate a confusion matrix over
the first ten images of each condition during recurrences
2--10, compute mIoU separately for each of the 36 windows,
and average across windows.
This metric measures performance during early adaptation
after a condition returns.

We change one memory mechanism at a time.
Without compensation, the pre-write mismatch is retained
as the residual after the memory write.
Without residual carry, the residual is omitted from the
next initialization but is still computed for consolidation
and basis growth.
Global decay attenuates the coefficient map by
$\gamma=0.999$ per batch while retaining compensation.
Fixing memory after recurrence 1 stops both coefficient
writes and basis growth after the first complete cycle;
host adaptation and residual recomputation continue.

\begin{table}[t]
\centering
\caption{\textbf{Full segmentation ablations.} LoRA/SegFormer-B5 on ACDC,
$960\times540$ inputs, batch one, ten recurrences, five paired seeds.
Values are mean mIoU (\%, $\uparrow$); final rank is mean $\pm$ SD.}
\label{tab:segmentation_ablation}
\footnotesize
\setlength{\tabcolsep}{5pt}
\begin{tabular}{@{}lcccc@{}}
\toprule
& \multicolumn{3}{c}{mIoU (\%, $\uparrow$)} & \\
\cmidrule(lr){2-4}
Variant & Visit 10 & Stream avg. & Early return & Final rank $r$ \\
\midrule
LoRA host alone
& 58.6 & 57.8 & 56.5 & -- \\
LoRA + ReservoirTTA
& 60.0 & 59.1 & 59.4 & -- \\
\midrule
Without residual compensation
& 57.2 & 56.8 & 56.2 & $58.4 \pm 3.2$ \\
Without residual carry
& 60.8 & 59.4 & 59.6 & $28.6 \pm 5.1$ \\
Global memory decay ($\gamma=0.999$)
& 61.1 & 60.1 & 59.2 & $45.8 \pm 3.9$ \\
Memory fixed after recurrence 1
& 60.4 & 59.5 & 60.1 & $16.0 \pm 0.0$ \\
\midrule
\rowcolor{blue!7}\textbf{LoRA + \method}
& \textbf{62.7} & \textbf{61.2} & \textbf{61.8}
& $45.2 \pm 4.1$ \\
\bottomrule
\end{tabular}
\end{table}

\Cref{tab:segmentation_ablation} shows that the complete
method achieves the highest mIoU on all three metrics.
Relative to LoRA + ReservoirTTA, it improves final,
stream-average, and early-return mIoU by $2.7$, $2.1$,
and $2.4$ points, respectively.
Removing compensation causes the largest final-performance
loss ($5.5$ points), despite producing a larger basis.
Removing residual carry reduces final mIoU by $1.9$ points,
supporting the role of adjustments not yet captured by
the memory read.

Global decay reduces early-return mIoU from $61.8\%$ to
$59.2\%$, although its final rank is similar to that of
the complete method.
This comparison supports retaining stored adjustments
between visits.
Fixing memory after the first recurrence reduces final
mIoU by $2.3$ points, demonstrating the benefit of continued
memory learning.
Because this intervention stops both coefficient writes
and basis growth, it assesses their combined contribution.

\begin{table}[H]
\caption{\textbf{CNN baseline results.}
Classification error (\%) at the first and final recurrences and
mean over 20 recurrences, averaged over five seeds. The matched comparisons in \cref{tab:main} use unified-codebase
reruns with five paired seeds.}
\label{tab:fullprecision}
\centering\footnotesize
\setlength{\tabcolsep}{3.5pt}
\begin{tabular}{l ccc ccc}
\toprule
& \multicolumn{3}{c}{Recurring CSC} & \multicolumn{3}{c}{Recurring CDC}\\
\cmidrule(lr){2-4}\cmidrule(lr){5-7}
Method & first & final & mean & first & final & mean\\
\midrule
\multicolumn{7}{l}{\textit{CIFAR-10-C / WideResNet-28}}\\
Source & 43.52 & 43.52 & 43.52 & 43.52 & 43.52 & 43.52\\
TENT & 19.28 & 87.84 & 67.37 & 20.49 & 86.95 & 69.30\\
TENT + ReservoirTTA & 18.28 & 17.56 & 17.55 & 18.15 & 17.37 & 17.36\\
CoTTA$^{*}$ & 18.75 & 22.40 & 19.86 & 18.75 & 22.29 & 19.80\\
RoTTA & 19.35 & 18.35 & 17.79 & 21.86 & 20.38 & 19.92\\
ETA & 17.78 & 30.89 & 25.15 & 17.90 & 33.49 & 25.80\\
ETA + ReservoirTTA & 17.49 & \textbf{16.41} & \textbf{16.47} & \textbf{17.40} & \textbf{16.27} & \textbf{16.30}\\
SAR & 20.39 & 20.39 & 20.38 & 20.41 & 20.39 & 20.41\\
SAR + ReservoirTTA & 20.35 & 20.36 & 20.35 & 20.38 & 20.35 & 20.35\\
RDumb & 17.78 & 18.41 & 17.97 & 17.90 & 18.12 & 18.03\\
PeTTA & 22.98 & 17.20 & 17.82 & 27.16 & 20.81 & 21.70\\
EATA & \textbf{17.46} & 17.76 & 17.68 & 17.70 & 17.88 & 17.87\\
EATA + ReservoirTTA & 17.53 & 16.44 & 16.54 & 17.46 & 16.39 & 16.46\\
ROID$^{*}$ & 17.75 & 17.65 & 17.58 & 18.04 & 18.07 & 17.98\\
ROID$^{*}$ + ReservoirTTA & 17.75 & 16.79 & 16.88 & 17.86 & 16.78 & 16.87\\
\midrule
\multicolumn{7}{l}{\textit{CIFAR-100-C / ResNeXt-29}}\\
Source & 46.45 & 46.45 & 46.45 & 46.45 & 46.45 & 46.45\\
TENT & 61.41 & 99.00 & 96.90 & 60.21 & 98.87 & 96.61\\
TENT + ReservoirTTA & 38.06 & 43.97 & 42.67 & 33.90 & 39.73 & 38.02\\
CoTTA$^{*}$ & 35.10 & 65.46 & 49.71 & 35.09 & 65.13 & 49.46\\
RoTTA & 34.80 & 59.10 & 45.95 & 36.82 & 73.82 & 54.36\\
ETA & 31.95 & 37.64 & 35.77 & 32.36 & 37.62 & 35.81\\
ETA + ReservoirTTA & 31.59 & 30.02 & 29.94 & 30.87 & 29.57 & 29.52\\
SAR & 31.92 & 60.36 & 44.16 & 31.64 & 57.81 & 43.36\\
SAR + ReservoirTTA & 31.91 & 30.48 & 30.37 & 31.72 & 29.79 & 29.85\\
RDumb & 31.95 & 32.86 & 32.17 & 32.36 & 32.63 & 32.41\\
PeTTA & 39.44 & 32.91 & 33.21 & 42.13 & 35.34 & 35.49\\
EATA & 30.51 & 30.47 & 30.46 & 31.01 & 31.08 & 30.98\\
EATA + ReservoirTTA & 30.56 & 28.38 & 28.57 & 30.44 & 28.40 & 28.56\\
ROID$^{*}$ & \textbf{29.45} & 29.25 & 29.25 & 30.17 & 30.12 & 30.00\\
ROID$^{*}$ + ReservoirTTA & 29.60 & \textbf{27.80} & \textbf{27.92} & \textbf{29.62} & \textbf{27.78} & \textbf{27.95}\\
\midrule
\multicolumn{7}{l}{\textit{ImageNet-C / ResNet-50-BN}}\\
Source & 82.03 & 82.03 & 82.03 & 82.03 & 82.03 & 82.03\\
TENT & 62.60 & 99.48 & 90.09 & 61.98 & 99.54 & 89.66\\
TENT + ReservoirTTA & 62.60 & 58.22 & 57.76 & 62.43 & 57.52 & 57.20\\
CoTTA$^{*}$ & 67.58 & 61.68 & 62.64 & 67.73 & 61.50 & 62.50\\
RoTTA & 67.27 & 99.37 & 85.74 & 71.61 & 99.51 & 88.90\\
ETA & 60.00 & 59.40 & 58.86 & 59.33 & 60.07 & 59.22\\
ETA + ReservoirTTA & 59.77 & 53.10 & 53.90 & 58.63 & 52.18 & 52.91\\
SAR & 61.87 & 67.06 & 61.73 & 61.48 & 66.17 & 61.48\\
SAR + ReservoirTTA & 62.21 & 53.13 & 55.15 & 62.63 & 53.56 & 55.50\\
RDumb & 59.82 & 56.78 & 58.14 & 59.57 & 59.47 & 59.33\\
PeTTA & 67.50 & 60.11 & 62.18 & 71.60 & 69.52 & 68.17\\
EATA & 57.52 & 55.94 & 55.77 & 58.46 & 57.02 & 56.95\\
EATA + ReservoirTTA & 58.03 & \textbf{51.00} & \textbf{51.99} & 58.53 & \textbf{51.81} & \textbf{52.63}\\
ROID$^{*}$ & \textbf{56.07} & 55.48 & 55.45 & 58.70 & 58.25 & 58.33\\
ROID$^{*}$ + ReservoirTTA & 56.42 & 52.07 & 52.54 & \textbf{56.95} & 53.01 & 53.28\\
\bottomrule
\end{tabular}
\end{table}

\clearpage
\begin{table}[H]
\caption{\textbf{Additional ImageNet-C backbones.}
Classification error (\%). First/final: recurrences
1/20; mean: average over 20 recurrences.
Results aggregate the 15 corruptions and five seeds.}
\label{tab:fullprecision2}
\centering\footnotesize
\setlength{\tabcolsep}{3.5pt}
\begin{tabular}{l ccc ccc}
\toprule
& \multicolumn{3}{c}{Recurring CSC}
& \multicolumn{3}{c}{Recurring CDC}\\
\cmidrule(lr){2-4}\cmidrule(lr){5-7}
Method & first & final & mean & first & final & mean\\
\midrule
\multicolumn{7}{l}{\textit{ImageNet-C / ResNet-50-GN}}\\
Source & 72.55 & 72.55 & 72.55 & 72.55 & 72.55 & 72.55\\
TENT & 71.51 & 99.11 & 91.17 & 75.13 & 99.58 & 96.16\\
TENT + ReservoirTTA & 70.87 & 78.97 & 77.07 & 71.79 & 84.61 & 81.64\\
CoTTA$^{*}$ & 72.81 & 74.26 & 73.31 & 72.88 & 75.68 & 73.96\\
ETA & 65.58 & 61.44 & 62.14 & 66.95 & 61.90 & 61.89\\
ETA + ReservoirTTA & 65.61 & 57.29 & 58.82 & 66.00 & 57.11 & 58.68\\
\rowcolor{blue!7}ETA + \method & 65.24 & 55.73 & 57.44 & 65.68 & 55.59 & 57.33\\
SAR & 67.92 & 78.91 & 67.58 & 68.41 & 63.52 & 65.66\\
SAR + ReservoirTTA & 68.13 & 63.40 & 62.64 & 70.75 & 65.79 & 65.96\\
\rowcolor{blue!7}SAR + \method & 67.82 & 61.96 & 61.35 & 70.42 & 64.29 & 64.63\\
RDumb & 65.38 & 66.08 & 66.10 & 67.36 & 66.41 & 66.91\\
EATA & 62.90 & 59.85 & 60.55 & 64.57 & 59.98 & 60.78\\
EATA + ReservoirTTA & 63.41 & 55.22 & 56.10 & 66.05 & 54.78 & 56.30\\
\rowcolor{blue!7}EATA + \method & 63.18 & \textbf{53.64} & \textbf{54.71} & 65.74 & \textbf{53.19} & \textbf{54.89}\\
ROID$^{*}$ & 62.39 & 62.84 & 62.59 & 66.63 & 65.91 & 66.18\\
ROID$^{*}$ + ReservoirTTA & 62.37 & 57.77 & 58.08 & 63.41 & 58.36 & 58.74\\
\rowcolor{blue!7}ROID$^{*}$ + \method & \textbf{62.29} & 56.31 & 56.78 & \textbf{63.28} & 56.89 & 57.42\\
\midrule
\multicolumn{7}{l}{\textit{ImageNet-C / ViT-B/16}}\\
Source & 48.75 & 48.75 & 48.75 & 48.75 & 48.75 & 48.75\\
TENT & 42.35 & 37.64 & 37.96 & 44.21 & 38.68 & 39.05\\
TENT + ReservoirTTA & 42.87 & 35.04 & 37.08 & 46.64 & 40.19 & 41.82\\
CoTTA$^{*}$ & 48.55 & 46.46 & 46.64 & 48.37 & 45.94 & 46.15\\
ETA & 38.91 & 48.38 & 38.68 & 42.89 & 35.91 & 36.70\\
ETA + CoLA & 40.98 & 33.82 & 35.04 & 40.90 & 34.87 & 35.73\\
ETA + ReservoirTTA & 39.40 & 31.82 & 33.06 & 41.55 & 32.86 & 34.41\\
\rowcolor{blue!7}ETA + \method & 39.12 & \textbf{30.41} & \textbf{31.72} & 41.36 & \textbf{31.48} & \textbf{33.12}\\
SAR & 44.52 & 39.50 & 40.15 & 45.86 & 39.57 & 40.32\\
SAR + ReservoirTTA & 43.44 & 36.33 & 38.26 & 45.47 & 37.91 & 39.75\\
\rowcolor{blue!7}SAR + \method & 43.28 & 34.89 & 36.99 & 45.31 & 36.49 & 38.51\\
RDumb & 39.32 & 38.68 & 39.28 & 43.91 & 39.20 & 39.81\\
EATA & 39.11 & 34.60 & 35.19 & 39.89 & 34.53 & 35.33\\
EATA + ReservoirTTA & 39.76 & 32.24 & 33.81 & 42.08 & 34.19 & 35.84\\
\rowcolor{blue!7}EATA + \method & 39.54 & 30.69 & 32.44 & 41.86 & 32.63 & 34.48\\
ROID$^{*}$ & 40.14 & 40.03 & 40.08 & 42.09 & 41.12 & 42.46\\
ROID$^{*}$ + ReservoirTTA & 40.09 & 37.77 & 37.98 & 40.35 & 37.82 & 38.03\\
\rowcolor{blue!7}ROID$^{*}$ + \method & 39.98 & 36.34 & 36.72 & 40.24 & 36.37 & 36.75\\
DPCore & 40.21 & 45.95 & 44.73 & 42.79 & 47.58 & 45.22\\
VPT + ReservoirTTA & 37.98 & 33.72 & 34.61 & 38.01 & 34.32 & 35.11\\
\rowcolor{blue!7}VPT + \method & \textbf{37.86} & 32.26 & 33.18 & \textbf{37.89} & 32.88 & 33.68\\
\bottomrule
\end{tabular}
\end{table}

\begin{table}[H]
\caption{\textbf{Object-level shifts by source domain.}
Error (\%) with a ResNet-50 trained on the indicated source and
adapted as the other three domains recur for 20 cycles. Means
average the four source splits.}
\label{tab:objects_full}
\centering\scriptsize
\setlength{\tabcolsep}{4pt}
\begin{tabular}{l ccccc}
\toprule
\multicolumn{6}{l}{\textit{DomainNet-126}}\\
Method & Real & Painting & Clipart & Sketch & Mean\\
\midrule
Source & 45.16 & 41.57 & 49.52 & 45.33 & 45.40\\
EATA & 38.49 & 33.49 & 38.34 & 33.34 & 35.92\\
EATA + ReservoirTTA & 36.89 & 32.25 & 38.65 & 32.74 & 35.13\\
\rowcolor{blue!7}EATA + \method & \textbf{35.26} & \textbf{30.94} & \textbf{36.91} & \textbf{31.49} & \textbf{33.65}\\
\midrule
\multicolumn{6}{l}{\textit{PACS}}\\
Method & Photo & Art painting & Cartoon & Sketch & Mean\\
\midrule
Source & 56.97 & 32.21 & 23.71 & 72.06 & 46.24\\
EATA & 38.22 & 22.80 & 18.82 & 37.68 & 29.38\\
EATA + ReservoirTTA & 37.79 & 22.55 & 18.63 & 35.75 & 28.68\\
\rowcolor{blue!7}EATA + \method & \textbf{36.23} & \textbf{21.17} & \textbf{17.44} & \textbf{33.96} & \textbf{27.20}\\
\bottomrule
\end{tabular}
\end{table}

\begin{table}[t]
\caption{\textbf{Gradual severity and temporal correlation.}
Classification error (\%) at the first and final recurrence and
averaged over the stream. Severity cycles $1\to5\to1$ on
CIFAR-100-C with ResNeXt-29. Correlated CSC uses CIFAR-10-C,
WRN-28, a class-Dirichlet coefficient of 0.1, and the RoTTA host.}
\label{tab:stress}
\centering\scriptsize
\setlength{\tabcolsep}{5pt}
\begin{tabular}{l l ccc}
\toprule
Stream & Method & first & final & mean\\
\midrule
Gradual CIFAR-100-C & Source & 33.58 & 33.58 & 33.58\\
& EATA & 25.35 & 25.40 & 25.41\\
& EATA + ReservoirTTA ($K^{\max}{=}16$) & \textbf{25.17} & 25.07 & 25.06\\
& EATA + ReservoirTTA ($K^{\max}{=}64$) & \textbf{25.17} & 24.96 & 24.95\\
\rowcolor{blue!7}& EATA + \method & 25.24 & \textbf{24.09} & \textbf{24.34}\\
\midrule
Correlated CIFAR-10-C & Source & 43.52 & 43.52 & 43.52\\
& RoTTA & 26.62 & 38.87 & 30.37\\
& RoTTA + ReservoirTTA & \textbf{26.19} & 25.67 & 25.89\\
\rowcolor{blue!7}& RoTTA + \method & 26.28 & \textbf{24.36} & \textbf{24.91}\\
\bottomrule
\end{tabular}
\end{table}

\textbf{Additional backbones and stress settings.}
\Cref{tab:fullprecision} reports the reference baseline results
at their original precision; \cref{tab:fullprecision2} extends
the comparison to ResNet-50-GN and ViT-B/16.
\method{} lowers final error relative to the matched expert pools
in these additional comparisons. Under CDC with ResNet-50-GN, SAR achieves
$63.52\%$ error, compared with $64.29\%$ for SAR + \method{}.

Under gradual severity, EATA + \method{} reaches
24.09\% final error, compared with 24.96\% for
ReservoirTTA with cap 64, an improvement of
0.87 percentage points. On the temporally correlated
stream, RoTTA + \method{} reaches 24.36\%,
compared with 25.67\% for RoTTA + ReservoirTTA,
an improvement of 1.31 points
(\cref{tab:stress}). The host's own sample buffer and teacher
remain part of its transition.

For segmentation, the adapted vector contains backbone
normalisation affine parameters for TENT and CoTTA$^*$, and
flattened LoRA factors for the LoRA configuration
(\cref{tab:seg}; \citealp{hu2022lora}). The memory equations are
unchanged. The extended experiments assess prediction performance;
they do not by themselves isolate retrieval from the remaining
host updates. The component and address interventions in
\cref{app:toy,app:additional} provide that complementary evidence.

\textbf{Transfer to unseen corruptions.}
Following \citet{zhang2026moasepp}, we sequentially adapt an
ImageNet-pretrained ViT-base (\texttt{vit\_base\_patch16\_224})
on Gaussian noise, shot noise, impulse noise, defocus blur,
and glass blur, then evaluate on the remaining ten corruptions.
Here, \method{} wraps EATA, which updates the LayerNorm affine
parameters using SGD with learning rate $2.5\times10^{-4}$
and batch size 64. Adaptation makes one online pass over each
of the five corruptions; results are averaged over five seeds.

During held-out evaluation, each batch queries the learned
memory without host updates, memory writes, or basis growth.
The working residual is reset to zero before evaluation and
kept zero throughout, so predictions use the source parameters
plus the retrieved adjustment.
\method{} achieves $38.5\%$ mean error, compared with $39.8\%$
for MoASE++, and obtains the lowest error on all ten unseen
corruptions among the compared methods
(\cref{tab:domain_generalization}).

\begin{table}[H]
\centering
\caption{\textbf{Transfer to unseen ImageNet-C corruptions.} Severity-5 error
(\%, $\downarrow$), ViT-base, after adaptation to five corruptions and
read-only evaluation on ten others. \method is the reported five-seed result.
Gain is the reduction from Source in points. Best: bold; second: underlined.}
\label{tab:domain_generalization}
\scriptsize
\setlength{\tabcolsep}{3pt}
\resizebox{\linewidth}{!}{%
\begin{tabular}{@{}l*{12}{c}@{}}
\toprule
& \multicolumn{10}{c}{Unseen corruptions} & & \\
\cmidrule(lr){2-11}
Method
& \rotatebox{60}{Motion}
& \rotatebox{60}{Zoom}
& \rotatebox{60}{Snow}
& \rotatebox{60}{Frost}
& \rotatebox{60}{Fog}
& \rotatebox{60}{Brightness}
& \rotatebox{60}{Contrast}
& \rotatebox{60}{Elastic}
& \rotatebox{60}{Pixelate}
& \rotatebox{60}{JPEG}
& Mean$\downarrow$ & Gain$\uparrow$ \\
\midrule
Source
& 58.5 & 63.3 & 49.9 & 54.2 & 57.7
& 26.4 & 91.4 & 57.5 & 38.0 & 36.2
& 53.3 & 0.0 \\

TENT~\citep{wang2021tent}
& 56.0 & 61.3 & 45.7 & 49.6 & 56.6
& 24.8 & 94.0 & 55.6 & 37.1 & 35.1
& 51.6 & +1.7 \\

CoTTA~\citep{wang2022continual}
& 57.3 & 62.1 & 49.1 & 52.0 & 57.1
& 26.4 & 91.9 & 57.1 & 37.6 & 35.3
& 52.6 & +0.7 \\

ViDA~\citep{liu2024vida}
& 46.4 & 52.7 & 39.8 & 43.7 & \underline{42.2}
& 23.5 & 71.5 & 49.6 & 33.9 & 33.3
& 43.7 & +9.6 \\

MoASE~\citep{zhang2026decomposing}
& 43.9 & 53.7 & 38.0 & \underline{37.6} & 46.0
& 24.0 & 66.0 & \underline{42.8} & 28.9 & 29.6
& 41.0 & +12.3 \\

MoASE++~\citep{zhang2026moasepp}
& \underline{42.4} & \underline{52.1} & \underline{37.5}
& 39.1 & 42.6
& \underline{22.6} & \underline{63.3} & 42.9
& \underline{28.2} & \underline{27.3}
& \underline{39.8} & \underline{+13.5} \\
\rowcolor{blue!7}\textbf{EATA + \method}
& \textbf{41.0} & \textbf{50.6} & \textbf{36.3}
& \textbf{37.2} & \textbf{41.2}
& \textbf{21.9} & \textbf{61.9} & \textbf{41.4}
& \textbf{27.2} & \textbf{26.3}
& \textbf{38.5} & \textbf{+14.8} \\
\bottomrule
\end{tabular}%
}
\end{table}

\begin{figure}[t]
\centering
\includegraphics[width=\linewidth]{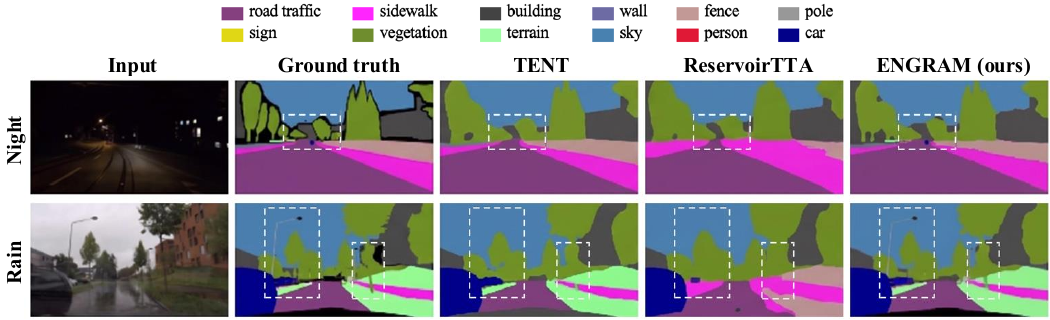}
\caption{\textbf{Additional qualitative Cityscapes$\to$ACDC results.}
Night and rain examples complement the fog and snow scenes in
\cref{fig:seg_qualitative}. Dashed boxes highlight boundaries
and small structures. Colours denote semantic classes.}
\label{fig:seg_qualitative_appendix}
\end{figure}

\textbf{Qualitative segmentation.}
In addition to qualitative results in \Cref{fig:seg_qualitative}, \cref{fig:seg_qualitative_appendix} adds night and rain domains,
together covering all four ACDC conditions.
The highlighted regions compare road--sidewalk boundaries and
small structures across methods. These examples complement
the per-condition mIoU results in \cref{tab:seg}.

\section{Related Work}
\label{sec:related}

\textbf{Continual and persistent TTA.}
TENT~\citep{wang2021tent} adapts normalisation parameters by minimising prediction entropy on unlabelled test batches.
Subsequent methods stabilise adaptation through teacher predictions and parameter restoration~\citep{wang2022continual}, sample memories~\citep{yuan2023robust}, reliable-sample filtering and Fisher regularisation~\citep{niu2022efficient}, sharpness-aware optimisation~\citep{niu2023towards}, and weight ensembling~\citep{marsden2024universal}.
For prolonged deployment, RDumb~\citep{press2023rdumb} periodically resets the model, while PeTTA~\citep{hoang2024persistent} detects signs of collapse and adjusts adaptation.
LCoTTA~\citep{duan2025lifelong} tracks the principal subspace of adaptation gradients and projects updates onto it to suppress directions associated with unreliable samples.
Its subspace constrains the current update; our basis represents completed parameter adjustments that can subsequently be retrieved.
These approaches address the stability of ongoing adaptation, but do not explicitly associate stored parameter states with returning conditions.
Stabilising the current model therefore does not by itself provide a mechanism for recalling a previous adaptation.
\method adds this mechanism while retaining the host's update rule; it does not remove the host's dependence on a useful adaptation objective.

\textbf{Experts and reusable adaptation states.}
ReservoirTTA~\citep{vray2025reservoirtta} discovers domains by clustering style descriptors and stores specialised trainable-parameter states. It selects one state for adaptation but predicts using a similarity-weighted parameter ensemble of the pool. Its discrete storage and adaptation routing should therefore not be confused with hard expert selection for prediction.
DPCore~\citep{zhang2025dpcore} retains visual prompts in a dynamic coreset, updating existing prompts or adding new ones according to the incoming domain.
BECoTTA~\citep{lee2024becotta} uses input-dependent routing among low-rank experts.
MoASE++~\citep{zhang2026moasepp} combines activation-sparsity experts and domain-aware routing with on-policy distillation guided by an exponential-moving-average teacher.
IMSE~\citep{baek2026imse} adapts singular values in fixed pretrained spectral bases; its retrieval variant stores these spectral codes with domain descriptors and retrieves a matching code after detecting a domain shift.
These methods show how specialisation and reuse can support adaptation, using either routed expert modules or explicit collections of reusable states.
The corresponding design choices include expert routing, domain detection, and the allocation and selection of stored entries.
\method instead queries a learned map from each batch descriptor to a parameter adjustment, with directions learned from the host's adaptation trajectory.
This avoids discrete entry selection, but shared storage introduces interference when keys overlap and cannot represent arbitrary adjustments under a fixed rank budget.
Thus, the distinction concerns how adaptations are represented and reused, rather than an unconditional advantage of shared memory over separate states.

\noindent\textbf{Related ViT adaptation methods.}
DPAL~\citep{tang2024dual} uses dual-path adversarial
token lifting for online test-time adaptation, while
DePT~\citep{gao2022visual} adapts source-initialised
visual prompts using memory-based pseudo-label supervision.
VPA~\citep{sun2023vpa} performs fully test-time visual
prompt adaptation without source-domain data.
These methods employ different adaptation objectives
and should not be conflated with our matched-host
VPT comparisons.

\textbf{Memory mechanisms for adaptation.}
MINT~\citep{yi2025mint} retrieves learned prompt values using hierarchical visual features, while ComMem~\citep{sun2026commem} couples a visual cache with progressively refined textual prototypes.
These methods accumulate information for vision--language adaptation through their prompt or feature representations.
More broadly, delta-rule learning~\citep{widrow1960adaptive} provides an error-correcting update for associative memories and underlies fast-weight formulations~\citep{schmidhuber1992learning,ba2016using,schlag2021linear}.
Test-time-training sequence models also update internal memory states online~\citep{sun2025learning,wang2025testtime}, and Miras~\citep{behrouz2025itsall} organises such designs through their objectives, architectures, retention mechanisms, and update rules.
Our write rule uses this established machinery; the contribution is its coupling to an independently specified TTA update through a compensating residual and a growing shared basis.
The residual makes consolidation preserve the completed model parameters, while basis expansion preserves all existing reads.
These properties specify how memory interacts with active adaptation, a requirement that a generic associative update alone does not resolve.
They also leave explicit limits: conservation does not guarantee accurate predictions, and avoiding global decay does not eliminate interference between correlated keys (\cref{sec:theory}).

\section{Additional Benchmark Controls}
\label{app:additional}
The following paired CIFAR-100-C experiments examine address geometry
and residual carry under the specified host configurations.
\subsection{Address geometry on CIFAR-100-C}
\label{app:key-geometry}

We compare three key designs using the same CIFAR-100-C stream,
ResNeXt-29 backbone, and EATA host. Each run repeats the
15 corruptions 20 times, with five paired seeds and $r_{\max}=64$.
\textbf{Orthogonal keys} encode each corruption as a one-hot
vector and require privileged domain labels.
\textbf{VGG keys} use the standard visual descriptors.
\textbf{Correlated keys} mix these descriptors so that different
corruptions produce more similar keys.
Domain labels are used only to construct diagnostic keys;
the adaptation objective remains unchanged and uses no class labels.

\Cref{tab:key-geometry} reports error on the first batch of each
returning corruption at recurrence 20. These results reflect
the full adaptation run: changing keys affects retrieval and
can also change later host updates and the directions added
to the basis.

\begin{table}[H]
\centering
\small
\setlength{\tabcolsep}{6pt}
\caption{\textbf{Recall under different address geometries.}
CIFAR-100-C, ResNeXt-29 and EATA; first-batch error (\%) at recurrence 20,
mean $\pm$ sample standard deviation across five paired seeds.
All \method variants use full carry-over and $r_{\max}=64$.
The pool reference receives oracle domain identities.}
\label{tab:key-geometry}
\begin{tabular}{llc}
\toprule
Method & Key Geometry & Re-entry Error (\%) \\
\midrule
ReservoirTTA (Oracle Routing) & N/A & $\mathbf{26.54} \pm 0.41$ \\
\rowcolor{blue!7}\method & Oracle (Orthogonal) & $27.02 \pm 0.35$ \\
\rowcolor{blue!7}\method & VGG (Natural Overlap) & $27.88 \pm 0.38$ \\
\rowcolor{blue!7}\method & Correlated (Blended) & $36.81 \pm 0.65$ \\
\bottomrule
\end{tabular}
\end{table}

Orthogonal keys achieve $27.02\%$ error, close to the
oracle-routed pool's $26.54\%$. Standard VGG keys give
$27.88\%$, while deliberately correlated keys raise error
to $36.81\%$.
These results show that recall is sensitive to key similarity,
consistent with the interference analysis in \cref{prop:retention}.
Key overlap does not determine recall alone: memory consolidation,
residual carry, and the learned directions also influence
performance.

\subsection{Residual carry under the main evaluation protocol}
\label{app:carry-independent}
This ablation uses CIFAR-100-C under recurring CSC with the
ResNeXt-29 backbone and EATA host. It follows the main host
configuration, including learning rate $10^{-3}$, batch size 200,
and Fisher regularisation. Five paired seeds give identical batches,
keys, and corruption order to each method within a run.
The endpoint is visit-average error at recurrence 20.
This batch-size-200 experiment is separate from the batch-size-64
diagnostics in \cref{app:toy}.

Both policies use $r_{\max}=64$, $\beta=0.1$, $\epsilon=0.25$,
$\lambda=0.9$, and a minimum growth spacing of ten batches.
Full carry passes the entire residual to the next batch;
similarity gating attenuates it according to consecutive keys
(\cref{eq:gated-read}). The write, compensation, and growth
rules are shared, but each policy learns its own basis.
The comparison therefore measures the effect of carry policy
throughout adaptation, including its influence on subsequent
updates and basis growth.
\Cref{tab:carry-independent} reports the endpoint errors.

\begin{figure}[H]
\centering
\includegraphics[width=\linewidth]{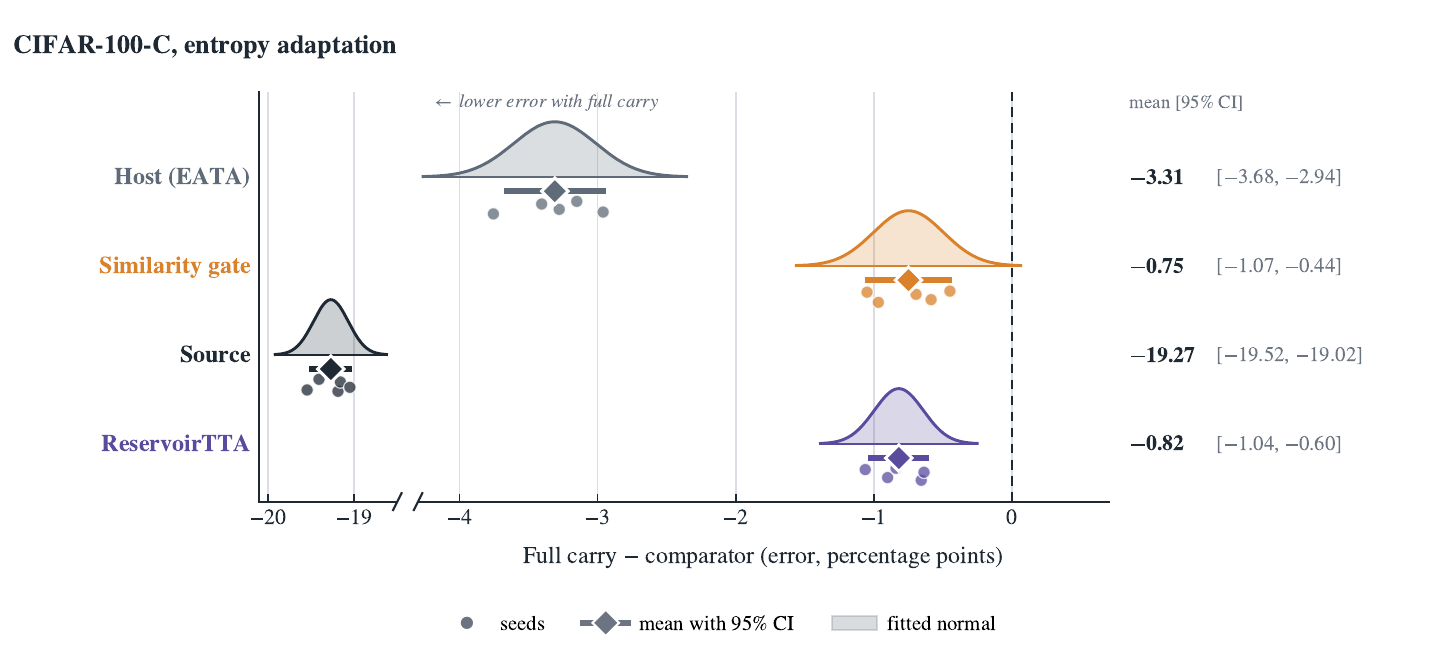}
\caption{\textbf{Paired effects of residual carry.} CIFAR-100-C, five
paired stream seeds. Dots are per-seed visit-average error differences
at recurrence 20; diamonds and bars show their means with pointwise
$95\%$ confidence intervals, and each shaded curve is the normal
distribution fitted to that row. Negative values favour full carry.}
\label{fig:carry-independent}
\end{figure}

Full carry reduces error relative to similarity gating by
$0.75$ percentage points ($95\%$ CI: [$0.44$, $1.07$]).
The reductions relative to EATA and EATA + ReservoirTTA are
$3.31$ [$2.94$, $3.68$] and $0.82$ [$0.60$, $1.04$] points,
respectively. Confidence intervals are computed from the five
seed-level paired differences using the Student-$t$ distribution
with four degrees of freedom. \Cref{fig:carry-independent} shows the individual differences
and their means.

At the same precision, both carry policies have the same maximum memory allocation (basis,
coefficient map, residual, growth accumulator, and previous key); their
realised ranks differ because the policies induce different adaptation
trajectories. This accounting covers the memory mechanism only and is
distinct from peak device memory and from the storage of the pool
reference (\cref{app:impl}).

\subsection{Accuracy and Memory Efficiency of Shared Adaptation}
\label{app:vit_resources}

Table~\ref{tab:vit_resources} reports additional ViT-B/16
results under recurring CSC and CDC, including runtime and
persistent adaptation state. The ETA and VPT comparisons
use five-seed evaluations; DPAL is included as a separate
adaptation-method baseline.

\begin{table}[H]
\caption{\textbf{ViT-B/16 accuracy, runtime, and persistent
adaptation state.}
ImageNet-C, five seeds; classification error (\%, $\downarrow$).
Final denotes recurrence 20; mean averages the stream.
Errors and runtime are mean $\pm$ SD.
State is in MiB; brackets give the largest observed
allocation where available. Final counts are CSC/CDC
means [maximum], with $K$ experts or rank $r$.
Both memory methods use a nominal cap of 64.}
\label{tab:vit_resources}
\centering
\scriptsize
\setlength{\tabcolsep}{3pt}
\resizebox{\linewidth}{!}{%
\begin{tabular}{@{}lccccccc@{}}
\toprule
& \multicolumn{2}{c}{CSC error (\%)}
& \multicolumn{2}{c}{CDC error (\%)}
& Time
& Persistent state
& Final count\\
\cmidrule(lr){2-3}
\cmidrule(lr){4-5}
Method
& Final & Mean
& Final & Mean
& ms/batch & MiB & CSC/CDC [max]\\
\midrule

ETA
& $48.38\pm0.56$ & $38.68\pm0.41$
& $35.91\pm0.39$ & $36.70\pm0.35$
& $84.2\pm0.6$
& $0.44$
& --\\

ETA + ReservoirTTA
& $31.82\pm0.27$ & $33.06\pm0.24$
& $32.86\pm0.31$ & $34.41\pm0.28$
& $125.6\pm0.8$
& $9.89\pm0.16\ [10.16]$
& $K:\ 56.2/56.6\ [58]$\\

\rowcolor{blue!7}
ETA + \method
& $\mathbf{30.41\pm0.21}$ & $\mathbf{31.72\pm0.19}$
& $\mathbf{31.48\pm0.25}$ & $\mathbf{33.12\pm0.22}$
& $126.1\pm0.8$
& $9.41\pm0.17\ [9.62]$
& $r:\ 58.8/58.4\ [60]$\\

\midrule

VPT + ReservoirTTA
& $33.72\pm0.27$ & $34.61\pm0.22$
& $34.32\pm0.30$ & $35.11\pm0.25$
& $127.0\pm0.9$
& $4.92$
& --\\

\rowcolor{blue!7}
VPT + \method
& $\mathbf{32.26\pm0.21}$ & $\mathbf{33.18\pm0.18}$
& $\mathbf{32.88\pm0.24}$ & $\mathbf{33.68\pm0.20}$
& $127.5\pm0.9$
& $4.68$
& --\\

\midrule

DPCore
& $45.95\pm0.54$ & $44.73\pm0.41$
& $47.58\pm0.59$ & $45.22\pm0.45$
& $159.4\pm1.2$
& $3.15$
& --\\

DPAL
& $35.48\pm0.36$ & $36.14\pm0.29$
& $36.25\pm0.40$ & $36.88\pm0.33$
& $142.8\pm1.1$
& --
& --\\

\bottomrule
\end{tabular}%
}
\end{table}

\paragraph{Storage accounting.}
Persistent state is measured using the payload bytes of
distinct retained tensors and logical counters, with
$1\,\mathrm{MiB}=2^{20}$ bytes. For ReservoirTTA,
the accounting includes stored expert parameters and
persistent descriptor, routing, and applicable optimiser
state. For \method{}, it includes $U$, $M$, the
compensating residual, growth statistics, saved key,
counters, and applicable persistent optimiser state.
Shared backbone parameters and the frozen VGG encoder
are excluded. Temporary activations and allocator
workspace are not counted. These measurements are
distinct from peak GPU memory.

The analytical formula in Appendix C.4 counts only
\method{}'s core memory arrays. At mean rank $58.6$,
it gives approximately $8.95$ MiB, whereas the
broader runtime-counted total is $9.41$ MiB.

\paragraph{Accuracy--efficiency trade-offs.}
For ETA, \method{} reduces final error by $1.41$
and $1.38$ percentage points under CSC and CDC,
respectively, while using $0.48$ MiB ($4.85\%$)
less mean persistent state than ReservoirTTA.
Its largest observed allocation is also lower
($9.62$ versus $10.16$ MiB), with comparable
per-batch runtime. For VPT, the corresponding
final-error reductions are $1.46$ and $1.44$
points. ETA + \method{} additionally outperforms
DPAL by $5.07$ and $4.77$ points in final error,
although DPAL uses a different adaptation procedure.

\end{document}